\pdfoutput=1
\PassOptionsToPackage{table}{xcolor}
\documentclass[mnsc,nonblindrev]{informs4}

\OneAndAHalfSpacedXI
\TheoremsNumberedThrough
\EquationsNumberedThrough

\usepackage{mathtools}
\usepackage{booktabs}
\usepackage{placeins}
\usepackage{tikz}
\usetikzlibrary{arrows.meta, positioning, calc, fit}

\DeclareMathOperator{\di}{d\!}
\newcommand{\E}{\mathbb{E}}
\newcommand{\Var}{\mathrm{Var}}
\newcommand{\Cov}{\mathrm{Cov}}
\newcommand{\Corr}{\mathrm{Corr}}
\newcommand{\calT}{\mathcal{T}}
\newcommand{\R}{\mathbb{R}}

\definecolor{examplebg}{RGB}{245,247,251}
\definecolor{examplebar}{RGB}{42,77,117}
\definecolor{exampleborder}{RGB}{214,222,234}
\definecolor{tablerowbg}{RGB}{240,244,250}

\let\origTABLE\TABLE
\long\def\TABLE#1#2#3{\origTABLE{#1}{{\rowcolors{2}{white}{tablerowbg}#2}}{#3}}

\newsavebox{\exampleboxsave}
\newenvironment{scenarioexample}[1]{%
  \def\exampleboxtitle{#1}%
  \begin{lrbox}{\exampleboxsave}%
  \begin{minipage}{\dimexpr\textwidth-26pt\relax}%
  \SingleSpacedXI\small\baselineskip=13.5pt\lineskip=1pt
  \setlength{\parskip}{4pt}%
  \setlength{\parindent}{0pt}%
  \abovedisplayskip=5pt plus 2pt minus 2pt
  \belowdisplayskip=5pt plus 2pt minus 2pt
  \abovedisplayshortskip=3pt plus 2pt
  \belowdisplayshortskip=4pt plus 2pt
  \refstepcounter{example}%
  {\color{examplebar}\textbf{Example~\theexample\ (\exampleboxtitle).}}\par\vspace{1pt}%
}{%
  \par\end{minipage}%
  \end{lrbox}%
  \par\medskip\noindent
  \begin{tikzpicture}
    \node[outer sep=0pt, inner sep=0pt, fill=examplebg, draw=exampleborder, line width=0.4pt] (box) {%
      \kern14pt\vbox{\vskip8.5pt\hbox{\usebox{\exampleboxsave}}\vskip8.5pt}\kern11.2pt%
    };
    \fill[examplebar] (box.north west) rectangle ([xshift=3pt]box.south west);
  \end{tikzpicture}%
  \par\medskip
}

\newenvironment{runningexample}[1]{%
  \def\runningexampletitle{#1}%
  \begin{lrbox}{\exampleboxsave}%
  \begin{minipage}{\dimexpr\textwidth-26pt\relax}%
  \SingleSpacedXI\small\baselineskip=13.5pt\lineskip=1pt
  \setlength{\parskip}{4pt}%
  \setlength{\parindent}{0pt}%
  \abovedisplayskip=5pt plus 2pt minus 2pt
  \belowdisplayskip=5pt plus 2pt minus 2pt
  \abovedisplayshortskip=3pt plus 2pt
  \belowdisplayshortskip=4pt plus 2pt
  {\color{examplebar}\textbf{Running Example: \runningexampletitle}}\par\vspace{1pt}%
}{%
  \par\end{minipage}%
  \end{lrbox}%
  \par\medskip\noindent
  \begin{tikzpicture}
    \node[outer sep=0pt, inner sep=0pt, fill=examplebg, draw=exampleborder, line width=0.4pt] (box) {%
      \kern14pt\vbox{\vskip8.5pt\hbox{\usebox{\exampleboxsave}}\vskip8.5pt}\kern11.2pt%
    };
    \fill[examplebar] (box.north west) rectangle ([xshift=3pt]box.south west);
  \end{tikzpicture}%
  \par\medskip
}

\newcommand{\HiringInputPostings}{359}
\newcommand{\HiringSamplePostings}{355}
\newcommand{\HiringExcludedPostings}{4}
\newcommand{\HiringNonsignificantPostings}{27}
\newcommand{\HiringNonpositivePostings}{2}
\newcommand{\HiringMeanTheta}{0.44}
\newcommand{\HiringMinTheta}{-0.25}
\newcommand{\HiringMaxTheta}{0.87}
\newcommand{\HiringMeanTauS}{0.87}
\newcommand{\HiringMeanTauH}{1.33}

\newcommand{\HiringPriorDraws}{10,000}
\newcommand{\HiringBaselineHarm}{25.6}
\newcommand{\HiringBaselineMeanRetention}{74.7}
\newcommand{\HiringBaselineMinRetention}{42.0}
\newcommand{\HiringBaselineMaxRetention}{79.2}
\newcommand{\HiringBaselineMeanLoss}{0.097}

\newcommand{\HiringBreakEvenMedian}{0.375}
\newcommand{\HiringBreakEvenQOne}{0.296}
\newcommand{\HiringBreakEvenQThree}{0.444}
\newcommand{\HiringBreakEvenAboveHalfCount}{45}

\providecommand{\OpenReviewProxyN}{2,730}
\providecommand{\OpenReviewAcceptRate}{37}
\providecommand{\OpenReviewGateTheta}{0.52}
\providecommand{\OpenReviewGateThetaS}{0.42}
\providecommand{\OpenReviewGateThetaH}{0.50}
\providecommand{\OpenReviewGateRatio}{0.84}
\providecommand{\OpenReviewGateShared}{0.21}

\providecommand{\OpenReviewGateDelta}{+0.10}

\providecommand{\OpenReviewAllThetaH}{0.54}

\providecommand{\OpenReviewTargetsBootstrap}{1,000}

\renewcommand{\EMAIL}[1]{\href{mailto:#1}{#1}}
\RUNAUTHOR{Parasurama and Ipeirotis}
\RUNTITLE{The Agreement Trap in Human-AI Decision-Making}

\TITLE{The Agreement Trap in Human-AI Decision-Making}

\ARTICLEAUTHORS{%
\AUTHOR{Prasanna Parasurama}
\AFF{Goizueta Business School, Emory University, \EMAIL{pparasurama@emory.edu}}
\AUTHOR{Panos Ipeirotis}
\AFF{Stern School of Business, New York University, \EMAIL{panos@stern.nyu.edu}}
}

\ABSTRACT{%

In many high-volume selection settings, firms use a two-stage pipeline where an algorithmic screener shortlists candidates before a human expert evaluates the shortlisted candidates and makes the final selection.
In these settings, the screener is often trained to reproduce expert decisions and evaluated based on how closely it agrees with the expert.
The logic is that if the expert is known to be a good judge of candidate quality, then higher agreement between the screener and the expert must be helpful, or at least not harmful, to the overall selection quality.
We show that when there is \emph{excessive agreement} between the screener and the expert, the screener can be detrimental to the overall selection quality compared to random shortlisting, even when both the screener and the expert can predict candidate quality well on their own.
Using an analytical model of a two-stage pipeline, we characterize the critical agreement threshold above which the screener can lower the expected quality of the selected pool compared to random shortlisting.
We illustrate the model using recruiter and hiring manager decisions from approximately 799,000 application records across 3,608 job postings.
Under a conservative prior on stage accuracy, the estimated probability that screening lowers the expected quality of selected applicants relative to random shortlisting averages 26\% across the $\HiringSamplePostings$ held-out postings in our analysis.
We discuss how common human--AI design choices such as training on proxy targets, feature overlap, and anchoring can create excess agreement and provide practical guidelines for monitoring and auditing screener performance.
}

\def\HISTORYname{\textsf{\textbf{Data, code, and proofs{\kern0.7pt}:}}\enskip}
\HISTORY{Reproducibility package available at {\urlstyle{same}\href{https://doi.org/10.5281/zenodo.24988089}{\nolinkurl{https://doi.org/10.5281/zenodo.24988089}}}.}

\begin{document}
\maketitle

\section{Introduction}
\label{sec:introduction}

In two-stage selection pipelines, an algorithm screens and shortlists candidates before a human expert evaluates the shortlisted candidates and makes the final selection.
This is common in high-volume selection settings where human assessors are costly and cannot evaluate all candidates (Table~\ref{tab:workflow-domains}).
For example, in hiring, résumé screening algorithms shortlist candidates for hiring manager evaluation; in content moderation, automated classifiers flag posts for human moderators to review.
In these settings, the goal for the screener is to predict some ground truth quality $Q$ for each candidate, such as future job productivity or harm from content, and shortlist candidates based on this prediction.
In practice, however, ground truth quality is difficult to measure, measured with substantial lag, selectively measured for successful cases only, or not measured at all.
A common practice in these settings is to train the screener using the expert assessor's decisions as proxy targets instead, as documented in hiring \citep{geyik_talent_2018,ramanath_deep_2018,vandenbroek2021machine} and content moderation \citep{chandrasekharan2019crossmod}.
Screeners are then evaluated by how closely their predictions agree with downstream expert decisions.
The underlying logic is that if the expert assessor is known to be a good judge of quality, then higher agreement between the screener and the assessor must be helpful, or at least not harmful, to the overall selection quality.
However, we show in this paper that when there is \emph{excessive agreement} between the screener and the assessor, a screener can be detrimental to the overall selection quality compared to random shortlisting, even when both the screener and the assessor can predict the ground truth quality well on their own.
Above a certain critical agreement threshold, the screener can lower the expected quality of the selected pool compared to random shortlisting.
We call this the \emph{agreement trap} in human--AI decision-making.

\begin{scenarioexample}{An Example in Content Moderation: The Five-Second Blind Spot}
\label{ex:five-second}
Consider a video platform that uses an automated classifier (the screener) to flag potentially harmful clips for human moderators (the assessors) to review and remove.
  Here, ground truth $Q$ is the actual harm caused by a clip.
  Because moderators are pressed for time, they often judge a clip primarily from its first five seconds, watching the rest of the clip only occasionally.
  Nevertheless, the moderators' evaluations are still positively correlated with actual harm.
  When the platform trains the classifier on historical moderator decisions, the classifier learns this same five-second heuristic.
  The classifier and the moderators then agree closely, which might mistakenly be taken as evidence that the classifier is also performing well.
  Although both can independently predict actual harm, higher classifier scores can predict less actual harm among clips with the same moderator score.
  They agree closely because both rely on the same heuristic and make the same systematic errors.
  
  In this screening policy, the classifier flags clips whose openings appear harmful and filters out clips whose openings appear benign.
  Because the moderators share the same heuristic, they cannot correct for the classifier's errors: they are likely to remove flagged benign clips whose openings appear harmful, and they never see the harmful clips whose openings appear benign because the classifier screened them out.
  Compare this to random shortlisting, which forwards a random sample of clips for review.
  Random shortlisting provides no information about harm, but its errors are independent of the moderators' heuristic.
  This gives moderators an opportunity to correct for the errors from random shortlisting: they can easily reject benign clips whose openings appear benign, and when they watch past the first five seconds, they can catch harmful clips whose openings appear benign.
  As a result, the clips removed under the screening policy can be less harmful on average than those removed under random shortlisting.
\end{scenarioexample}

\begin{table}[tbp]
\TABLE
{Examples of Two-Stage Selection Pipelines\label{tab:workflow-domains}}
{\begin{tabular}{>{\raggedright\arraybackslash}p{2.5cm} >{\raggedright\arraybackslash}p{3.1cm} >{\raggedright\arraybackslash}p{4.2cm} >{\raggedright\arraybackslash}p{4.4cm}}
\toprule
\textbf{Setting} & \textbf{Target quality $Q$} & \textbf{Upstream screener $S$} & \textbf{Downstream assessor $H$} \\
\midrule
Hiring & Long-run job performance & Automated r\'esum\'e or assessment screen & Structured interviews and hiring panel \\
\addlinespace[3pt]
Content moderation & Actual platform harm or violation & Keyword rules or triage classifier & Human moderator review \\
\addlinespace[3pt]
Child welfare & Risk of harm to child & Hotline predictive risk tool & Intake screener and field investigation \\
\bottomrule
\end{tabular}}
{}
\end{table}

\paragraph{How much agreement is too much?}
We formalize the agreement trap in a model of a two-stage selection pipeline.
  In this model, each candidate has a latent ground truth quality $Q$.
  In the first stage, a screener assigns each candidate a score $S$ (a noisy estimate of $Q$) and shortlists candidates with scores exceeding the screening cutoff $\tau_s$.
  In the second stage, the assessor assigns each shortlisted candidate a score $H$ (a noisy estimate of $Q$) and selects candidates with scores exceeding the selection cutoff $\tau_h$.
  We model the scores $(Q,S,H)$ as jointly Gaussian, with correlations $\theta_s=\Corr(S,Q)$, $\theta_h=\Corr(H,Q)$, and $\theta=\Corr(S,H)$.
  The parameter $\theta_s$ captures how well the screener predicts $Q$, $\theta_h$ captures how well the assessor predicts $Q$, and $\theta$ captures how closely the two stages agree in their predictions of $Q$.
  We assume that both the screener and the assessor scores are positively but imperfectly correlated with quality, and that the assessor is at least as accurate as the screener, i.e., $1 >\theta_h \geq \theta_s > 0$.

  We first compare screening with random shortlisting at the same expected assessor workload and assessor cutoff (Figure~\ref{fig:pipeline}).
  We show that whether screening improves or degrades the overall selection quality depends on a \emph{critical agreement threshold:} 
  
  \[
  \theta^\star = \frac{\theta_s}{\theta_h}.
  \]
  At or below the critical threshold $\theta^\star$, screening strictly improves expected selected quality at every finite cutoff pair $(\tau_s,\tau_h)$.
  Above it, screening can lower quality relative to random shortlisting at some cutoff pairs.
  
  The agreement parameter $\theta$ captures both the shared ability of the two stages to predict quality and the shared errors they make in their predictions.
  When agreement is below the critical threshold (i.e., $\theta < \theta_s/\theta_h$), the screener provides additional information about quality beyond the assessor, so screening strictly improves selection quality.
  Excess agreement above the critical threshold (i.e., $\theta > \theta_s/\theta_h$) reflects additional shared error between the stages.
  As a result, the screener shortlists candidates that the assessor would also predict to be of higher quality, but the assessor cannot correct for the screener's errors since they share the same errors.
  Compare this to random shortlisting, which provides no additional information about quality, but does not share the same errors with the assessor.
  This provides an opportunity for the assessor to correct for the errors from random shortlisting, which can lead to a higher expected quality of the selected pool compared to screening.
  
  In this fixed-cutoff comparison, we hold assessor workload fixed and apply the same assessor cutoff $H>\tau_h$ under both policies.
  However, the final selection size can differ between the two policies.
  As an extension, we also analyze screening with a fixed final selection quota, jointly optimizing the screener and assessor cutoffs to fill the quota.
  We show that the critical agreement threshold also plays an important role in governing whether screening adds value to the pipeline.
  If the agreement is below the critical threshold, the cutoffs can be jointly optimized to both reduce the assessor's workload and increase the expected quality of the selected pool.
  At or above the critical agreement threshold, every reduction in the assessor's workload lowers the expected quality of the selected pool at the fixed quota.
  
  In both settings, the inter-stage agreement $\theta$ plays a key role in governing whether screening adds value to the pipeline, either by increasing the expected quality of the selected pool or reducing the assessor's workload.
  Common practices such as training the screener on the assessor's decisions or assessor anchoring on the screener's scores can push agreement above the critical threshold, reducing the value of screening.
  Although the inter-stage agreement $\theta$ alone cannot identify whether a screener is harmful or helpful, a high level of agreement can serve as a useful warning sign.
  Pipelines with high agreement warrant an audit of the screener's added value, even if a screener can independently predict quality well.

\begin{figure}[tbp]
\FIGURE
{\vbox{\vskip6pt\hbox{\SingleSpacedXI\begin{tikzpicture}[
    score/.style={circle, draw=black!65, fill=white, minimum size=0.95cm,
                  inner sep=2pt, font=\large},
    link/.style={line width=1.15pt},
    linklabel/.style={font=\small, inner sep=3pt, align=center},
    role/.style={font=\small}
  ]
  \definecolor{storyblue}{HTML}{2166A5}
  \definecolor{storyorange}{HTML}{B65A13}
  \node[score] (S) at (-3.1,0) {$S$};
  \node[score] (H) at (3.1,0) {$H$};
  \node[score] (Q) at (0,2.2) {$Q$};
  \node[role, below=3pt of S] {Screener};
  \node[role, below=3pt of H] {Assessor};
  \node[role, above=3pt of Q] {Quality};
  \draw[link, storyblue] (S) -- (Q);
  \draw[link, black!65] (Q) -- (H);
  \node[linklabel, text=storyblue] at (-2.35,1.65)
      {Screener accuracy\\$\theta_s$};
  \node[linklabel, text=black!65] at (2.35,1.65)
      {Assessor accuracy\\$\theta_h$};
  \draw[link, storyorange] (S) -- node[linklabel, above]
      {Agreement $\theta$} (H);
  \node[anchor=north] (cond) at (0,-1.0)
      {$\underbrace{\vphantom{\dfrac{\Corr(S,Q)}{\Corr(H,Q)}}\Corr(S,H)}
        \qquad>\qquad
        \underbrace{\dfrac{\Corr(S,Q)}{\Corr(H,Q)}}$};
  \node[anchor=north, font=\footnotesize, align=center]
      at ([xshift=-1.95cm]cond.south) {agreement $\theta$};
  \node[anchor=north, font=\footnotesize, align=center]
      at ([xshift=1.85cm]cond.south)
      {critical agreement threshold\\$\theta^\star=\theta_s/\theta_h$};
\end{tikzpicture}}\vskip4pt}}
{When Inter-Stage Agreement Is Excessive\label{fig:correlations}}
{The critical agreement threshold is $\theta^\star=\theta_s/\theta_h$.
At or below $\theta^\star$, screening improves expected selected quality over random shortlisting at every finite cutoff pair.
Above it, screening lowers quality at some cutoff pairs.}
\end{figure}

\begin{figure}[tbp]
\FIGURE
{\vbox{\vskip8pt\hbox{\SingleSpacedXI\begin{tikzpicture}[
  box/.style={draw, rounded corners=2pt, align=center, text width=2.7cm,
    minimum height=1.2cm, inner sep=4pt, font=\small},
  flow/.style={-{Latex[length=2.2mm]}, thick},
  rowlabel/.style={font=\small\bfseries, anchor=south west, inner sep=0pt}
]
  \node[box] (poolS) at (0,0) {All cases};
  \node[box, fill=blue!6] (shortS) at (3.8,0) {Screener shortlists\\$S>\tau_s$};
  \node[box] (assessS) at (7.6,0) {Assessor selects\\$H>\tau_h$};
  \node[box, fill=blue!6] (finalS) at (11.4,0) {Selected cases};
  \node[box] (poolR) at (0,-3.0) {All cases};
  \node[box, fill=gray!8] (shortR) at (3.8,-3.0) {Random shortlist};
  \node[box] (assessR) at (7.6,-3.0) {Assessor selects\\$H>\tau_h$};
  \node[box, fill=gray!8] (finalR) at (11.4,-3.0) {Selected cases};
  \node[rowlabel] at ($(poolS.north west)+(0,0.15)$) {Fixed-cutoff screening policy};
  \node[rowlabel] at ($(poolR.north west)+(0,0.15)$) {Random shortlisting policy};
  \foreach \from/\to in {poolS/shortS,shortS/assessS,assessS/finalS,
    poolR/shortR,shortR/assessR,assessR/finalR}
    \draw[flow] (\from) -- (\to);
  \coordinate (handoffS) at ($(shortS.east)!0.5!(assessS.west)$);
  \coordinate (handoffR) at ($(shortR.east)!0.5!(assessR.west)$);
  \draw[densely dashed, gray] ($(handoffS)+(0,-0.15)$) -- ($(handoffR)+(0,0.15)$);
  \node[font=\footnotesize, align=center, fill=white, inner sep=2pt]
    at ($(handoffS)!0.5!(handoffR)$) {Same expected\\assessor workload};
  \draw[{Latex[length=2mm]}-{Latex[length=2mm]}, thick, densely dotted]
    (finalS.south) -- (finalR.north);
  \node[font=\footnotesize, align=center, fill=white, inner sep=2pt]
    at ($(finalS.south)!0.5!(finalR.north)$) {Compare average\\quality};
\end{tikzpicture}}\vskip4pt}}
{Fixed-Cutoff Comparison: Screening vs. Random Shortlisting\label{fig:pipeline}}
{Both policies forward the same expected share of cases to the assessor and apply the same assessor cutoff $H>\tau_h$.
However, final selection sizes may differ between the two policies.}
\end{figure}

We provide an empirical case study in a hiring context to illustrate selection pipelines where screening is potentially harmful.
We use data from an applicant tracking system (ATS) covering 799{,}000 application records across 3{,}608 job postings.
Using recruiter and hiring manager decisions, we estimate inter-stage agreement $\theta$ and both cutoffs for each held-out posting with finite estimates.
Under a conservative prior for $\theta_s$ and $\theta_h$, screening lowers the expected quality of selected applicants relative to random shortlisting in an average of $\HiringBaselineHarm\%$ of feasible scenarios per posting.
In Appendix~\ref{sec:openreview-appendix}, we provide a complementary case study using data from a computer science conference (ICLR), where we use later citations as a proxy for quality.

The rest of the paper is organized as follows: Section~\ref{sec:related} positions our contribution relative to prior literature.
Section~\ref{sec:theoretical-results} develops the model and presents the main theoretical results.
Section~\ref{sec:mechanisms} discusses how common human--AI design choices create excess agreement, and Section~\ref{sec:scenarios} provides practical guidance for monitoring agreement and mitigating harm from excessive agreement.
Section~\ref{sec:empirical-case-study} presents the empirical hiring case study, and Section~\ref{sec:conclusion} concludes.

\section{Related Work}
\label{sec:related}

Our work is related to the literature on screening and selection pipelines, shared information and correlated errors, proxy training, and human--AI decision-making.

\paragraph{Screening and selection pipelines.}
This paper deals with the general problem of screening and selection under noisy signals \citep{neyman_improvement_1951}.
Prior work has shown that in selection pipelines screening can lower the quality of the selected pool, though the proposed mechanisms differ from ours.
\citet{LagzielLehrer2019, LagzielLehrer2022} study single-stage selection problems with a threshold screening strategy and show that stricter screening can lower the average quality of selected cases, and that additional binary noise can sometimes improve selection.
\citet{LagzielLehrer2025} study multi-stage selection pipelines similar to ours and also find that adding a screening stage can reduce overall selection quality in a pipeline with fixed overall capacity.
The mechanism they identify is ``self-induced slack'': with fixed overall capacity, an additional stage forces more permissive earlier thresholds and can let too many marginal cases into later noisy evaluation, potentially reducing overall selection quality.
In our model, the inter-stage agreement is the key mechanism that explains why the screener can become detrimental to selection quality.
The two mechanisms can co-exist in multi-stage selection pipelines but are mechanistically distinct.

\citet{koren_gatekeeper_2026} and \citet{CohenEtAl2023} study strategic behavior of candidates in selection pipelines.
\citet{koren_gatekeeper_2026} shows how adding a screening stage can lower selection efficiency due to self-selection of candidates.
\citet{CohenEtAl2023} compare sequential and simultaneous screening pipelines and show that sequential pipelines can be easier to game than simultaneous ones, because candidates can ``zig-zag'' through stages at lower total cost.
These results are about strategic manipulation by agents in selection pipelines.
In our model, screening can be harmful to selection quality even absent strategic responses from candidates.
Indeed, these effects can compound but are distinct from the ``agreement trap'' we study in this paper.

\paragraph{Shared information and correlated errors.}
The agreement trap we identify is due to correlated errors between the screener and the downstream assessor.
It is well known from the signal aggregation and decision-making literature that aggregating signals can improve accuracy, but shared information and correlated errors limit information gain \citep{bates1969combination,winkler1981combining,clemen1989combining,palley2019extracting,palley2023boosting}.
Similarly, in ensemble learning, majority votes improve performance when base learners make different uncorrelated errors \citep{hansen1990neural,dietterich2000ensemble}.

These results describe the \emph{foregone information gain} from correlated signals: as signals become more correlated, combining them leads to less information gain compared to combining less correlated signals.
Our result concerns a \emph{loss in expected selected quality} when signals become too correlated in a sequential selection pipeline.
The screener truncates the pool from which the assessor selects.
The assessor cannot recover candidates discarded by the screener, so the selected pool can have lower expected quality than under random shortlisting.

\paragraph{Proxy training.}
Our work is also related to the literature on algorithmic decision-making in settings where ground-truth labels are scarce, delayed, selectively observed, or too costly to measure case by case.
A practical solution in these settings is to train the algorithm on a proxy target such as expert decisions of the assessor.
Prior work documents risks of training on proxy targets \citep{passi2019problem,jacobs2021measurement,guerdan2023groundless}, showing how it can lead to bias \citep{obermeyer2019dissecting}, propagate and magnify errors \citep{mullainathan2017moral}, and shift decision criteria that human decision makers apply \citep{green2021algorithmic}.
In response, a number of algorithmic solutions have been proposed to mitigate these negative effects.
The selective-labels literature studies settings where outcome labels are observed only for cases that pass through earlier stages, so learning and evaluation extrapolate from the selectively labeled group to the overall population \citep{lakkaraju2017selective,dearteaga2018selective,zadrozny2004selection,wei2021selective,chen2023selectively}.
Related counterfactual-risk work estimates performance and fairness metrics when historical outcomes depend on earlier decision policies \citep{coston2020counterfactual}.
\citet{dearteaga2018selective,dearteaga2025expertconsistency} show how consistency in expert decisions can be used to narrow construct gaps when observed outcomes are incomplete proxies.
Whereas these methods account for missing or incomplete outcomes, our result exposes a monitoring blind spot in the same settings.
When ground truth labels are missing, organizations may treat agreement with the expert assessor as evidence that screening is working as intended.
As we have shown, excessive agreement between the screener and the assessor can lead to screening being harmful to the overall selection quality.
Our paper therefore complements this literature by characterizing \emph{when} training on a proxy target might be harmful in selection pipelines.

\paragraph{Human-AI decision-making.}
Within the literature on human--AI teams, prior work has shown how advice, reliance, and differences in expertise affect joint performance \citep{bansal2019beyond,bansal2021whole,donahue2022human}.
Harm from combining predictions is possible in existing models of reliance \citep{donahue2022human}. 
Although our theoretical model abstracts away from behavioral aspects of the human assessor, these are important considerations in practice and these mechanisms can push inter-stage agreement above the critical threshold.
For example, in human--AI settings, the algorithm and expert can also co-evolve around existing work practices \citep{vandenbroek2021machine}.
Assessor anchoring on the screener's score is another mechanism that can push inter-stage agreement above the critical threshold. 
For example, algorithmic scores or explanations shown to the assessor can change the criteria humans apply, alter expert behavior, or increase acceptance of the algorithm's recommendation even when the recommendation is wrong \citep{green2021algorithmic,dearteaga2020humans,bansal2021whole,bucinca2021trust,parasuraman2010complacency}.

\section{Theoretical Model and Results}
\label{sec:theoretical-results}

\subsection{Model Setup: Two Stages and Three Correlations}
\label{sec:model}

We study a model of two-stage selection pipelines consisting of a screener, which screens and shortlists candidates, followed by an assessor, who selects from the shortlisted candidates.
Each candidate is characterized by a latent ground-truth quality $Q$, a screener score $S$, and an assessor score $H$.
In the content moderation example, $Q$ is the actual harm a video clip causes, $S$ is the classifier's harm score, and $H$ is the moderator's harm assessment; in hiring, $Q$ is post-hire productivity, $S$ is the screening score, and $H$ is the interview rating.
We standardize each variable to mean zero and unit variance and model $(Q,S,H)$ as jointly Gaussian with covariance matrix $\mathbf{\Sigma}$:
\begin{equation}
{\renewcommand{\arraystretch}{0.78}
\begin{pmatrix} Q \\ S \\ H \end{pmatrix}
\sim
\mathcal{N}\!\left(
\begin{pmatrix} 0 \\ 0 \\ 0 \end{pmatrix},
\mathbf{\Sigma}
\right),
\qquad
\mathbf{\Sigma}
=
\begin{pmatrix}
1 & \theta_s & \theta_h \\
\theta_s & 1 & \theta \\
\theta_h & \theta & 1
\end{pmatrix}.}
\label{eq:gaussian-setup}
\end{equation}

The correlation parameters can be interpreted as follows:
\begin{itemize}
\item $\theta_s=\Corr(S,Q)$ is \emph{screener accuracy}: it measures how well the screener's score predicts quality.
\item $\theta_h=\Corr(H,Q)$ is \emph{assessor accuracy}: it measures how well the assessor's score predicts quality.
\item $\theta=\Corr(S,H)$ is \emph{inter-stage agreement}: it measures how closely the screener and assessor scores agree.
\end{itemize}

\begin{assumption}
\label{assump:model}
For the main theoretical results, the correlation parameters satisfy:
\begin{enumerate}
\item $0<\theta_s\le\theta_h<1$: both the screener and the assessor are positively but imperfectly predictive of true quality, and the assessor is at least as accurate as the screener;
\item $0<\theta<1$: the screener and the assessor agree positively but imperfectly in their predictions;
\item $\mathbf{\Sigma}\succeq 0$: the covariance matrix is positive semidefinite.\footnote{%
The correlation parameters cannot take arbitrary values in a given population: for example, in the limiting case $\theta_h=\theta_s=1$, $\theta$ must equal $1$ as well.
Positive semidefiniteness restricts the parameters to take feasible values. This condition can be equivalently expressed as $1+2\theta_s\cdot\theta_h\cdot\theta-(\theta_s^2+\theta_h^2+\theta^2)\ge 0$.}
\end{enumerate}
\end{assumption}

The selection process unfolds in two sequential stages:
\begin{enumerate}
\item \textbf{Stage 1 (Screening \& Shortlisting):} The screener scores each candidate with a score $S$, and candidates with $S>\tau_s$ advance to the shortlist.
\item \textbf{Stage 2 (Assessment \& Selection):} The assessor selects shortlisted candidates with $H>\tau_h$.
\end{enumerate}

Let $r(\tau_s)=\Pr(S>\tau_s)$ denote the share of candidates that is shortlisted, hence the expected assessor workload.
Let $\pi(\tau_s,\tau_h; \theta)$ denote the final selection share, i.e., the probability of clearing both stages.
\begin{equation}
  \label{eq:selection-probability}
  \pi(\tau_s,\tau_h;\theta) \;=\; \Pr(S>\tau_s,\,H>\tau_h).
\end{equation}
Throughout the paper, we use $\Phi$ and $\phi$ for the standard-normal CDF and density, and $\overline\Phi=1-\Phi$ for its upper-tail probability.

We compare three selection policies against their respective benchmarks as outlined in Table~\ref{tab:policy-comparisons}.
First, our main comparison is a selection policy with fixed screener and assessor cutoffs against a policy that randomly shortlists candidates.
As an extension, we compare a selection policy with fixed final selection quota but variable cutoffs against a policy where the assessor evaluates all candidates.
Finally, we compare a selection policy with fixed selection quota and assessor workload against a policy that randomly shortlists candidates.

\begin{table}[!htbp]
\TABLE
{Selection Policy Comparisons\label{tab:policy-comparisons}}
{\setlength{\tabcolsep}{4pt}%
\begin{tabular}{@{}>{\raggedright\arraybackslash}p{2.8cm} >{\raggedright\arraybackslash}p{2.5cm} >{\raggedright\arraybackslash}p{3.8cm} >{\raggedright\arraybackslash}p{4.2cm}@{}}
\toprule
\textbf{Selection Policy} & \textbf{Benchmark policy} & \textbf{Held fixed} & \textbf{Allowed to differ} \\
\midrule
Fixed cutoff (Sec.~\ref{subsec:helpful-harmful}) & Random shortlisting & Assessor workload $r$ and assessor cutoff $\tau_h$ & Final selection share $\pi$ \\
\addlinespace[4pt]
Fixed quota (Sec.~\ref{sec:matched-size}) & Full assessment & Final selection share $\pi_0$ & Assessor workload and both cutoffs \\
\addlinespace[4pt]
Fixed quota and workload (Sec.~\ref{sec:matched-workload-quota}) & Random shortlisting & Final selection share $\pi$ and assessor workload $r$ & Assessor cutoff under the benchmark \\
\bottomrule
\end{tabular}}
{}
\end{table}

\subsection{What \texorpdfstring{$S$}{S} Tells Us About \texorpdfstring{$Q$}{Q} Given \texorpdfstring{$H$}{H}}
\label{subsec:cond-informativeness}

Before comparing the selection policies, it is useful to establish how the screener score $S$ relates to expected quality $Q$.
Consider two candidates in the initial candidate pool with different screener scores: which candidate has higher expected quality?
Because $\theta_s > 0$, in the overall candidate pool, the candidate with the higher screener score $S$ has higher expected quality.
Formally, the expected quality of candidates with screening score $S=s$ is
\begin{equation}
  \E[Q\mid S=s] = \theta_s s,
  \label{eq:expected-quality-given-s}
\end{equation}
whose derivative with respect to $s$ is positive. 

Now consider two shortlisted candidates who have the same assessor score $H=h$, but one barely cleared the screener while the other has a very high screener score $S$: which candidate has higher expected quality?
It depends on how $\theta$ compares to $\theta_s/\theta_h$.
Given $S=s$ and $H=h$, the candidate's expected quality is
\begin{equation}
\label{eq:bayes-second-stage}
\E[Q\mid S=s,H=h]
\;=\;
\underbrace{\frac{\theta_s-\theta\cdot\theta_h}{1-\theta^2}}_{\beta_s}\,s
\;+\;
\underbrace{\frac{\theta_h-\theta\cdot\theta_s}{1-\theta^2}}_{\beta_h}\,h.
\end{equation}

\begin{figure}[tbp]
\FIGURE
{\includegraphics[trim=0 21 0 0, clip, width=0.92\textwidth]{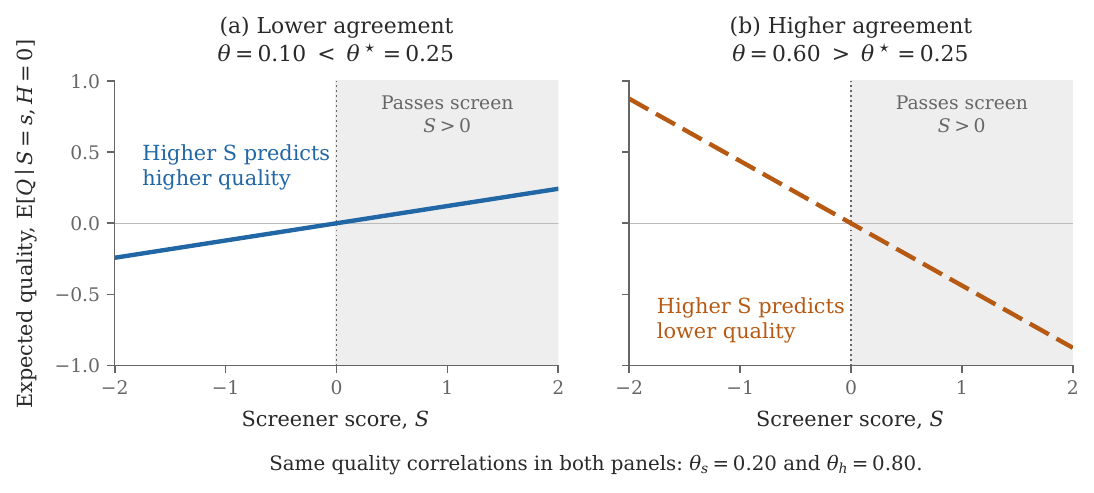}}
{Excess Agreement Reverses the Screener's Quality Ranking at a Fixed Assessor Score\label{fig:conditional-reversal}}
{Lines show the Gaussian conditional expectation $\E[Q\mid S=s,H=0]$ as a function of $S$ for $(\theta_s,\theta_h)=(0.20,0.80)$, where $\theta^\star=0.25$.
Left panel: agreement below the critical threshold ($\theta=0.10<\theta^\star$), where higher $S$ is positively predictive of $Q$.
Right panel: agreement above the critical threshold ($\theta=0.60>\theta^\star$), where higher $S$ is negatively predictive of $Q$.}
\end{figure}

Among candidates with the same assessor score $H=h$, a higher screener score corresponds to higher expected quality when $\beta_s>0$, and when $\beta_s<0$, a higher screener score corresponds to lower expected quality (Figure~\ref{fig:conditional-reversal}).
Because $0<\theta<1$ under Assumption~\ref{assump:model}, the denominator $1-\theta^2$ is strictly positive, so $\beta_s>0$ is equivalent to $\theta<\theta_s/\theta_h$ and $\beta_s<0$ is equivalent to $\theta>\theta_s/\theta_h$.
In regression terminology, this sign reversal is called a suppression effect: a predictor's slope is positive on its own yet turns negative once a correlated predictor is controlled for \citep{conger1974suppression,tzelgovhenik1991suppression}.

\begin{proposition}[Conditional Predictiveness]
\label{prop:cond_informativeness_of_s}
At every fixed assessor score $H=h$, the screener score $S$ is positively predictive of true quality $Q$ if $\theta<\theta_s/\theta_h$, carries no additional information about $Q$ if $\theta=\theta_s/\theta_h$, and is negatively predictive of $Q$ if $\theta>\theta_s/\theta_h$.
(Proof in Appendix~\ref{proof:cond_informativeness_of_s}.)
\end{proposition}

Equivalently, residualizing both $Q$ and $S$ on $H$ yields the scale-free partial correlation under Assumption~\ref{assump:model}:
\begin{equation}
\label{eq:partial-corr}
\rho_{QS\cdot H}
\;=\;
\frac{\theta_s-\theta\cdot\theta_h}{\sqrt{(1-\theta_h^2)(1-\theta^2)}},
\qquad\text{so}\qquad
\theta \;>\; \frac{\theta_s}{\theta_h}
\quad\Longleftrightarrow\quad
\rho_{QS\cdot H} \;<\; 0.
\end{equation}

The agreement parameter $\theta$ captures both the shared ability of the two stages to predict quality and the shared errors they make in their predictions.
At any given assessor score, a high screener score has two possible explanations: the candidate really is of high quality, or the screener and assessor made the same error in their prediction in the candidate's favor.
When agreement is below $\theta_s/\theta_h$, the quality explanation dominates, so a higher $S$ still corresponds to higher quality.
When agreement exceeds $\theta_s/\theta_h$, the shared-error explanation dominates, so a high $S$ means that the assessor's score was also inflated by that error, and less of it corresponds to higher quality.

\paragraph{Bayes-optimal selection policy.}
To be clear, above the critical agreement threshold, even though $S$ is negatively predictive of $Q$ given $H$, $S$ still carries useful information about $Q$ through the shared-error component.
If the joint distribution of scores and quality were known, a Bayes-optimal second stage would incorporate both scores by ranking and selecting candidates on posterior expected quality $\E[Q\mid S=s,H=h]=\beta_h h - |\beta_s|s$ (placing a negative weight $\beta_s<0$ on $s$).
Estimating \eqref{eq:bayes-second-stage}, however, requires $Q$-labels to recover $\theta_s$ and $\theta_h$.
In the ground-truth-scarce settings we study, firms may have no way to detect a negative $\beta_s$, motivating a selection policy where the assessor selects on $H$ alone.

\subsection{Fixed Cutoff: Screening vs. Random Shortlisting}
\label{subsec:helpful-harmful}

We first compare screening with random shortlisting at the same assessor workload and cutoff (Table~\ref{tab:policy-comparisons}, first row).
Under both policies, Stage~1 forwards the same expected share $r(\tau_s)$ of candidates to the assessor, who then applies the same assessor cutoff $H>\tau_h$ to the shortlist without any cap or quota on total selections.
As we will show, below the critical agreement threshold $\theta < \theta_s / \theta_h$, screening always helps improve the expected quality of the selected group.
Above the critical agreement threshold $\theta > \theta_s / \theta_h$, screening can help or harm the expected quality of the selected group, depending on the cutoffs $\tau_s$ and $\tau_h$.

Formally, define the quality gain from screening $\Delta(\tau_s,\tau_h)$ and the harmful cutoff region $\calT$ as
\begin{equation}
\label{eq:delta-def}
\Delta(\tau_s,\tau_h)
\;=\;
\E[Q\mid S>\tau_s,\,H>\tau_h]
\;-\;
\E[Q\mid H>\tau_h],
\qquad
\calT \;=\; \bigl\{(\tau_s,\tau_h)\in\R^2 : \Delta(\tau_s,\tau_h) < 0\bigr\}.
\end{equation}
The first term in $\Delta(\tau_s,\tau_h)$ is the expected quality of the selected group under screening.
The second term is that of the random-shortlisting policy. 
Note that because random shortlisting leaves the quality distribution among shortlisted candidates unchanged, its expected selected quality equals that of bypassing the screener.
Screening improves expected selected quality if $\Delta>0$ and lowers it if $\Delta<0$.
The harmful cutoff region $\calT$ is the set of cutoff pairs $(\tau_s,\tau_h)$ where screening lowers expected selected quality---i.e., $\Delta<0$.

\begin{proposition}[When Screening Helps or Harms]
  \label{prop:harmful_screener}
  If $\theta\le\theta_s/\theta_h$, then $\calT=\varnothing$, and screening strictly increases expected selected quality at every finite cutoff pair $(\tau_s,\tau_h)\in\R^2$.
  If $\theta>\theta_s/\theta_h$, then $\calT\ne\varnothing$, and screening decreases expected selected quality at some finite cutoff pairs.
  (Proof in Appendix~\ref{proof:harmful_screener}.)
  \end{proposition}

  At or below the critical agreement threshold, screening improves quality at every finite cutoff pair.
Above the threshold, harm is possible, but whether it occurs depends on the cutoffs.
  
  To see why, it's helpful to decompose the conditional mean in Proposition~\ref{prop:cond_informativeness_of_s} in terms of the assessor score and the screener's residual score.
  \begin{equation}\label{eq:posterior-residual}
  \E[Q\mid S,H]=\theta_h H+\beta_s(S-\theta H).
  \end{equation}
  Here $S-\theta H$ is the screener's residual score: the part of its score left after subtracting the prediction $\E[S\mid H]=\theta H$.
  Its coefficient $\beta_s$ measures the associated change in quality at a fixed $H$.
  Using this decomposition, the quality gain can be rewritten as:
  \begin{equation}\label{eq:delta-expectation-decomp}
  \begin{aligned}
  \Delta(\tau_s,\tau_h)
  ={}&\underbrace{\theta_h\!\left\{
  \E[H\mid S>\tau_s,H>\tau_h]-\E[H\mid H>\tau_h]
  \right\}}_{\text{composition gain}}\\
  &+\underbrace{\beta_s\E[S-\theta H\mid S>\tau_s,H>\tau_h]}_{\text{residual screening effect}}.
  \end{aligned}
  \end{equation}

  There are two terms in the quality gain: the composition gain and the residual screening effect.
\begin{enumerate}
\item \textbf{The composition gain (always strictly positive):} The first term is the \emph{composition gain} from shortlisting candidates with higher screener scores.
Because $S$ and $H$ are positively correlated, screening shifts the selected pool toward higher assessor scores.
Since $\theta_h > 0$, this term is strictly positive at finite cutoffs.
\item \textbf{The residual screening effect (flips sign at $\theta^\star$):} The second term is the \emph{residual screening effect}, which captures how screening changes the quality of candidates within those assessor scores.
Its sign is exactly the sign of $\beta_s$ in Proposition~\ref{prop:cond_informativeness_of_s}, where $\beta_s$ is positive if $\theta < \theta_s / \theta_h$, negative if $\theta > \theta_s / \theta_h$.
\end{enumerate}

Below the critical agreement threshold, both the composition gain and the residual screening effect raise quality.
At the threshold, the residual effect is zero but the composition gain remains strictly positive.
Above the critical agreement threshold, the composition gain remains positive but the residual screening effect becomes a loss.
Screening is harmful precisely when this \emph{residual loss exceeds the composition gain}.
This explains why higher $S$ scores are “locally” worse for expected $Q$ at every $H = h$ (Proposition~\ref{prop:cond_informativeness_of_s}), but when we aggregate over all $H > \tau_h$, the overall quality can still increase due to the composition effect.%
\footnote{%
This is a continuous-score analogue of Simpson's paradox: screening can lower expected quality at every fixed assessor score yet improve average selected quality by shifting selection toward higher assessor scores.%
}

The next proposition locates the frontier between harmful and helpful cutoff pairs when $\theta>\theta^\star$.

\begin{proposition}[Unique Increasing Cutoff Frontier]
\label{prop:single_crossing}
If $\theta>\theta_s/\theta_h$, there exists a unique continuously differentiable function $c:\R\to\R$ such that, for every finite assessor cutoff $\tau_h$,
\[
\Delta(\tau_s,\tau_h)
\begin{cases}
< 0, & \tau_s < c(\tau_h),\\
= 0, & \tau_s = c(\tau_h),\\
> 0, & \tau_s > c(\tau_h).
\end{cases}
\]
In addition, $c'(\tau_h)>0$ for every $\tau_h\in\R$, and $\calT=\{(\tau_s,\tau_h)\in\R^2 : \tau_s < c(\tau_h)\}$.
(Proof in Appendix~\ref{proof:single_crossing}.)
\end{proposition}

\begin{figure}[tbp]
\FIGURE
{\includegraphics[width=0.96\textwidth]{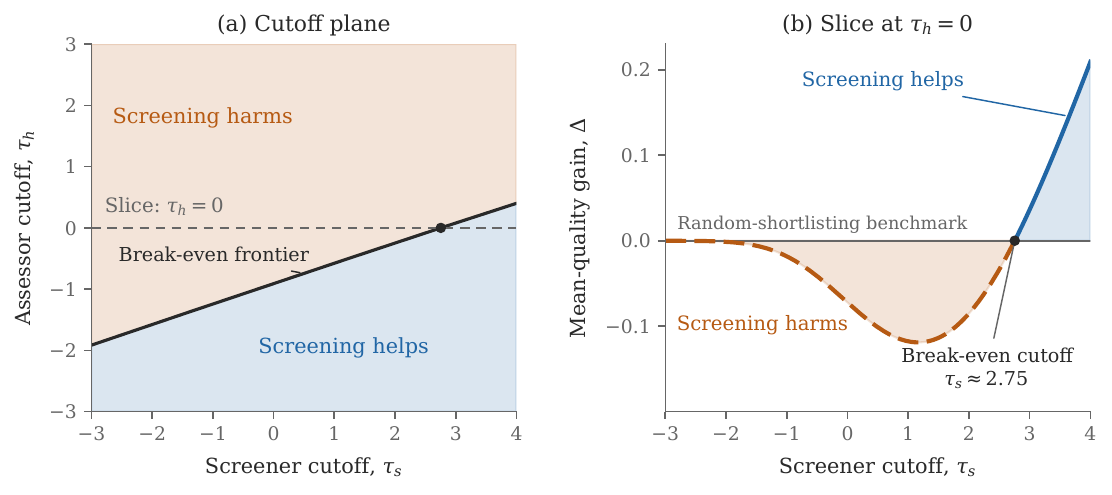}}
{Helpful and Harmful Regions in the Cutoff Plane When $\theta>\theta_s/\theta_h$\label{fig:screening-cutoff-slice}}
{Both panels evaluate the Gaussian model at $(\theta,\theta_s,\theta_h)=(0.60,0.20,0.80)$, where $\theta^\star=0.25$.
Panel~(a) shows the harmful and helpful regions in the $(\tau_s,\tau_h)$ cutoff plane, separated by the unique, continuous, increasing break-even frontier $\tau_s=c(\tau_h)$: above and to the left of the frontier ($\tau_s<c(\tau_h)$), screening lowers expected selected quality ($\Delta<0$); below and to the right ($\tau_s>c(\tau_h)$), screening raises expected selected quality ($\Delta>0$).
Panel~(b) plots the slice $\Delta(\tau_s,0)$ at $\tau_h=0$, crossing zero at $c(0)\approx 2.75$ (a screener pass rate of about $0.29\%$).}
\end{figure}

Because the frontier $c(\tau_h)$ is strictly increasing (Figure~\ref{fig:screening-cutoff-slice}), a stricter assessor (higher $\tau_h$) widens the range of screener cutoffs that harm selection quality, whereas a more permissive assessor (lower $\tau_h$) makes screening more likely to improve selection quality.\footnote{%
Imposing an ordering restriction $\tau_s<\tau_h$ leaves the boundary $\theta^\star=\theta_s/\theta_h$ and non-emptiness of $\calT$ unchanged (Appendix~\ref{appx:ordered-thresholds}).}
At a fixed assessor cutoff, screening is harmful below $c(\tau_h)$ and helpful above it, where the composition gain overtakes the residual loss.
The crossing in Figure~\ref{fig:screening-cutoff-slice} requires a pass rate of just $0.29\%$; less restrictive screening can suffice when $\theta$ is closer to $\theta^\star$.

\paragraph{Mean selected quality versus total net value.}
Because the fixed-cutoff comparison holds workload $r(\tau_s)$ and $\tau_h$ fixed without a selection cap, screening and random shortlisting select different population shares, $\pi(\tau_s,\tau_h;\theta)$ versus $r(\tau_s)\overline\Phi(\tau_h)$.
If each selected case yields net value $Q-q_0$ relative to a reservation quality $q_0$ (capturing the cost of a bad hire or wrongful removal), expected net value per case is $\pi(\E[Q\mid S>\tau_s,H>\tau_h]-q_0)$ versus $r(\tau_s)\overline\Phi(\tau_h)(\E[Q\mid H>\tau_h]-q_0)$: whenever $q_0\ge\E[Q\mid S>\tau_s,H>\tau_h]$, $\Delta<0$ lowers total net value as well as mean quality, while at lower $q_0$ a harmful screening policy trades lower quality per selection against higher volume.\footnote{%
At $(\tau_s,\tau_h)=(0,0)$ in Figure~\ref{fig:screening-cutoff-slice}, a $50\%$ random shortlist selects $25\%$ of clips at mean $0.64$~SD whereas screening selects $35\%$ at mean $0.57$~SD, lowering total expected net value whenever $q_0>0.39$~SD and lowering average quality per removal at every $q_0$.}

\subsection{Fixed Selection Quota: Screening vs. Full Assessment}
\label{sec:matched-size}

In Proposition~\ref{prop:harmful_screener}, we hold the assessor workload and cutoff fixed, but the size of the final selected pool may differ.
We now fix the size of the final selected pool and ask whether screening can reduce assessor workload while improving quality relative to the assessor evaluating everyone.
Under this fixed selection quota constraint, stricter screening requires a less selective assessor, which means that candidates ``removed'' by the screener must be ``replaced'' by the assessor to fill the quota.
We fix a target final selection probability $\pi_0\in(0,1)$ and vary the two cutoffs subject to
\[
\pi(\tau_s,\tau_h;\theta)=\pi_0.
\]
Assessor workload is the shortlist share $r(\tau_s)$, which decreases as the screener cutoff increases.
Full assessment selects the highest-scoring $\pi_0$ share by $H$, with $\tau_s=-\infty$ and $\tau_h=\Phi^{-1}(1-\pi_0)$.

To understand the selection quality consequences, consider raising the screener cutoff.
This removes some candidates who would otherwise pass the assessor.
Maintaining the quota then requires lowering the assessor cutoff, admitting replacements with higher screener scores but lower assessor scores than the removed candidates.
Whether this exchange improves quality depends on the conditional predictiveness established in Proposition~\ref{prop:cond_informativeness_of_s}: does the higher screener score provide enough favorable information about quality, beyond the assessor score, to compensate for the lower assessor score?

\begin{proposition}[Workload and quality at a fixed selection size]\label{prop:matched_size_optimum}
  Fix a final selection probability $\pi_0\in(0,1)$.
  If $\theta<\theta_s/\theta_h$, some finite-cutoff policies both reduce assessor workload and improve expected selected quality relative to evaluating everyone.
  If $\theta\ge\theta_s/\theta_h$, every reduction in assessor workload along the fixed-quota threshold family strictly lowers expected selected quality.
(Proof in Appendix~\ref{proof:matched_size_optimum}.)
  \end{proposition}

\begin{figure}[tbp]
\FIGURE
{\includegraphics[width=0.96\textwidth]{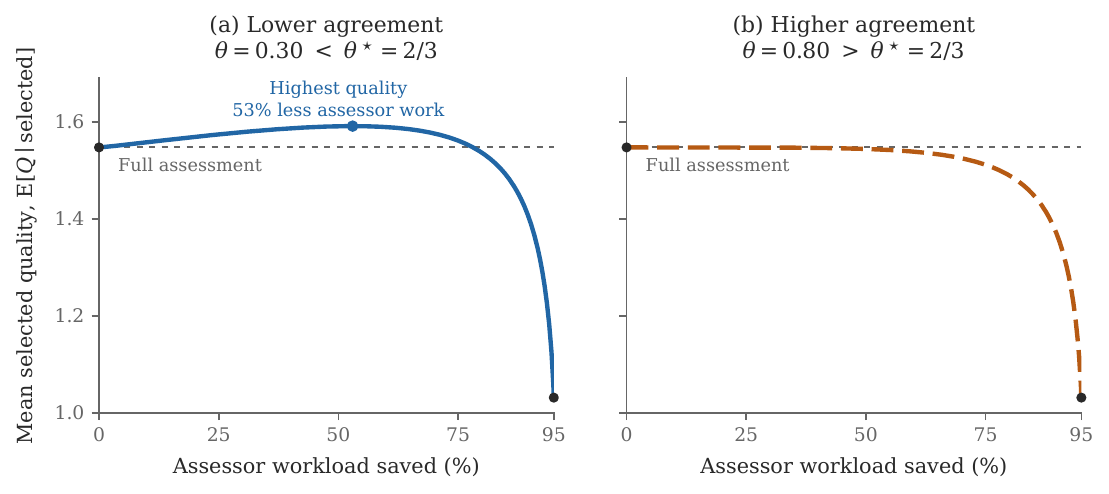}}
{Screening Can Improve Quality at a Fixed Quota Only Below the Agreement Threshold\label{fig:fixed-quota-quality}}
{Both panels fix $\theta_s=0.50$, $\theta_h=0.75$, and final selection share $\pi_0=0.05$, so $\theta^\star=2/3$.
Agreement is $\theta=0.30$ on the left and $\theta=0.80$ on the right.
Horizontal axes measure assessor workload saved relative to assessing everyone, $1-r(\tau_s)=\Phi(\tau_s)$, with $\tau_h$ adjusted at each point so $\pi(\tau_s,\tau_h;\theta)=0.05$; gray dashed lines mark full-assessment quality ($1.547$~SD).
Left panel ($\theta=0.30<\theta^\star$): expected quality peaks at $1.591$~SD while saving $53\%$ of assessor work.
Right panel ($\theta=0.80>\theta^\star$): quality falls throughout as workload is saved, reaching screener-only selection at $95\%$ saved work.}
\end{figure}

Below $\theta^\star$, higher $S$ carries favorable information about quality at a given $H$ ($\beta_s>0$).
A sufficiently permissive screener therefore improves the allocation: it removes candidates with very low screener scores while requiring only a slight reduction in $\tau_h$ to replace them, so the replacements' higher $S$ more than compensates for their slightly lower $H$.
As screening becomes stricter, however, the assessor must keep relaxing $\tau_h$ to fill the quota, so expected quality along the fixed-quota curve first rises to its unique finite maximum and then falls (Figure~\ref{fig:fixed-quota-quality}, left panel).\footnote{%
Even below $\theta^\star$, that optimum's quality gain fades well before agreement reaches the boundary: for $(\theta_s,\theta_h)=(0.50,0.75)$ and $\pi_0=0.05$, the maximum gain over full assessment falls tenfold from $0.044$~SD at $\theta=0.30$ to $0.0045$~SD at $\theta=0.50$.}

At or above $\theta^\star$, the replacements' higher screener scores cannot compensate for their lower assessor scores.
Because $\beta_s\le 0$ and $\beta_h>0$, trading higher $S$ for lower $H$ strictly reduces expected quality, and every reduction in assessor workload entails a strict quality loss (Figure~\ref{fig:fixed-quota-quality}, right panel).

The equality case $\theta=\theta^\star$ illustrates why the boundary belongs to opposite sides in Propositions~\ref{prop:harmful_screener} and~\ref{prop:matched_size_optimum}.
At $\theta=\theta^\star$, expected quality depends only on the assessor score, $\E[Q\mid S,H]=\theta_h H$.
With a fixed assessor cutoff, screening still produces a positive composition gain by shifting the selected pool toward higher assessor scores above $\tau_h$.
With a fixed selection quota $\pi_0$, evaluating everyone already selects the highest-$H$ candidates needed to fill $\pi_0$; any finite screen $S>\tau_s$ excludes some of those top-$H$ candidates and replaces them with candidates who have strictly lower $H$.
The same screener therefore improves average quality in the fixed-cutoff comparison while lowering it in the fixed-quota comparison.

\subsection{Fixed Quota and Workload: Screening vs. Random Shortlisting}
\label{sec:matched-workload-quota}

Now suppose the organization cannot afford full assessment: it has a budget to assess a share $r$ of incoming candidates, and it must still fill a quota $\pi=\pi(\tau_s,\tau_h;\theta)$.
Should it shortlist by $S>\tau_s$ or at random?

Both policies must select the same fraction $q=\pi/r$ of their assessed candidates, so a random shortlist of share $r$ matches the final quota $\pi$ by applying the assessor cutoff
\[
\tau_h^{\mathrm{rnd}} \;=\; \Phi^{-1}(1-q).
\]
Because positive agreement ($\theta>0$) shifts the screened shortlist toward higher assessor scores, the random shortlist must use a strictly lower cutoff to fill the quota: $\tau_h^{\mathrm{rnd}}<\tau_h$.
Define the quality gain relative to this workload- and quota-matched benchmark as
\[
\Delta_{\mathrm{quota}}
\;=\;
\E[Q\mid S>\tau_s,\,H>\tau_h]
\;-\;
\E[Q\mid H>\tau_h^{\mathrm{rnd}}].
\]

\begin{proposition}[Equal Workload and Final Selection Size]
\label{prop:matched_workload_quota}
At the same expected assessor workload $r=\overline\Phi(\tau_s)$ and final selection size $\pi=\pi(\tau_s,\tau_h;\theta)$, screening yields strictly higher expected selected quality than independent random shortlisting ($\Delta_{\mathrm{quota}}>0$) at every finite cutoff pair $(\tau_s,\tau_h)\in\R^2$, including when $\theta\ge\theta_s/\theta_h$.
(Proof in Appendix~\ref{proof:matched_workload_quota}.)
\end{proposition}

The distinction from Proposition~\ref{prop:matched_size_optimum} is the pool available to the assessor.
Full assessment makes every candidate available to the assessor.
Random shortlisting instead excludes a random fraction $1-r$ of the pool and requires a lower assessor cutoff to fill the same quota.
Under the Gaussian model, screening yields a better selected pool than this constrained random-shortlisting policy even when its residual screening effect is negative.
At or above $\theta^\star$, screening lowers quality relative to evaluating everyone yet still improves on random shortlisting at the same workload and final quota; when the assessor cutoff $\tau_h$ instead remains fixed across policies without a quota cap, final selection sizes can differ, as in Proposition~\ref{prop:harmful_screener}.

\subsection{Robustness to Alternative Distributions Using Copulas}
\label{subsec:copula-simulations}

So far, our formal results have relied on the assumption that $(Q,S,H)$ follows a multivariate Gaussian distribution.
Because selection happens in the upper tails $\{S>\tau_s,H>\tau_h\}$, it is natural to ask if results hold if the quality/scores are heavily right-skewed (a few superstar hires or severe harm among many ordinary cases) or if the screener and assessor scores cluster together much more tightly in the upper or lower tail than a Gaussian distribution allows.
We examine robustness to skewed marginals and non-Gaussian tail dependence using copulas.
By Sklar's theorem, any joint distribution $F_{Q,S,H}$ with continuous marginals $F_Q$, $F_S$, and $F_H$ can be written uniquely as
\[
F_{Q,S,H}(q,s,h) \;=\; C\bigl(F_Q(q),\,F_S(s),\,F_H(h)\bigr),
\]
where the copula $C$ captures the dependence structure among $Q$, $S$, and $H$ \citep{sklar1959fonctions,nelsen_introduction_2006}.
This factorization lets us vary the marginal distributions and the dependence structure separately.

We consider four copula specifications: Gaussian, Student-$t_5$, upper-tail vine, and lower-tail vine.
The Gaussian copula has no asymptotic tail dependence; the Student-$t_5$ copula exhibits symmetric tail dependence in both upper and lower tails; and the upper- and lower-tail C-vines model asymmetric tail dependence in the $S$--$H$ relationship among high scores and low scores, respectively \citep{joe_dependence_2014}.
For the marginal distributions of $(Q,S,H)$, we consider symmetric Gaussian and right-skewed Exponential marginals.

For a Gaussian copula, Proposition~\ref{prop:gaussian_copula_rank} (Appendix~\ref{proof:gaussian_copula_rank}) extends the results on the boundary between possible harm and no harm to arbitrary continuous marginal distributions with finite expected quality, $\E[|Q|]<\infty$.
The critical agreement threshold uses correlations between latent normal scores, $\rho^\star=\rho_s/\rho_h$, which generally differ from Pearson correlations on the original scales.
At or below this threshold, screening also improves the selected quality distribution in the sense of first-order stochastic dominance (Appendix~\ref{proof:gaussian_copula_rank}).
Above this threshold, screening can harm selection quality compared to random shortlisting.
For the non-Gaussian copula specifications, we turn to Monte Carlo simulation.

\paragraph{Simulation design.}
We simulate the fixed-cutoff comparison: screening versus random shortlisting at the same assessor workload and assessor cutoff.
Each of the eight copula--marginal combinations is evaluated at two agreement levels (high vs. low).
We fit the copula parameters to target Pearson quality correlations $(\theta_s,\theta_h)=(0.35,0.70)$ and agreement $\theta=0.30$ or $0.70$.
These lie below and above the jointly Gaussian model's critical agreement threshold, $\theta^\star=0.50$.
Matching Pearson correlations makes overall linear associations comparable across designs, though it does not make $\theta_s/\theta_h$ an exact theoretical boundary for non-Gaussian distributions.
For each distribution, we test for harmful cutoffs at higher agreement.

For each design, we draw $N=500{,}000$ candidates under $20$ independent seeds.
We standardize each variable to sample mean zero and variance one, so quality gains are in standard deviations of $Q$, and represent screener and assessor cutoffs using pass rates $p_s,p_h\in\{0.05,0.10,0.20,\ldots,0.90,0.95\}$.
The cutoffs are the sample $(1-p_s)$ quantile of $S$ and $(1-p_h)$ quantile of $H$.
Thus $p_s$ measures assessor workload, while $p_h$ is the share that would pass the assessor cutoff before screening.
At each cutoff pair, we estimate the screening gain $\Delta$ in \eqref{eq:delta-def} by subtracting mean quality among cases with $H>\tau_h$ (i.e., random shortlisting) from mean quality among cases with both $S>\tau_s$ and $H>\tau_h$.
Table~\ref{tab:copula-sim} reports each design's minimum and maximum estimated gain over the cutoff grid, averaged across seeds; Appendix~\ref{sec:copula-design-details} provides additional details on the procedure and specifications.

\begin{table}[!htbp]
\TABLE
{Copula Simulation Results\label{tab:copula-sim}}
{\begin{tabular}{lllrr}
\toprule
Agreement & Marginal & Copula & min $\Delta$ & max $\Delta$ \\
\midrule
$\theta=0.30$ & Gaussian & Gaussian & $0.004\;(0.001)$ & $0.659\;(0.007)$ \\
 &  & Student $t_{5}$ & $0.010\;(0.000)$ & $0.766\;(0.006)$ \\
 &  & Vine upper-tail & $0.006\;(0.001)$ & $0.925\;(0.009)$ \\
 &  & Vine lower-tail & $0.005\;(0.000)$ & $0.466\;(0.007)$ \\
\cmidrule(lr){2-5}
 & Exponential & Gaussian & $0.006\;(0.001)$ & $0.868\;(0.010)$ \\
 &  & Student $t_{5}$ & $0.005\;(0.000)$ & $1.069\;(0.012)$ \\
 &  & Vine upper-tail & $0.017\;(0.001)$ & $1.034\;(0.017)$ \\
 &  & Vine lower-tail & $0.002\;(0.000)$ & $0.671\;(0.011)$ \\
\cmidrule(lr){1-5}
$\theta=0.70$ & Gaussian & Gaussian & $-0.092\;(0.006)$ & $0.645\;(0.007)$ \\
 &  & Student $t_{5}$ & $-0.055\;(0.005)$ & $0.693\;(0.007)$ \\
 &  & Vine upper-tail & $-0.015\;(0.002)$ & $1.113\;(0.007)$ \\
 &  & Vine lower-tail & $-0.333\;(0.010)$ & $0.230\;(0.003)$ \\
\cmidrule(lr){2-5}
 & Exponential & Gaussian & $-0.167\;(0.009)$ & $0.851\;(0.011)$ \\
 &  & Student $t_{5}$ & $-0.099\;(0.005)$ & $0.995\;(0.008)$ \\
 &  & Vine upper-tail & $-0.050\;(0.006)$ & $1.182\;(0.012)$ \\
 &  & Vine lower-tail & $-0.624\;(0.015)$ & $0.512\;(0.004)$ \\
\bottomrule
\end{tabular}
}
{\NOTE{Note.} $\Delta$ is the gain in expected selected quality from screening relative to random shortlisting at the same assessor workload and cutoff, in SDs of $Q$.
Columns report the mean of each seed's minimum and maximum estimated gain over the cutoff grid, with across-seed SDs in parentheses ($20$ seeds; $N=500{,}000$ per seed).
All designs target Pearson quality correlations $(\theta_s,\theta_h)=(0.35,0.70)$.
Target agreement levels $\theta=0.30$ and $\theta=0.70$ straddle the Gaussian critical agreement threshold $\theta^\star=0.50$.}
\end{table}

\begin{figure}[tbp]
\FIGURE
{\includegraphics[width=0.94\textwidth]{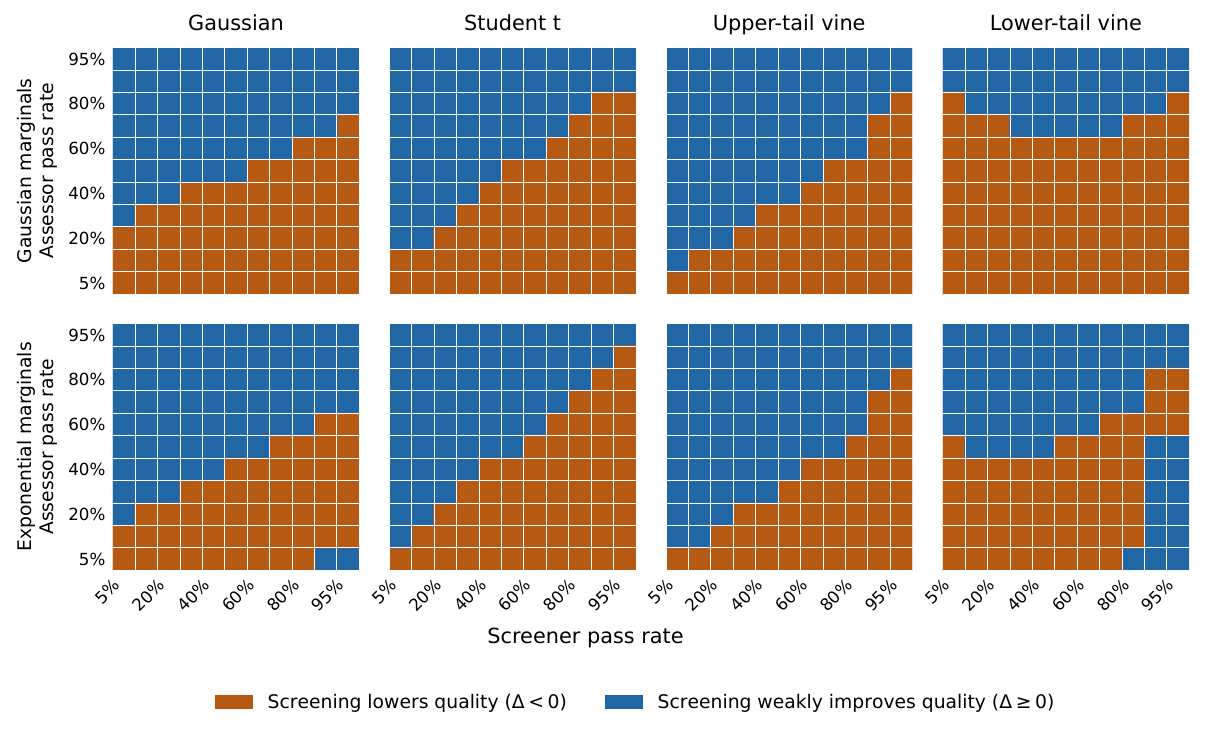}}
{Harmful Cutoffs Under Alternative Distributions at High Agreement\label{fig:copula-sim-harmful-heatmap}}
{Orange cells show cutoff pairs where screening lowers selection quality relative to random shortlisting at the same assessor workload and cutoff ($\widehat\Delta<0$); blue cells show pairs where screening weakly improves selection quality ($\widehat\Delta\ge0$).
The target correlation parameters are $(\theta_s,\theta_h,\theta)=(0.35,0.70,0.70)$.
The Gaussian model's critical agreement threshold is $\theta^\star=0.50$.
Appendix~\ref{sec:copula-binary} displays the magnitudes of quality gains and losses.}
\end{figure}

\paragraph{Simulation results.}
At higher agreement $\theta=0.70$, every distribution has both harmful and helpful cutoff regions, meaning that screening improves selection quality at some cutoff pairs and harms it at others (Table~\ref{tab:copula-sim} and Figure~\ref{fig:copula-sim-harmful-heatmap}).
The largest estimated loss on the grid ranges from $0.015$~SD under the Gaussian-marginal upper-tail vine to $0.624$~SD under the Exponential-marginal lower-tail vine.
At lower agreement $\theta=0.30$, screening improves quality at every tested cutoff pair across all tested distributions.
These extensions show that harmful screening persists beyond the joint Gaussian distributional assumptions.

\section{How Common Human--AI Design Choices Create Excess Agreement}
\label{sec:mechanisms}
Having established that excess agreement can cause screening to harm selection quality, we now discuss how common human--AI design choices can create this excess agreement.
Excess agreement ($\theta>\theta^\star$) requires the screener to reproduce the assessor's errors disproportionately to the assessor's information about quality.
To see why, suppose the screener score is simply a noisy copy of the assessor score:
\[
S \;=\; \theta H + \sqrt{1-\theta^2}\,\varepsilon,
\qquad
\varepsilon\sim\mathcal{N}(0,1),\quad \varepsilon \perp (Q,H).
\]
Its quality correlation is $\theta_s=\theta\cdot\theta_h$, placing it exactly at the critical agreement threshold $\theta=\theta_s/\theta_h=\theta^\star$ (Appendix~\ref{appx:geometry}).
To exceed the critical agreement threshold, the screener must reproduce the assessor's errors disproportionately closely relative to the information it captures about quality.
Proxy-target training, feature convergence between the screener and assessor, and assessor anchoring on the screener's score can each push the screener above the critical agreement threshold.

\begin{table}[tbp]
\TABLE
{Ground Truth and Proxy Training Targets in Two-Stage Pipelines\label{tab:domains-expanded}}
{\begin{tabular}{>{\raggedright\arraybackslash}p{2.2cm} >{\raggedright\arraybackslash}p{2.4cm} >{\raggedright\arraybackslash}p{2.3cm} >{\raggedright\arraybackslash}p{3.4cm} >{\raggedright\arraybackslash}p{4.4cm}}
\toprule
\textbf{Domain (Target $Q$)} & \textbf{Screener $S$} & \textbf{Assessor $H$} & \textbf{Why ground truth is scarce} & \textbf{Proxy targets used} \\
\midrule
Hiring (job performance) & Candidate screen; ML ranking & Interviews; hiring panel & Performance is measured imperfectly and only among hires. & Recruiter clicks and responses \citep{geyik_talent_2018,ramanath_deep_2018}; manager ratings \citep{raghavan2020mitigating,vandenbroek2021machine} \\
\addlinespace[3pt]
Content moderation (platform harm) & Keyword rules; ML triage & Human moderator review & Long-run harm of unflagged or removed posts is rarely audited. & Historical moderator removal actions \citep{chandrasekharan2019hybrid,chandrasekharan2019crossmod} \\
\addlinespace[3pt]
Child welfare (risk to child) & Hotline intake risk score & Call screener; field worker & Administrative outcomes depend on agency interventions. & Placement, re-referral, and expert-consistency labels \citep{chouldechova2018casestudy,coston2020counterfactual,dearteaga2018selective,dearteaga2025expertconsistency} \\
\midrule
\multicolumn{5}{l}{\emph{Illustrative operational workflows under selective observation}} \\
\addlinespace[2pt]
Tax compliance (evasion) & Return anomaly score & Field tax audit & Unaudited returns generate no evasion finding. & Past audit adjustments \\
\addlinespace[2pt]
AML / KYC (laundering) & Transaction alert rule & Compliance analyst & Dismissed alerts receive no investigation. & Escalation or SAR filings \\
\addlinespace[2pt]
Cybersecurity SOC (breach) & Alert triage model & Security analyst & Ignored alerts are rarely traced unless a breach surfaces. & Analyst escalation labels \\
\bottomrule
\end{tabular}}
{\NOTE{Note.} Upper rows synthesize documented deployments from the cited studies; lower rows illustrate analogous workflows where unreviewed cases lack outcome labels \citep{lakkaraju2017selective,kleinberg2018human,wei2021selective,chen2023selectively} or observed labels proxy imperfectly for $Q$ \citep{obermeyer2019dissecting,fogliato2021arrest}.}
\end{table}

\subsection{Proxy-Target Training on Assessor Decisions}
\label{subsec:proxy-training}

When ground truth quality labels are scarce, it is common to train the screener to predict assessor scores or decisions, as documented in talent search \citep{geyik_talent_2018,ramanath_deep_2018} and content moderation \citep{chandrasekharan2019crossmod}.\footnote{%
An analogous tradeoff arises in knowledge distillation, where maximizing fidelity to a teacher network need not maximize ground-truth test accuracy \citep{stanton2021dkd,nagarajan2023disobey,guo2024rethinking}.
Appendix~\ref{sec:kd-appendix} explains the connection and why our sequential-selection theorem does not apply directly.}
Table~\ref{tab:domains-expanded} describes settings in which organizations rely on assessor decisions or other proxies for quality.\footnote{%
Our setting is stricter than the standard selective-labels setup, where outcomes are observed for all approved cases \citep{lakkaraju2017selective,dearteaga2018selective}.
Even among selections, quality can be too delayed, noisy, or sparse to train the screener.}
Such training rewards the prediction of both true quality and systematic errors.
Which component is easier to predict determines whether agreement crosses the critical threshold.

For illustration, consider a population least-squares construction that separates the quality and error components (Appendix~\ref{appx:proxy-training}).
Write the standardized assessor score as
\[
H \;=\; \theta_h Q + \sqrt{1-\theta_h^2}\,\varepsilon_h,
\qquad
\varepsilon_h\perp Q.
\]
Let $(U_q,U_e,V_q,V_e)$ be independent standard normal variables.
The screener observes $(U_q,U_e)$ but cannot observe $(V_q,V_e)$, and
\begin{align}
Q &= \sqrt{r_q}\,U_q + \sqrt{1-r_q}\,V_q,
&
\varepsilon_h &= \sqrt{r_e}\,U_e + \sqrt{1-r_e}\,V_e,
\label{eq:proxy-features}
\end{align}
where $r_q\in(0,1)$ and $r_e\in[0,1)$.
Thus $r_q$ is the share of quality variance explained by the screener's features, and $r_e$ is the share of assessor-error variance they explain.

Training on assessor scores and standardizing the fitted predictions gives
\begin{equation}
\theta \;=\; \Corr(S,H) \;=\; \sqrt{D},
\qquad
\theta_s \;=\; \Corr(S,Q) \;=\; \frac{\theta_h r_q}{\sqrt{D}},
\label{eq:proxy-training-correlations}
\end{equation}
where $D=\theta_h^2 r_q+(1-\theta_h^2)r_e$.
The difference that determines which side of the critical threshold the screener occupies is
\begin{equation}
\theta_s-\theta\cdot\theta_h
\;=\;
\frac{\theta_h(1-\theta_h^2)(r_q-r_e)}{\sqrt{D}}.
\label{eq:proxy-training-gap}
\end{equation}
The proxy-trained screener therefore crosses above $\theta^\star$ exactly when $r_e>r_q$: its features explain a larger share of assessor-error variance than of quality variance.

This imbalance can arise when quality depends on context missing from the training data, while the assessor's shortcuts are easy to learn.
For example, in content moderation, contextual harm can be difficult to infer even though alarming opening frames are easy to detect.

\begin{runningexample}{How Proxy Training Produces Excess Agreement}
In the moderation example, let the assessor's quality correlation be $\theta_h=0.80$.
Consider two screeners trained on past moderator decisions.
Equation~\eqref{eq:proxy-training-correlations} gives each screener's accuracy and agreement:
\begin{itemize}
\item \textbf{Opening-frame features:} These features explain $r_q=20\%$ of true harm variance and $r_e=60\%$ of moderators' five-second shortcut variance.
They produce screener accuracy $\theta_s=0.27$ and agreement $\theta=0.59$, above the critical agreement threshold $\theta^\star=0.34$.
\item \textbf{Full-video transcript features:} These features explain $r_q=30\%$ of true harm variance and $r_e=10\%$ of opening-frame error variance.
They yield $\theta_s=0.50$ and $\theta=0.48<\theta^\star=0.63$.
\end{itemize}
\end{runningexample}

\subsection{Feature Convergence Across Stages}
\label{subsec:feature-convergence}

Agreement can also rise when teams adjust the screener's features to match the cues assessors find informative.
Reducing disagreements in this way increases overlap between the stages without necessarily improving the screener's accuracy.
Ethnographic work on AI hiring documents the co-evolution of algorithmic tools and expert routines \citep{vandenbroek2021machine}.
In the content moderation example, emphasizing opening-frame features because they predict moderator decisions makes both stages rely on the same narrow evidence.

\subsection{Assessor Anchoring on the Screener's Score}
\label{subsec:assessor-anchoring}

Algorithmic advice can shift human decision criteria and encourage acceptance of mistaken recommendations \citep{parasuraman2010complacency,dearteaga2020humans,bansal2021whole,bucinca2021trust,green2021algorithmic}.
This changes both inter-stage agreement and assessor accuracy.

Let $H_0$ be the assessor's unassisted score, with accuracy $\theta_{h,0}$ and agreement $\theta_0$ with the screener.
Represent the assessor's reliance on the screener score by linear weighting:
\[
H(\alpha) \;=\; (1-\alpha)H_0+\alpha S,
\qquad
0<\alpha<1.
\]
As reliance increases, agreement rises throughout.
When the screener initially adds complementary information, assessor accuracy rises until agreement reaches the critical threshold.

\begin{corollary}[Assessor Anchoring]
\label{cor:assessor-anchoring}
Let $(Q,S,H_0)$ satisfy Assumption~\ref{assump:model} with $\theta_{h,0}\ge\theta_s>0$ and $0<\theta_0<1$, and let $H(\alpha)=(1-\alpha)H_0+\alpha S$ for $\alpha\in(0,1)$.
Writing $v_\alpha=(1-\alpha)^2+\alpha^2+2\alpha(1-\alpha)\theta_0$, the resulting correlations are
\[
\theta(\alpha) \;=\; \frac{(1-\alpha)\theta_0+\alpha}{\sqrt{v_\alpha}},
\qquad
\theta_h(\alpha) \;=\; \frac{(1-\alpha)\theta_{h,0}+\alpha\theta_s}{\sqrt{v_\alpha}}.
\]
The pipeline lies strictly above the critical agreement threshold if and only if
\begin{equation}
\theta(\alpha) \;>\; \frac{\theta_s}{\theta_h(\alpha)}
\quad\Longleftrightarrow\quad
\alpha \;>\; \alpha_c
\;\equiv\;
\frac{\theta_s-\theta_0\cdot\theta_{h,0}}{(1-\theta_0)(\theta_s+\theta_{h,0})}.
\label{eq:anchoring-boundary}
\end{equation}
If the unassisted pipeline starts strictly below the critical agreement threshold ($\theta_0<\theta_s/\theta_{h,0}$), then $0<\alpha_c\le 1/2$: assisted assessor accuracy $\theta_h(\alpha)$ strictly increases up to $\alpha_c$ and decreases thereafter, while agreement $\theta(\alpha)$ strictly increases throughout.
If the pipeline starts on or above the critical agreement threshold, every $\alpha\in(0,1)$ places it strictly above the critical agreement threshold.
(Proof in Appendix~\ref{appx:assessor-anchoring}.)
\end{corollary}

For an initially complementary pipeline, let $\beta_{s,0}$ and $\beta_{h,0}$ be the regression coefficients in \eqref{eq:bayes-second-stage} using the unassisted score $H_0$.
The critical weight is $\alpha_c=\beta_{s,0}/(\beta_{s,0}+\beta_{h,0})$.
This is the relative weight on $S$ in the Bayes-optimal combination in \eqref{eq:bayes-second-stage}.
At $\alpha_c$, the assisted assessor's score captures all linear quality information in $(S,H_0)$.
Greater reliance on $S$ crosses the critical agreement threshold, so using the same score to shortlist candidates admits harmful cutoffs.

For an initially complementary pipeline, crossing the threshold need not make the assisted assessor worse than the unassisted assessor.
There is an interval of reliance weights above $\alpha_c$ over which assisted assessor accuracy still exceeds its unassisted level (Appendix~\ref{appx:assessor-anchoring}).
AI advice can therefore improve the assessor's accuracy even when using that AI to screen creates the possibility of lower selected quality.

\begin{runningexample}{Assessor Accuracy Can Improve Above the Critical Agreement Threshold}
Use the stage accuracies from Figure~\ref{fig:fixed-quota-quality}, $\theta_s=0.50$ and $\theta_{h,0}=0.75$, with baseline agreement $\theta_0=0.25$.
The unassisted pipeline is below $\theta^\star=2/3\approx0.67$.
\begin{itemize}
\item \textbf{Optimal reliance:} A weight of $\alpha_c=1/3$ on the AI score maximizes assessor accuracy at $\theta_h=0.82$, up from $0.75$.
The resulting pipeline is exactly at its updated critical agreement threshold, $\theta=\theta^\star=0.61$.
\item \textbf{Excess reliance with an accuracy gain:} Assessor accuracy remains above $0.75$ for $1/3<\alpha<0.60$.
At an equal $50$--$50$ blend, $\theta_h=0.79$, but agreement is $\theta=0.79>\theta^\star=0.63$.
The assisted assessor is more accurate, while the two-stage selection policy admits harmful cutoffs.
\end{itemize}
\end{runningexample}

\section{Monitoring and Mitigation Strategies}
\label{sec:scenarios}

\subsection{Monitoring Agreement When Quality Is Unobserved}
\label{sec:diagnostic-tiers}
\label{sec:partial-corr-diagnostic}

Inter-stage agreement $\theta=\Corr(S,H)$ is a key metric that firms can monitor and track over time. 
Estimating this ideally requires a small random sample of candidates from the initial pool, scored by both stages.
In cases where assessor scores are selectively observed for shortlisted candidates, estimating $\theta$ requires a selection adjustment, as we describe in Section~\ref{sec:empirical-case-study}.\footnote{%
The truncated-normal moment formulas of \citet{Tallis1961} support a model-based adjustment under a specified truncation scheme.}

Indeed, agreement alone does not reveal whether screening is harmful to selection quality.
Proposition~\ref{prop:harmful_screener} takes the accuracy of each stage as given and asks how much agreement makes harm possible.
A firm that lacks ground truth quality labels can turn the question around: given the observed agreement and cutoffs, how accurate would the screener have to be to improve on random shortlisting?

For deployment $j$, let $R_j$ denote the \emph{break-even accuracy ratio}: the value of $\theta_s/\theta_h$ at which screening and random shortlisting yield the same expected selected quality at the same assessor workload and cutoff.
For example, if $R_j=0.5$, the screener must be half as strongly correlated with quality as the assessor to break even.
Appendix~\ref{proof:single_crossing} derives $R_j$ by writing the difference in expected selected quality as
\begin{equation}
  \label{eq:break-even-ratio}
  \Delta_j
  =
  \underbrace{\frac{\theta_h z_{s,j}}{\pi_j}}_{>0}
  \left(\frac{\theta_s}{\theta_h}-R_j\right),
  \qquad
  R_j
  =
  \frac{\pi_j\lambda(\hat\tau_{h,j})-z_{h,j}}{z_{s,j}}.
  \end{equation}
  
  Here $\pi_j$ is the share of candidates who pass both stages, and $\lambda(t)=\phi(t)/\overline\Phi(t)$.
  The terms $z_{s,j}=-\partial\pi/\partial\tau_s$ and $z_{h,j}=-\partial\pi/\partial\tau_h$ measure how quickly the final selection probability falls when one cutoff rises and the other stays fixed.
  Screening improves expected selected quality when the \emph{actual} accuracy ratio $\theta_s/\theta_h$ exceeds $R_j$, breaks even when the two are equal, and lowers quality when the actual ratio falls below $R_j$.
  Under the Gaussian model, we can estimate $R_j$ from agreement and the two estimated cutoffs, without requiring quality labels.
  A high break-even ratio is a warning sign that warrants an audit of the screener.

\subsection{Auditing the Screener}
\label{subsec:quality-audits}

A firm may be able to observe enough outcomes to audit its screening policy before it has enough data to train the screener on $Q$ labels directly.
A firm that observes quality outcomes can randomly bypass the screener for a small sample from the full pool and compare the mean quality of final selections under the two policies at the same assessor cutoff.

Alternatively, regressing observed quality $Q$ on scores $(S,H)$ among final selections identifies the sign of $\beta_s$ in \eqref{eq:bayes-second-stage}.
Selection on these scores preserves their linear conditional slopes.\footnote{%
The regression requires a continuous assessor score $H$.
Outcome missingness among selections must not depend on quality residuals conditional on $(S,H)$.
High agreement and truncation can limit score variation and reduce precision in small samples.}
A negative coefficient on $S$ means that, among cases the assessor rates alike, higher screener scores predict lower quality.

These comparisons require quality observations only for the candidates ultimately selected under each policy.
Indeed, if the firm can obtain quality labels for a sufficiently large and representative sample of the initial candidate pool, it can train the screener to predict $Q$ directly.

\subsection{Design Levers to Reduce Excess Agreement}
\label{subsec:design-levers}

Moving below the critical agreement threshold requires the redesigned scores to satisfy
\[
\theta \;<\; \frac{\theta_s}{\theta_h}.
\]
The goal is to remove shared errors between the stages while preserving the information the screener contributes about quality.
Simply adding noise to the screener score does not reduce excess agreement, since both $\theta$ and $\theta_s$ fall in the same proportion, leaving their ratio $\theta/\theta_s$ unchanged.\footnote{
  Let $S'=S+\varepsilon$, with $\varepsilon\perp(Q,S,H)$ and variance $\sigma_\varepsilon^2>0$,
  $\Corr(S',H) = \frac{\theta}{\sqrt{1+\sigma_\varepsilon^2}}$,
  $\Corr(S',Q) = \frac{\theta_s}{\sqrt{1+\sigma_\varepsilon^2}}$.
  Both correlations fall in the same proportion, leaving their ratio $\theta/\theta_s$ unchanged.
}
Assessing the redesigned screener's accuracy requires a full-pool or appropriately weighted sample of quality labels.

\paragraph{Feature diversification.}
One approach is to provide informative features to the screener that the assessor does not use or have access to.
Features that capture quality beyond the assessor's usual evidence can lower $r_e$ relative to $r_q$ in \eqref{eq:proxy-training-gap}.
In the content moderation example, full-video transcripts and audio provide information that a moderator judging opening frames misses.
However, the benefit depends on preserving predictive information about $Q$; distinct features can still reproduce the same errors.

\paragraph{Training for quality while reducing shared errors.}
Another approach is to train a screener that explicitly penalizes agreement with the assessor's score while preserving prediction of $Q$.
Adversarial representation-debiasing methods \citep{zhang2018mitigating} offer one way to discourage shared error components.
Distinguishing useful agreement from shared errors requires quality observations.

\section{Empirical Case Study in Hiring}
\label{sec:empirical-case-study}
Our theoretical results show that a screener can be harmful to the selection process even when it is positively predictive of true quality.
How likely this is to happen depends on the agreement between the screener and the assessor as well as the cutoffs used in the selection process.
We use hiring data to estimate agreement across postings and the accuracy ratio each screener needs to break even with random shortlisting.

We use applicant tracking system (ATS) data from an HR analytics vendor covering eight U.S. technology firms.
The data contain recruiter screening decisions and subsequent hiring manager decisions for approximately $799{,}000$ application records across $3{,}608$ job postings.
The data also include candidate attributes, r\'esum\'es, and details of job postings.
Using these data, we estimate inter-stage agreement $\theta$ and the cutoffs $\tau_s$ and $\tau_h$ for each job.
Although we do not observe candidate quality $Q$, we use a conservative prior on $\theta_s$ and $\theta_h$ to estimate how often screening is harmful across feasible scenarios.

\subsection{Estimating Agreement, Selection Cutoffs, and the Break-Even Accuracy Ratio}
\label{sec:param_estimation}

The data contain binary screening decisions for all candidates and hiring manager decisions for shortlisted candidates.
The model, however, requires continuous scores for both stages for all candidates to estimate agreement and cutoffs.
We obtain estimates of continuous decision propensities by training two transformer-based ML models (BigBird) on r\'esum\'e and job posting text \citep{zaheer_big_2020}.
Both historical stages involve human decisions.
The first model predicts recruiter screening decisions, and the second predicts hiring manager decisions.
Because we only have hiring manager decisions for shortlisted candidates, the assessor model uses inverse propensity weighting to adjust for the selection bias \citep{SeamanWhite2013}.

We split the data by job posting, with $80\%$ of postings used for training, $10\%$ for validation, and $10\%$ held out for the empirical estimation and analysis; held-out AUC is $0.83$ for the screener model on the full held-out pool and $0.68$ for the assessor model among shortlisted applicants.
Appendix~\ref{sec:ml_models} provides additional details on the ML models and the assumptions required by inverse propensity weighting.
The two scores capture the components of the historical decisions predictable from the recorded text.

We use a Gaussian copula to model dependence among the screener score, the assessor score, and applicant quality within each posting.
The raw prediction scores can have different marginal distributions of any shape.
Within each held-out posting $j$, we rank-normalize both models' predictions across the full applicant pool and estimate their Pearson correlation, $\hat\theta_j$.
We express both cutoffs and latent quality $Q$ on the standardized normal scale.
We choose $\hat\tau_{s,j}$ to match the observed share of applicants shortlisted.
Given $\hat\tau_{s,j}$ and estimated agreement $\hat\theta_j$, we choose $\hat\tau_{h,j}$ to match the share of all applicants observed to pass both stages.

As Figure~\ref{fig:hiring-calibration-workflow} shows, these estimates identify each posting's break-even accuracy ratio $R_j$ in \eqref{eq:break-even-ratio}.
Screening lowers expected selected quality at the estimated cutoffs when $\theta_s/\theta_h<R_j$.
To assess how often this occurs across possible screener and assessor accuracies, we use a hierarchical prior on $\theta_s$ and $\theta_h$ as follows:
\[
\theta_s\sim\mathrm{Uniform}(0,1),
\qquad
\theta_h\mid\theta_s\sim\mathrm{Uniform}(\theta_s,1).
\]
This prior satisfies the assumption $0<\theta_s\le\theta_h<1$ --- i.e., both stages positively predict quality and the assessor is at least as accurate as the screener.
We draw $\HiringPriorDraws$ $(\theta_s,\theta_h)$ pairs and retain, for each posting, those compatible with its estimated agreement under the positive-semidefinite constraint on the correlation matrix.
The share of retained pairs for which $\Delta<0$ is that posting's \emph{harmful scenario share}.
We average these shares equally across postings, holding the estimated agreement and cutoffs fixed.
Appendix~\ref{sec:appx-estimation-details} provides additional details on the estimation procedure and considers alternative priors on $\theta_s$ and $\theta_h$.

\begin{figure}[tbp]
\FIGURE
{\vbox{\vskip8pt\hbox{\SingleSpacedXI\begin{tikzpicture}[
  box/.style={rounded corners=3pt, line width=0.75pt, align=center,
    text width=0.42\textwidth, minimum height=1.65cm,
    inner xsep=6pt, inner ysep=5pt, font=\small},
  estimated/.style={box, draw=examplebar, fill=examplebar!9},
  assumed/.style={box, draw=orange!52!black, fill=orange!12},
  result/.style={box, minimum height=2.08cm, draw=teal!50!black, fill=teal!8},
  flow/.style={-{Stealth[length=2.3mm]}, draw=black!75, line width=0.8pt}
]
  \node[estimated] (estimates) at (0,0) {
    \textbf{Estimate agreement and cutoffs}\\[2pt]
    Correlate rank-normalized scores for $\hat\theta_j$.
    Fit $(\hat\tau_{s,j},\hat\tau_{h,j})$ to observed pass rates.};
  \node[assumed] (prior) at (0.50\textwidth,0) {
    \textbf{Specify screener and assessor accuracy}\\[2pt]
    Draw $(\theta_s,\theta_h)$ from the hierarchical prior.};
  \node[result, below=1.05cm of estimates] (ratio) {
    \textbf{Break-even accuracy ratio $R_j$}\\[2pt]
    Relative accuracy $\theta_s/\theta_h$ at which screening
    matches random shortlisting.};
  \node[result] (harm) at (prior |- ratio) {
    \textbf{Frequency and size of quality losses}\\[2pt]
    For draws compatible with $\hat\theta_j$, find the share with
    $\Delta_j<0$ and the mean loss when $\Delta_j<0$.};

  \draw[flow] (estimates.south) -- (ratio.north);
  \draw[flow] ([xshift=-8pt]estimates.south east) --
    ([xshift=8pt]harm.north west);
  \draw[flow] (prior.south) -- (harm.north);
\end{tikzpicture}}\vskip4pt}}
{Estimation Procedure\label{fig:hiring-calibration-workflow}}
{The break-even accuracy ratio uses the estimated agreement and cutoffs.
Calculating quality differences additionally requires assumptions about $(\theta_s,\theta_h)$.
All comparisons use screening versus random shortlisting at the same assessor workload and cutoff.}
\end{figure}

\subsection{Empirical Results}
\label{subsec:hiring-results}

\begin{figure}[tbp]
\FIGURE
{\includegraphics[width=0.92\textwidth]{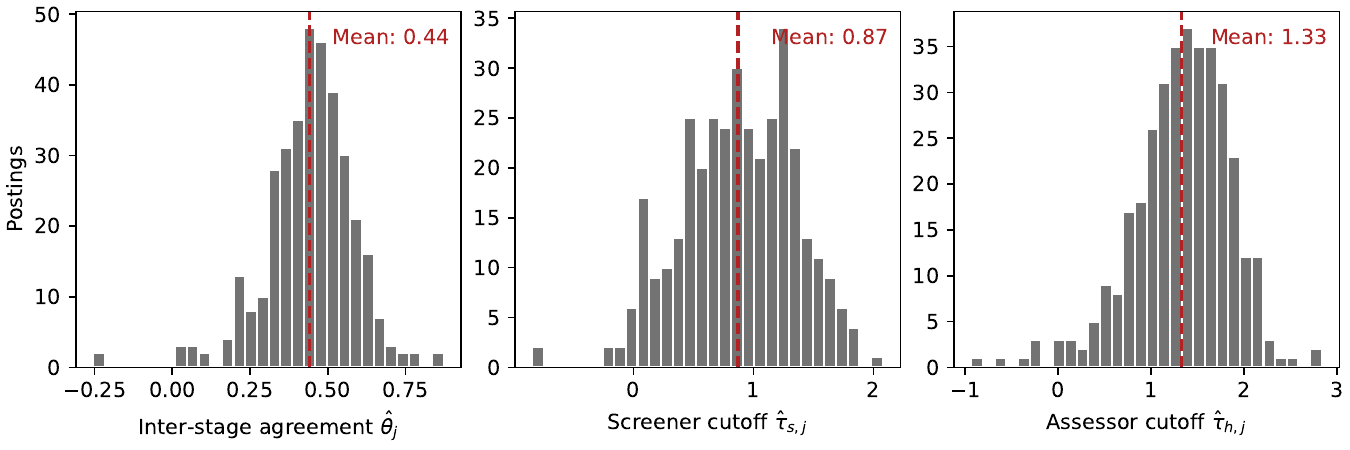}}
{Estimated Agreement and Selection Cutoffs\label{fig:parameter_distr}}
{Distributions of $\hat\theta_j$, $\hat\tau_{s,j}$, and $\hat\tau_{h,j}$ across all $\HiringSamplePostings$ held-out postings with finite estimates.}
\end{figure}

Figure~\ref{fig:parameter_distr} shows the distributions of $\hat\theta_j$, $\hat\tau_{s,j}$, and $\hat\tau_{h,j}$ in the held-out job postings.
Estimated agreement averages $\HiringMeanTheta$ and ranges from $\HiringMinTheta$ to $\HiringMaxTheta$.\footnote{%
The lowest estimate, approximately $-0.25$, comes from a posting with $21$ application records and is not statistically distinguishable from zero (two-sided $p=0.267$).}
Mean screener and assessor cutoffs are $\HiringMeanTauS$ and $\HiringMeanTauH$, respectively.
The average posting shortlists $21.5\%$ of applicants, and $5.37\%$ pass both stages.

\begin{figure}[tbp]
\FIGURE
{\includegraphics[width=0.96\textwidth]{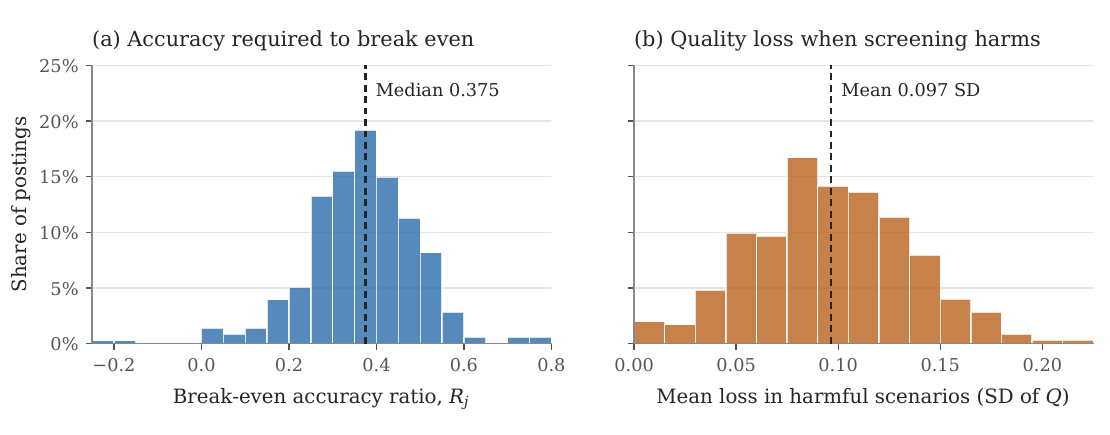}}
{Estimated Break-Even Accuracy Ratios and Quality Losses Across Job Postings\label{fig:hiring-accuracy-loss}}
{Panel~(a) shows $R_j$ for job postings in the held-out sample.
Screening lowers expected selected quality when $\theta_s/\theta_h<R_j$.
Panel~(b) shows each posting's mean loss $-\Delta$ among feasible hierarchical-prior draws with $\Delta<0$, measured in quality standard deviations.
Both panels compare screening with random shortlisting at the same assessor workload and cutoff.}
\end{figure}

Figure~\ref{fig:hiring-accuracy-loss}(a) shows how much screener accuracy each posting requires to break even with random shortlisting.
At the median posting, the two policies break even when the screener's correlation with quality is about $\HiringBreakEvenMedian$ times the assessor's.
The middle half of postings have break-even accuracy ratios between $\HiringBreakEvenQOne$ and $\HiringBreakEvenQThree$.
For $\HiringBreakEvenAboveHalfCount$ postings ($12.7\%$), the required ratio exceeds $0.50$.

Under the hierarchical prior, screening lowers expected selected quality in an average of $\HiringBaselineHarm\%$ of feasible scenarios per posting.
Figure~\ref{fig:hiring-accuracy-loss}(b) shows the size of the loss when screening is harmful.
For each posting with at least one harmful scenario, we calculate the mean loss in quality in those scenarios relative to random shortlisting.
Across these postings, the average conditional loss is $\HiringBaselineMeanLoss$ standard deviations of applicant quality.
The middle half of postings have conditional losses between $0.071$ and $0.124$ standard deviations.

\paragraph{A complementary illustration in conference peer review.}
Appendix~\ref{sec:openreview-appendix} studies $\OpenReviewProxyN$ submissions to ICLR in 2017--2019, using review scores for the two selection stages and later within-year rank-normalized citations as a quality proxy for accepted and rejected papers.
It examines shortlisting by a first review or a learned screener before assessment by the remaining reviewers.
In the primary analysis, the recorded and learned screeners lie below the model's critical agreement threshold and yield positive average gains in selected citation quality over random shortlisting; training directly on the quality proxy improves the result.
Screeners that raise agreement while holding accuracy fixed can lower selected quality, illustrating the mechanism in a setting where a quality proxy is observed.

\section{Conclusion}
\label{sec:conclusion}

Firms use algorithmic screeners in high-volume selection settings because it is prohibitively costly for humans to evaluate every candidate.
In these settings, screeners are commonly trained and validated against how well they agree with the human expert's decisions.
We show in this paper that when there is excessive agreement, the screener can be harmful to selection quality compared to a random shortlisting benchmark, even if the screener can independently predict quality well on its own.
We call this the \emph{agreement trap} in human--AI decision-making.
The hiring case study provides plausible evidence of the agreement trap in a real-world setting---in many job postings, the agreement between the screener and the assessor is high enough to warrant an audit.

Our work is not without limitations.
First, we cannot establish empirically whether screening lowered the quality of selected applicants because we lack ground truth quality labels.
This challenge is part of what makes the agreement trap a \emph{trap}: the same scarcity of quality labels that leads firms to train screeners on human expert decisions also makes it difficult to tell whether screening improves or degrades selection quality. 
This highlights the importance of collecting ground truth outcomes through a targeted audit, even on a small scale, to learn whether an algorithmic screener helps human experts select better candidates than they would from a random shortlist.
Second, our analytical model studies selection in a static pipeline with non-strategic candidates.
Capacity-driven self-induced slack \citep{LagzielLehrer2025}, strategic adaptation, retraining, and additional selection stages provide directions for extending the model.

\clearpage
\begingroup
\urlstyle{same}
\bibliographystyle{informs2014-doi}
\bibliography{references}
\endgroup

\clearpage
\begin{APPENDICES}

\section{Proofs and Theoretical Extensions}
\label{sec:appendix-proofs}

Throughout the Gaussian proofs, $(Q,S,H)$ denotes the standardized trivariate Gaussian vector of Section~\ref{sec:model} under Assumption~\ref{assump:model}: $0<\theta_s\le\theta_h<1$, $0<\theta<1$, and $\mathbf{\Sigma}\succeq 0$ (Figure~\ref{fig:correlations}).
We use the notation
\[
\overline\Phi(t) = 1-\Phi(t),
\qquad
\sigma = \sqrt{1-\theta^2},
\qquad
\lambda(t) = \frac{\phi(t)}{\overline\Phi(t)}.
\]
The final selection probability $\pi=\pi(\tau_s,\tau_h;\theta)=\Pr(S>\tau_s,H>\tau_h)$ is defined in \eqref{eq:selection-probability}, and $\beta_s,\beta_h$ are the posterior coefficients in \eqref{eq:bayes-second-stage}.
All cutoffs are finite unless a limit is explicitly taken.

\paragraph{Machine-checked proofs.}
An accompanying formalization in the Lean~4 proof assistant \citep{demoura2021lean4}, built on the Mathlib library \citep{mathlib2020}, verifies every proposition, lemma, and corollary in this manuscript, including Corollary~\ref{cor:assessor-anchoring} (Appendix~\ref{appx:assessor-anchoring}).
The formalization constructs the probability models and verifies conditional-law invariance at the boundary, the selection-quality decomposition and threshold limits, the monotone harmful-region frontier, and the fixed-size and matched-workload results.
Coverage also includes the Gaussian-copula extension on original quality and its stochastic-dominance conclusion, permissive-screening harm under Student-$t$ copulas (including exponential margins), global no-harm and stochastic dominance for nonnegative conditional C-vine dependence, posterior ranking, selected-case regression, randomized bypass identification, non-identification from scores alone, noise attenuation, and the least-squares proxy-training construction.
Lean's kernel checks every proof, with no proof placeholders or additional axioms; \href{https://doi.org/10.5281/zenodo.24988089}{the replication archive} supplies a result-by-result coverage map, Lean sources, build instructions, and numerical cross-checks of the Gaussian identities.

\subsection{Proof of Proposition~\ref{prop:cond_informativeness_of_s}: Conditional Predictiveness}
\label{proof:cond_informativeness_of_s}

\paragraph{Proof idea.}
For a Gaussian vector, expected quality conditional on $(S,H)$ is linear in the two scores, and holding $H$ fixed leaves only the coefficient $\beta_s$ on $S$, whose sign matches $\theta_s-\theta\cdot\theta_h$; orthogonal residualization also establishes full conditional-law invariance at $\theta=\theta_s/\theta_h$ and covers singular $\mathbf{\Sigma}\succeq 0$.

\proof{Proof of Proposition~\ref{prop:cond_informativeness_of_s}.}
Let $X=(S,H)^\top$.
The Gaussian conditioning formula gives
\[
\E[Q\mid S=s,H=h]
= \E[Q] + \Cov(Q,X)\Var(X)^{-1}
\begin{pmatrix} s-\E[S] \\ h-\E[H] \end{pmatrix}.
\]
Because the variables have zero means and unit variances, covariances equal correlations, so
\[
\E[Q\mid S=s,H=h]
= \begin{pmatrix}\theta_s & \theta_h\end{pmatrix}
\begin{pmatrix} 1 & \theta \\ \theta & 1 \end{pmatrix}^{-1}
\begin{pmatrix} s \\ h \end{pmatrix}.
\]
The score covariance matrix is invertible because $0<\theta<1$, with inverse
\[
\begin{pmatrix} 1 & \theta \\ \theta & 1 \end{pmatrix}^{-1}
= \frac{1}{1-\theta^2} \begin{pmatrix} 1 & -\theta \\ -\theta & 1 \end{pmatrix}.
\]
Substituting this inverse gives the conditional mean in \eqref{eq:bayes-second-stage}:
\begin{align*}
\E[Q\mid S=s,H=h]
&= \frac{1}{1-\theta^2}
\begin{pmatrix}\theta_s-\theta\cdot\theta_h & \theta_h-\theta\cdot\theta_s\end{pmatrix}
\begin{pmatrix} s \\ h \end{pmatrix} \\
&= \underbrace{\frac{\theta_s-\theta\cdot\theta_h}{1-\theta^2}}_{\beta_s} s
+ \underbrace{\frac{\theta_h-\theta\cdot\theta_s}{1-\theta^2}}_{\beta_h} h.
\end{align*}

The formula also holds when the full three-dimensional covariance matrix $\mathbf{\Sigma}$ is singular: write
\begin{equation}
\label{eq:gaussian-regression-residual}
Q \;=\; \beta_s S + \beta_h H + \varepsilon.
\end{equation}
The coefficient identities $\beta_s+\theta\beta_h=\theta_s$ and $\theta\beta_s+\beta_h=\theta_h$ imply that $\varepsilon$ has mean zero and zero covariance with both scores.
Joint Gaussianity makes $\varepsilon$ independent of $(S,H)$, including the case $\Var(\varepsilon)=0$, when $\varepsilon=0$ almost surely, verifying \eqref{eq:bayes-second-stage} without inverting $\mathbf{\Sigma}$.
The identity $\beta_h+\theta\beta_s=\theta_h$ also gives \eqref{eq:posterior-residual}.

Finally,
\[
\frac{\partial}{\partial s}\E[Q\mid S=s,H=h]
= \beta_s
= \frac{\theta_s-\theta\cdot\theta_h}{1-\theta^2}.
\]
Because $1-\theta^2>0$ and $\theta_h>0$ (without invoking $\theta_h\ge\theta_s$), the derivative is positive for $\theta<\theta_s/\theta_h$ and negative for $\theta>\theta_s/\theta_h$.
At equality, $\beta_s=0$ and \eqref{eq:gaussian-regression-residual} becomes $Q=\theta_h H+\varepsilon$ with $\varepsilon$ independent of $(S,H)$.
Thus the entire conditional distribution of $Q$ given $H$ is unchanged by additionally observing $S$, proving the no-additional-information claim.\Halmos
\endproof

\subsection{Proof of Proposition~\ref{prop:harmful_screener}: Selection Quality and Boundary Decomposition}
\label{proof:harmful_screener}
\label{sec:boundary-derivation}

\paragraph{Proof idea.}
Proposition~\ref{prop:cond_informativeness_of_s} identifies the screener's contribution at a fixed assessor score through $\beta_s$, while pooling candidates above $H>\tau_h$ adds a strictly positive composition gain because screening shifts the selected group toward higher assessor scores.
Univariate and joint Gaussian tail lemmas separate these effects, establish strict benefit throughout $\theta\le\theta_s/\theta_h$, and show directly that the residual loss dominates as $\tau_s\to-\infty$ whenever $\theta>\theta_s/\theta_h$.

\paragraph{Normal mean excess.}
Define $e(t)=\lambda(t)-t$.

\begin{lemma}[Normal Tail Identities]
\label{lem:normal-mean-excess}
For $Z\sim\mathcal{N}(0,1)$ and $t\in\R$,
\[
\E[Z\mid Z>t] = \lambda(t),
\qquad
\E[Z^2\mid Z>t] = 1 + t\lambda(t),
\qquad
e(t) = \E[Z-t\mid Z>t] > 0.
\]
The derivatives satisfy
\begin{equation}
\label{eq:normal_mean_excess_derivative}
\lambda'(t) = \lambda(t)e(t) > 0,
\qquad
e'(t) = \lambda(t)e(t) - 1 = -\Var(Z\mid Z>t) < 0.
\end{equation}
Thus $\lambda$ is strictly increasing, $e$ is strictly decreasing, and
\[
\lim_{t\to-\infty} e(t) = +\infty,
\qquad
\lim_{t\to+\infty} e(t) = 0.
\]
The reciprocal $1/\lambda(t)$ is strictly decreasing, tends to $0$ as $t\to+\infty$, and satisfies $(\log(1/\lambda))'(t)=-e(t)$.
Finally, for every $t\in\R$ and $u\ge 0$,
\begin{equation}
\label{eq:normal_tail_shift}
\frac{\overline\Phi(t+u)}{\overline\Phi(t)} \;\le\; \exp(-tu - u^2/2).
\end{equation}
\end{lemma}

\proof{Proof of Lemma~\ref{lem:normal-mean-excess}.}
Integration by parts gives the two conditional moments, and differentiating $\lambda=\phi/\overline\Phi$ gives \eqref{eq:normal_mean_excess_derivative}.
The strict signs follow from the positive mean excess and the positive variance of a truncated normal law.
As $t\to-\infty$, $\lambda(t)\to 0$, so $e(t)\to+\infty$.
The density inequality $\phi(v+u)=\phi(v)\exp(-vu-u^2/2)\le\phi(v)\exp(-tu-u^2/2)$ for $v\ge t$ yields \eqref{eq:normal_tail_shift} after integration over $v\ge t$.
For $t>0$, the tail-integral representation and \eqref{eq:normal_tail_shift} yield
\[
0 < e(t) = \int_0^\infty \frac{\overline\Phi(t+u)}{\overline\Phi(t)}\,\di u \le \int_0^\infty e^{-tu}\,\di u = \frac{1}{t},
\]
proving $\lim_{t\to+\infty} e(t)=0$.
The properties of $1/\lambda$ follow from $\lambda(t)>t$ and $\lambda'/\lambda=e$.\Halmos
\endproof

\paragraph{Joint Gaussian upper tails.}
The next formulas specialize the truncated-normal moments of \citet{Owen1956} and \citet{Tallis1961} to $(S,H)$ and record a boundary identity used to compare composition gains with residual losses.

\begin{lemma}[Joint Upper-Tail Moments]
\label{lem:joint-tail-moments}
For standard bivariate normal $(S,H)$ with correlation $\theta\in(0,1)$, define
\[
z_s = \phi(\tau_s)\overline\Phi\!\left(\frac{\tau_h-\theta\tau_s}{\sigma}\right) > 0,
\qquad
z_h = \phi(\tau_h)\overline\Phi\!\left(\frac{\tau_s-\theta\tau_h}{\sigma}\right) > 0.
\]
Then $\partial_{\tau_s}\pi=-z_s$ and $\partial_{\tau_h}\pi=-z_h$, and the first moments over candidates passing both cutoffs satisfy
\begin{equation}
\label{eq:joint-tail-first-moments}
\E[S\mathbf{1}_{\{S>\tau_s,H>\tau_h\}}] = z_s + \theta z_h,
\qquad
\E[H\mathbf{1}_{\{S>\tau_s,H>\tau_h\}}] = \theta z_s + z_h,
\end{equation}
so
\begin{equation}
\label{eq:joint-tail-conditional-moments}
\E[S\mid S>\tau_s,H>\tau_h] = \frac{z_s+\theta z_h}{\pi},
\qquad
\E[H\mid S>\tau_s,H>\tau_h] = \frac{\theta z_s+z_h}{\pi}.
\end{equation}
In addition, the conditional screening probability
\begin{equation}
\label{eq:conditional_screening_probability}
w_{\tau_s}(h) = \Pr(S>\tau_s\mid H=h) = \overline\Phi\!\left(\frac{\tau_s-\theta h}{\sigma}\right)
\end{equation}
is strictly increasing in $h$, and
\begin{equation}
\label{eq:boundary_composition_identity}
\frac{\theta z_s + z_h - \pi\lambda(\tau_h)}{z_s}
\;=\;
\theta\,\E\!\left[1-\frac{\lambda(\tau_h)}{\lambda(H)}\,\middle|\,S=\tau_s,\,H>\tau_h\right],
\end{equation}
where $H\mid(S=\tau_s,H>\tau_h)$ follows $\mathcal{N}(\theta\tau_s,\sigma^2)$ truncated below at $\tau_h$.
\end{lemma}

\proof{Proof of Lemma~\ref{lem:joint-tail-moments}.}
Write $f_\theta(s,h)$ for the bivariate standard-normal density of $(S,H)$.
Differentiating the integral defining $\pi$ gives
\[
-\partial_{\tau_s}\pi = \int_{\tau_h}^\infty f_\theta(\tau_s,h)\,\di h = z_s,
\qquad
-\partial_{\tau_h}\pi = \int_{\tau_s}^\infty f_\theta(s,\tau_h)\,\di s = z_h.
\]
Direct differentiation gives $s f_\theta=-\partial_s f_\theta-\theta\partial_h f_\theta$ and $h f_\theta=-\theta\partial_s f_\theta-\partial_h f_\theta$; integrating over $(\tau_s,\infty)\times(\tau_h,\infty)$ yields \eqref{eq:joint-tail-first-moments}, and dividing by $\pi>0$ yields \eqref{eq:joint-tail-conditional-moments}.
The normal conditional distribution gives \eqref{eq:conditional_screening_probability} with $w_{\tau_s}'(h)=(\theta/\sigma)\phi((\tau_s-\theta h)/\sigma)>0$.
Using $z_h=\phi(\tau_h)w_{\tau_s}(\tau_h)$ and Tonelli's theorem,
\begin{align*}
\pi\lambda(\tau_h)-z_h
&= \lambda(\tau_h)\int_{\tau_h}^\infty \phi(h)\{w_{\tau_s}(h)-w_{\tau_s}(\tau_h)\}\,\di h \\
&= \lambda(\tau_h)\int_{\tau_h}^\infty \overline\Phi(h)w_{\tau_s}'(h)\,\di h
= \theta\lambda(\tau_h)\int_{\tau_h}^\infty \frac{f_\theta(\tau_s,h)}{\lambda(h)}\,\di h;
\end{align*}
dividing by $z_s$ and subtracting from $\theta$ gives \eqref{eq:boundary_composition_identity}.\Halmos
\endproof

\paragraph{Selected quality and covariances under selection.}
By Proposition~\ref{prop:cond_informativeness_of_s}, iterated expectations, $\beta_s+\theta\beta_h=\theta_s$, $\theta\beta_s+\beta_h=\theta_h$, and Lemma~\ref{lem:joint-tail-moments},
\begin{equation}
\label{eq:expected_quality_AB}
\E[Q\mid S>\tau_s,H>\tau_h] = \frac{\theta_s z_s + \theta_h z_h}{\pi},
\qquad
\E[Q\mid H>\tau_h] = \theta_h\lambda(\tau_h),
\end{equation}
so subtracting the benchmark gives
\begin{equation}
\label{eq:appendix_boundary_raw}
\pi\,\Delta(\tau_s,\tau_h) = \theta_s z_s + \theta_h z_h - \theta_h\pi\lambda(\tau_h).
\end{equation}
Equivalently, averaging the residual representation \eqref{eq:posterior-residual} gives \eqref{eq:delta-expectation-decomp}:
\begin{equation}
\label{eq:appendix_delta_residual}
\Delta(\tau_s,\tau_h)
= \underbrace{\theta_h\bigl\{\E[H\mid S>\tau_s,H>\tau_h]-\lambda(\tau_h)\bigr\}}_{\text{composition gain}}
+ \underbrace{\beta_s\,\E[S-\theta H\mid S>\tau_s,H>\tau_h]}_{\text{residual screening effect}}.
\end{equation}

The composition comparison uses two covariance lemmas; the scalar association property is classical \citep[Property~P3]{EsaryProschanWalkup1967}, and the independent-copy proof supplies the strict inequalities needed below.

\begin{lemma}[Scalar Association]
\label{lem:scalar-association}
Let $X$ be a real random variable with independent copy $X'$, and suppose $f(X)$, $g(X)$, and $f(X)g(X)$ are integrable.
Then
\begin{equation}
\label{eq:scalar_association}
\Cov(f(X),g(X)) = \frac{1}{2}\E\bigl[(f(X)-f(X'))(g(X)-g(X'))\bigr].
\end{equation}
Consequently, two nondecreasing functions have nonnegative covariance, whereas a nondecreasing function and a nonincreasing function have nonpositive covariance.
The corresponding sign is strict if $X$ is nondegenerate and both functions are strictly monotone, and the same conclusions hold for conditional laws satisfying the assumptions.
\end{lemma}

\proof{Proof of Lemma~\ref{lem:scalar-association}.}
Expanding the expectation on the right-hand side of \eqref{eq:scalar_association} before multiplying by $1/2$ and using independence gives $2\Cov(f(X),g(X))$.
The integrand has the stated weak sign pointwise, and under strict monotonicity its sign is strict whenever $X\ne X'$, an event of positive probability for every nondegenerate law.\Halmos
\endproof

\begin{lemma}[Selection Covariance]
\label{lem:selection-covariance}
Let $Y$ be integrable, suppose $\Pr(S>\tau_s,H>\tau_h)>0$, and set $I=\mathbf{1}_{\{S>\tau_s\}}$.
Then
\begin{equation}
\label{eq:selection_covariance_identity}
\E[Y\mid S>\tau_s,H>\tau_h]-\E[Y\mid H>\tau_h]
= \frac{\Cov(Y,I\mid H>\tau_h)}{\Pr(S>\tau_s\mid H>\tau_h)},
\end{equation}
and
\begin{equation}
\label{eq:selection_total_covariance}
\Cov(Y,I\mid H>\tau_h)
= \E[\Cov(Y,I\mid H)\mid H>\tau_h]
+ \Cov\bigl(\E[Y\mid H],\,\Pr(S>\tau_s\mid H)\,\bigm|\,H>\tau_h\bigr).
\end{equation}
\end{lemma}

\proof{Proof of Lemma~\ref{lem:selection-covariance}.}
Within the probability law conditional on $H>\tau_h$, expanding $\Cov(Y,I)$ and dividing by $\E[I\mid H>\tau_h]>0$ gives \eqref{eq:selection_covariance_identity}.
Conditioning first on $H$ and applying the law of total covariance yields \eqref{eq:selection_total_covariance}; every term is finite because $Y$ is integrable and $0\le I\le 1$.\Halmos
\endproof

\proof{Completion of the proof of Proposition~\ref{prop:harmful_screener}.}
\emph{Signs of the selection effects.}
Using the strictly increasing conditional screening probability $w_{\tau_s}$ in \eqref{eq:conditional_screening_probability}, Lemma~\ref{lem:selection-covariance} gives
\[
\E[H\mid S>\tau_s,H>\tau_h] - \lambda(\tau_h)
= \frac{\Cov(H,w_{\tau_s}(H)\mid H>\tau_h)}{\E[w_{\tau_s}(H)\mid H>\tau_h]} > 0,
\]
where strict positivity follows from Lemma~\ref{lem:scalar-association} because $H\mid H>\tau_h$ is nondegenerate.
Lemma~\ref{lem:joint-tail-moments} also shows that the residual has strictly positive mean in the selected group:
\[
\E[S-\theta H\mid S>\tau_s,H>\tau_h] = \frac{\sigma^2 z_s}{\pi} > 0.
\]
If $\theta\le\theta_s/\theta_h$, then Proposition~\ref{prop:cond_informativeness_of_s} gives $\beta_s\ge 0$, so \eqref{eq:appendix_delta_residual} proves $\Delta(\tau_s,\tau_h)>0$ at every finite threshold pair and $\calT=\varnothing$.

\emph{Direct existence of harmful cutoffs.}
Now suppose $\theta>\theta_s/\theta_h$.
Multiplying \eqref{eq:appendix_delta_residual} by $\pi$ gives \eqref{eq:appendix_boundary_raw}, so harm occurs precisely when the residual loss exceeds the composition gain:
\begin{equation}
\label{eq:residual_boundary}
\underbrace{(\theta\cdot\theta_h-\theta_s)z_s}_{\text{residual loss}}
\;>\;
\underbrace{\theta_h\{\theta z_s+z_h-\pi\lambda(\tau_h)\}}_{\text{composition gain}}.
\end{equation}
Fix any finite assessor cutoff $\tau_h$.
For $h>\tau_h$, positivity and monotonicity of $e=\lambda'/\lambda$ (Lemma~\ref{lem:normal-mean-excess}) give
\[
0 < 1 - \frac{\lambda(\tau_h)}{\lambda(h)}
= 1 - \exp\!\left\{-\int_{\tau_h}^h e(t)\,\di t\right\}
\le e(\tau_h)(h-\tau_h).
\]
Under the conditional $\mathcal{N}(\theta\tau_s,\sigma^2)$ law truncated below at $\tau_h$, $\E[H-\tau_h\mid S=\tau_s,H>\tau_h]=\sigma e((\tau_h-\theta\tau_s)/\sigma)\to 0$ as $\tau_s\to-\infty$.
Taking expectations in \eqref{eq:boundary_composition_identity} therefore yields
\begin{equation}
\label{eq:permissive_composition_limit}
0 \;<\; \frac{\theta z_s+z_h-\pi\lambda(\tau_h)}{z_s}
\;\le\; \theta e(\tau_h)\sigma\,e\!\left(\frac{\tau_h-\theta\tau_s}{\sigma}\right)
\;\longrightarrow\; 0
\qquad\text{as }\tau_s\to-\infty.
\end{equation}
Dividing \eqref{eq:appendix_boundary_raw} by $z_s>0$ gives $(\pi\Delta(\tau_s,\tau_h))/z_s \to \theta_s-\theta\cdot\theta_h < 0$ as $\tau_s\to-\infty$.
Since $\pi,z_s>0$, all sufficiently permissive finite screener cutoffs are harmful at this fixed $\tau_h$, proving $\calT\ne\varnothing$ (note that neither part of this proof invokes $\theta_h\ge\theta_s$).\Halmos
\endproof

\subsection{Proof of Proposition~\ref{prop:single_crossing}: Unique Increasing Cutoff Frontier}
\label{proof:single_crossing}
\label{appx:limits}

\paragraph{Proof idea.}
Dividing \eqref{eq:appendix_boundary_raw} by $\theta_h z_s>0$ gives $\pi\Delta/(\theta_h z_s)=\theta_s/\theta_h-\mathcal{R}$ and compares $\theta_s/\theta_h$ against the boundary ratio $\mathcal{R}(\tau_s,\tau_h)=(\pi\lambda(\tau_h)-z_h)/z_s$, which strictly decreases in $\tau_s$ from $\theta$ to $0$ and strictly increases in $\tau_h$.

For finite cutoffs, define the normalized ratio
\begin{equation}
\label{eq:normalized_boundary_ratio}
\mathcal{R}(\tau_s,\tau_h) \;=\; \frac{\pi(\tau_s,\tau_h;\theta)\lambda(\tau_h)-z_h}{z_s}.
\end{equation}
The selected-quality formula \eqref{eq:appendix_boundary_raw} gives
\begin{equation}
\label{eq:normalized_boundary_gap}
\Delta(\tau_s,\tau_h) \;=\; \frac{\theta_h z_s}{\pi}\left\{\frac{\theta_s}{\theta_h}-\mathcal{R}(\tau_s,\tau_h)\right\}.
\end{equation}
Thus $\mathcal{R}(\tau_s,\tau_h)$ is the break-even accuracy ratio at the given cutoffs (yielding $R_j=\mathcal{R}(\hat\tau_{s,j},\hat\tau_{h,j})$ in \eqref{eq:break-even-ratio}), and $\Delta(\tau_s,\tau_h)=0$ is equivalent to
\begin{equation}
\label{eq:boundary}
\theta_s z_s \;=\; \theta_h\bigl\{\pi\lambda(\tau_h)-z_h\bigr\}.
\end{equation}
By the boundary identity \eqref{eq:boundary_composition_identity},
\begin{equation}
\label{eq:normalized_boundary_expectation}
\mathcal{R}(\tau_s,\tau_h) \;=\; \theta\lambda(\tau_h)\,\E\!\left[\frac{1}{\lambda(H)}\,\middle|\,S=\tau_s,\,H>\tau_h\right],
\end{equation}
where $H\mid(S=\tau_s,H>\tau_h)$ has the $\mathcal{N}(\theta\tau_s,\sigma^2)$ law truncated below at $\tau_h$.
Since $1/\lambda$ is positive and strictly decreasing on $(\tau_h,\infty)$, we have $0<\mathcal{R}(\tau_s,\tau_h)<\theta$, and the normalized composition term in \eqref{eq:permissive_composition_limit} equals $\theta-\mathcal{R}$.

\proof{Proof of Proposition~\ref{prop:single_crossing}.}
\emph{A unique crossing as screening becomes stricter.}
Differentiating the truncated normal density in \eqref{eq:normalized_boundary_expectation} with respect to its mean parameter gives
\begin{equation}
\label{eq:normalized_boundary_da}
\partial_{\tau_s}\mathcal{R}(\tau_s,\tau_h)
= \frac{\theta^2\lambda(\tau_h)}{\sigma^2}\Cov\!\left(\frac{1}{\lambda(H)},H\,\middle|\,S=\tau_s,H>\tau_h\right) < 0.
\end{equation}
The sign is strict by Lemma~\ref{lem:scalar-association}: $1/\lambda$ is strictly decreasing and the conditional law is nondegenerate.

For fixed $\tau_h$, the endpoint limits are
\begin{equation}
\label{eq:normalized_boundary_limits}
\lim_{\tau_s\to-\infty}\mathcal{R}(\tau_s,\tau_h) = \theta,
\qquad
\lim_{\tau_s\to+\infty}\mathcal{R}(\tau_s,\tau_h) = 0.
\end{equation}
The first limit is \eqref{eq:permissive_composition_limit}.
For the second, as $\tau_s\to+\infty$ the untruncated mean $\theta\tau_s\to+\infty$ and $\Pr(H>\tau_h\mid S=\tau_s)\to 1$, so $H\mid(S=\tau_s,H>\tau_h)\to+\infty$ in probability; since $0<1/\lambda(H)\le 1/\lambda(\tau_h)$ and $1/\lambda(H)\to 0$ in probability, bounded convergence sends \eqref{eq:normalized_boundary_expectation} to $0$.
When $\theta>\theta_s/\theta_h$, the ratio $\theta_s/\theta_h$ lies strictly in $(0,\theta)$, so continuity, \eqref{eq:normalized_boundary_da}, and \eqref{eq:normalized_boundary_limits} yield a unique finite $c(\tau_h)$ solving $\mathcal{R}(c(\tau_h),\tau_h)=\theta_s/\theta_h$, and \eqref{eq:normalized_boundary_gap} gives the stated sign pattern on either side.

\emph{Movement of the frontier.}
Under the conditional law in \eqref{eq:normalized_boundary_expectation}, set $U=H-\tau_h>0$ and $k_{\tau_h}(u)=\lambda(\tau_h)/\lambda(\tau_h+u)\in(0,1)$, so $\mathcal{R}=\theta\E[k_{\tau_h}(U)]$ under density proportional to $\exp\{-(u+\tau_h-\theta\tau_s)^2/(2\sigma^2)\}$ on $(0,\infty)$, with $\partial_{\tau_h}k_{\tau_h}(u)=k_{\tau_h}(u)\{e(\tau_h)-e(\tau_h+u)\}>0$.
Differentiating the integrand and its normalized density gives
\begin{equation}
\label{eq:normalized_boundary_db}
\partial_{\tau_h}\mathcal{R}(\tau_s,\tau_h)
= \theta\left[\E\bigl[k_{\tau_h}(U)\{e(\tau_h)-e(\tau_h+U)\}\bigr] - \frac{\Cov(k_{\tau_h}(U),U)}{\sigma^2}\right] > 0,
\end{equation}
where the first expectation is strictly positive because $e$ is strictly decreasing (Lemma~\ref{lem:normal-mean-excess}) and the covariance is strictly negative because $k_{\tau_h}$ is strictly decreasing (Lemma~\ref{lem:scalar-association}).
All differentiations under the integral sign hold locally in $(\tau_s,\tau_h)$ because $1/\lambda(H)\le 1/\lambda(\tau_h)$, $0<k_{\tau_h}(U)<1$, and the differentiated integrands are dominated locally by a polynomial times a Gaussian density, establishing continuous differentiability of $\mathcal{R}$.
The implicit function theorem therefore gives
\[
c'(\tau_h) = -\frac{\partial_{\tau_h}\mathcal{R}(c(\tau_h),\tau_h)}{\partial_{\tau_s}\mathcal{R}(c(\tau_h),\tau_h)} > 0,
\]
and uniqueness makes these local representations agree globally.
At the frontier, $\partial_{\tau_s}\Delta(c(\tau_h),\tau_h)=-(\theta_h z_s/\pi)\partial_{\tau_s}\mathcal{R}(c(\tau_h),\tau_h)>0$ and $\partial_{\tau_h}\Delta(c(\tau_h),\tau_h)=-(\theta_h z_s/\pi)\partial_{\tau_h}\mathcal{R}(c(\tau_h),\tau_h)<0$, so every zero has harmful and helpful cutoffs arbitrarily nearby while continuity excludes nonzero points from $\partial\calT$.\Halmos
\endproof

\paragraph{Limiting cutoffs.}
With the other cutoff held finite, dominated convergence gives $\Delta(\tau_s,\tau_h)\to 0$ as $\tau_s\to-\infty$ because $\E[|Q|]<\infty$ and $\{S>\tau_s\}$ approaches the full population (approached from below when $\theta>\theta_s/\theta_h$).
At $\tau_s\to+\infty$, \eqref{eq:joint-tail-conditional-moments} and \eqref{eq:expected_quality_AB} give, in every correlation regime,
\[
\E[Q\mid S>\tau_s,H>\tau_h] - \theta_s\E[S\mid S>\tau_s,H>\tau_h]
= \frac{(\theta_h-\theta\cdot\theta_s)z_h}{\pi} > 0,
\]
so $\Delta(\tau_s,\tau_h)>\theta_s\tau_s-\theta_h\lambda(\tau_h)\to+\infty$ as $\tau_s\to+\infty$ (with $\tau_s\ge\theta_h\lambda(\tau_h)/\theta_s$ sufficient for $\Delta>0$).

Holding $\tau_s$ fixed and letting $\tau_h\to-\infty$ leaves screening alone, so dominated convergence gives $\Delta(\tau_s,\tau_h)\to\theta_s\lambda(\tau_s)>0$.
As $\tau_h\to+\infty$, monotonicity of $w_{\tau_s}$ gives $w_{\tau_s}(\tau_h)\le\pi(\tau_s,\tau_h;\theta)/\overline\Phi(\tau_h)\le 1$; since $w_{\tau_s}(\tau_h)\to 1$, we have $\pi/\overline\Phi(\tau_h)\to 1$.
Meanwhile, $\delta=(\tau_h-\theta\tau_s)/\sigma-\tau_h\to+\infty$ because $0<\sigma<1$, so for large $\tau_h$ the tail bound \eqref{eq:normal_tail_shift} gives $z_s/\overline\Phi(\tau_h)=\phi(\tau_s)\overline\Phi(\tau_h+\delta)/\overline\Phi(\tau_h)\le\phi(\tau_s)\exp(-\tau_h\delta-\delta^2/2)\to 0$.
Thus $z_s/\pi\to 0$, and since $0<\mathcal{R}<\theta$, \eqref{eq:normalized_boundary_gap} gives $\Delta(\tau_s,\tau_h)\to 0$.

\FloatBarrier
\subsection{Proof of Proposition~\ref{prop:matched_size_optimum}: Optimal Screening at a Fixed Selection Quota}
\label{proof:matched_size_optimum}

\paragraph{Proof idea.}
At a fixed selection probability $\pi_0\in(0,1)$, tighter screening must be offset by a lower assessor cutoff, trading marginal departures at $S=\tau_s$ against marginal entrants at $H=\tau_h(\tau_s)$ (Figure~\ref{fig:matched_size_replacement}); when $\theta\ge\theta^\star$, entrants always have lower expected quality than departures, whereas when $\theta<\theta^\star$, the marginal trade improves quality up to a unique interior optimum.
Write $t_{\pi_0}=\Phi^{-1}(1-\pi_0)$ and extend the family $\pi(\tau_s,\tau_h;\theta)=\pi_0$ to include assessor-only selection at $(-\infty,t_{\pi_0})$ and screener-only selection at $(t_{\pi_0},-\infty)$.

\begin{figure}[htbp]
\FIGURE
{\vbox{\vskip4pt\hbox{\SingleSpacedXI
\begin{tikzpicture}[x=0.95cm,y=0.85cm,>=Stealth,font=\small]
  \fill[black!8] (3.3,2.6) rectangle (6.7,4.4);
  \fill[orange!25] (2.1,2.6) rectangle (3.3,4.4);
  \fill[blue!15] (3.3,1.45) rectangle (6.7,2.6);
  \draw[->] (0,0) -- (7.15,0) node[below right] {$S$};
  \draw[->] (0,0) -- (0,4.8) node[above] {$H$};
  \draw[dashed,thick] (2.1,0) -- (2.1,4.4);
  \draw[dashed,thick] (0,2.6) -- (6.7,2.6);
  \draw[thick] (3.3,0) -- (3.3,4.4);
  \draw[thick] (0,1.45) -- (6.7,1.45);
  \node[below] at (2.1,0) {$\tau_{s,0}$};
  \node[below] at (3.3,0) {$\tau_{s,1}$};
  \node[left] at (0,2.6) {$\tau_{h,0}$};
  \node[left] at (0,1.45) {$\tau_{h,1}$};
  \node[align=center] at (5,3.5) {Selected under\\both policies};
  \node[align=center] at (5,2.02) {Replacement cases};
  \node[above] at (2.7,4.65) {Removed cases};
  \draw[->] (2.7,4.65) -- (2.7,4.05);
  \node[align=left,anchor=west] at (7.3,2.7) {Dashed: original cutoffs\\Solid: tighter screening};
  \node[below] at (3.55,-0.55) {Screener score};
  \node[rotate=90] at (-0.95,2.4) {Assessor score};
\end{tikzpicture}}\vskip4pt}}
{Keeping the Final Selection Size Fixed Trades Removed Cases for Replacement Cases\label{fig:matched_size_replacement}}
{Schematic of selection regions (drawn areas do not represent probabilities).
Raising the screener cutoff from $\tau_{s,0}$ to $\tau_{s,1}$ removes the orange region, while lowering the assessor cutoff from $\tau_{h,0}$ to $\tau_{h,1}$ admits the blue region and leaves the gray region selected; both policies select fraction $\pi_0$, so the orange and blue regions have equal probability.}
\end{figure}

\proof{Proof of Proposition~\ref{prop:matched_size_optimum}.}
Use the posterior coefficients $\beta_s,\beta_h$ from \eqref{eq:bayes-second-stage}; Assumption~\ref{assump:model} gives $\beta_h>0$.

\emph{The fixed-size family.}
For each $\tau_s<t_{\pi_0}$, $\tau_h\mapsto\pi(\tau_s,\tau_h;\theta)$ is continuous and strictly decreasing from $\overline\Phi(\tau_s)>\pi_0$ to $0$, so a unique finite $\tau_h(\tau_s)$ satisfies $\pi(\tau_s,\tau_h(\tau_s);\theta)=\pi_0$.
By Lemma~\ref{lem:joint-tail-moments} and the implicit function theorem,
\begin{equation}
\label{eq:matched_size_contour_derivative}
\tau_h'(\tau_s) = -\frac{z_s}{z_h} < 0,
\end{equation}
with $z_s,z_h$ evaluated along the contour.
Its endpoints satisfy $\lim_{\tau_s\to-\infty}\tau_h(\tau_s)=t_{\pi_0}$ (since $0\le\overline\Phi(\tau_h(\tau_s))-\pi_0\le\Phi(\tau_s)$) and $\lim_{\tau_s\uparrow t_{\pi_0}}\tau_h(\tau_s)=-\infty$ (since any finite limit $\tau_h^*$ would give $\pi(t_{\pi_0},\tau_h^*;\theta)<\overline\Phi(t_{\pi_0})=\pi_0$, contradicting the contour equation).
The selection events therefore converge almost surely to $\{H>t_{\pi_0}\}$ and $\{S>t_{\pi_0}\}$, and dominated convergence gives continuity of expected selected quality at both endpoints ($\theta_h\lambda(t_{\pi_0})$ and $\theta_s\lambda(t_{\pi_0})$, respectively), while assessor workload $r(\tau_s)=\overline\Phi(\tau_s)$ strictly decreases from $1$ to $\pi_0$.

\emph{Entering and leaving cases.}
Define $N(\tau_s)=\E[Q\mathbf{1}_{\{S>\tau_s,H>\tau_h(\tau_s)\}}]$, so expected selected quality equals $N(\tau_s)/\pi_0$.
Differentiating the Gaussian integral for $N$ and substituting \eqref{eq:matched_size_contour_derivative} gives
\[
N'(\tau_s) = z_s\bigl\{\E[Q\mid S>\tau_s,H=\tau_h(\tau_s)] - \E[Q\mid S=\tau_s,H>\tau_h(\tau_s)]\bigr\},
\]
comparing entrants admitted at the assessor boundary with departures removed at the screener boundary.
Setting
\[
x(\tau_s) = \frac{\tau_s-\theta\tau_h(\tau_s)}{\sigma},
\qquad
y(\tau_s) = \frac{\tau_h(\tau_s)-\theta\tau_s}{\sigma},
\]
the truncated conditional normal means give $\E[Q\mid S>\tau_s,H=\tau_h(\tau_s)]=\beta_s\{\theta\tau_h(\tau_s)+\sigma\lambda(x(\tau_s))\}+\beta_h\tau_h(\tau_s)$ and $\E[Q\mid S=\tau_s,H>\tau_h(\tau_s)]=\beta_s\tau_s+\beta_h\{\theta\tau_s+\sigma\lambda(y(\tau_s))\}$; subtracting $\beta_s\tau_s+\beta_h\tau_h(\tau_s)$ from each yields
\begin{equation}
\label{eq:matched_size_quality_derivative}
N'(\tau_s) = \sigma z_s\bigl\{\beta_s e(x(\tau_s)) - \beta_h e(y(\tau_s))\bigr\},
\end{equation}
with $x'(\tau_s)=(1-\theta\tau_h'(\tau_s))/\sigma>0$ and $y'(\tau_s)=(\tau_h'(\tau_s)-\theta)/\sigma<0$ by \eqref{eq:matched_size_contour_derivative}.

\emph{The optimum.}
If $\theta\ge\theta^\star$, then $\beta_s\le 0$.
Because $e>0$ and $\beta_h>0$ (Lemma~\ref{lem:normal-mean-excess}), \eqref{eq:matched_size_quality_derivative} gives $N'(\tau_s)<0$ at every $\tau_s\in(-\infty,t_{\pi_0})$.
Endpoint continuity makes assessor-only selection $(-\infty,t_{\pi_0})$ the unique maximum, and every reduction in assessor workload along the family strictly lowers expected selected quality.

If $\theta<\theta^\star$, then $\beta_s>0$.
Because $e$ is continuous and strictly decreasing from $+\infty$ to $0$ (Lemma~\ref{lem:normal-mean-excess}), $\beta_s e(x(\tau_s))-\beta_h e(y(\tau_s))$ is continuous and strictly decreasing in $\tau_s$, tending to $+\infty$ as $\tau_s\to-\infty$ ($x\to-\infty$, $y\to+\infty$) and to $-\infty$ as $\tau_s\uparrow t_{\pi_0}$ ($x\to+\infty$, $y\to-\infty$).
It therefore vanishes at a unique $\tau_s^*\in(-\infty,t_{\pi_0})$; expected selected quality strictly increases before $\tau_s^*$ and strictly decreases afterward, so $(\tau_s^*,\tau_h(\tau_s^*))$ is the unique global optimum, strictly improves on both single-stage endpoints, and saves assessor work ($r(\tau_s^*)<1$).\Halmos
\endproof

\subsection{Proof of Proposition~\ref{prop:matched_workload_quota}: Equal Workload and Final Selection Size}
\label{proof:matched_workload_quota}

\paragraph{Proof idea.}
Conditioning on $S>\tau_s$ makes the shortlist distribution of $H$ strongly log-concave, so its density at any interior selection percentile strictly exceeds the standard-normal density at that same percentile, making both the term proportional to screener accuracy $\theta_s$ and the quantile-density term in $\Delta_{\mathrm{quota}}$ strictly positive.

\begin{lemma}[Quantile-Density Comparison]
\label{lem:gaussian_quantile_density}
Let $f$ be a positive, twice continuously differentiable density on $\R$ with distribution function $F$ such that $f(x)\to 0$ as $|x|\to\infty$.
If $V=-\log f$ satisfies $V''(x)\ge 1$ for every $x\in\R$, then
\[
f(F^{-1}(u)) \;\ge\; \phi(\Phi^{-1}(u)),
\qquad
0 < u < 1,
\]
with strict inequality whenever $V''(x)>1$ for every $x\in\R$.
\end{lemma}

\proof{Proof of Lemma~\ref{lem:gaussian_quantile_density}.}
Define $I(u)=f(F^{-1}(u))$ and $J(u)=\phi(\Phi^{-1}(u))$, both positive on $(0,1)$ and extending continuously to $0$ at $0$ and $1$.
Writing $x=F^{-1}(u)$ and differentiating gives
\[
I'(u) = -V'(x),
\qquad
I''(u) = -\frac{V''(x)}{I(u)} \le -\frac{1}{I(u)},
\qquad
J''(u) = -\frac{1}{J(u)}.
\]
If $I-J$ took a negative value anywhere on $(0,1)$, its continuous extension to $[0,1]$ would attain a negative minimum at an interior point $u_0\in(0,1)$ where $I(u_0)<J(u_0)$, implying $(I-J)''(u_0)\le -1/I(u_0)+1/J(u_0)<0$, contradicting $(I-J)''(u_0)\ge 0$.
Thus $I\ge J$; when $V''>1$ everywhere, any interior point with $I(u_0)=J(u_0)$ would likewise be a local minimum of $I-J\ge 0$ with strictly negative second derivative, proving $I(u)>J(u)$ for all $u\in(0,1)$.\Halmos
\endproof

\proof{Proof of Proposition~\ref{prop:matched_workload_quota}.}
Fix finite cutoffs $(\tau_s,\tau_h)$, suppress the arguments of $\pi,z_s,z_h$, and write
\[
r = \overline\Phi(\tau_s),
\qquad
q = \frac{\pi}{r}\in(0,1),
\qquad
\tau_h^{\mathrm{rnd}} = \Phi^{-1}(1-q).
\]
Independent random shortlisting at rate $r$, followed by $H>\tau_h^{\mathrm{rnd}}$, matches expected assessor workload $r$ and final selection probability $rq=\pi$, achieving expected selected quality $\theta_h\phi(\tau_h^{\mathrm{rnd}})/q$.

The conditional density of $H$ given $S>\tau_s$ is
\[
f(x) = \frac{\phi(x)}{r}\,\overline\Phi\!\left(\frac{\tau_s-\theta x}{\sigma}\right),
\]
which is positive and smooth, with $f(x)\le\phi(x)/r\to 0$ at both tails.
Setting $t=(\tau_s-\theta x)/\sigma$, \eqref{eq:normal_mean_excess_derivative} gives $\lambda'(t)=\lambda(t)e(t)>0$, so
\[
(-\log f)''(x) = 1 + \frac{\theta^2}{\sigma^2}\lambda(t)e(t) > 1
\qquad\text{for all } x\in\R.
\]
Letting $F$ denote the distribution function of $f$, we have $F(\tau_h)=1-q=\Phi(\tau_h^{\mathrm{rnd}})$, so Lemma~\ref{lem:gaussian_quantile_density} yields
\begin{equation}
\label{eq:matched_quota_density}
f(\tau_h) > \phi(\tau_h^{\mathrm{rnd}}).
\end{equation}
Substituting $z_h=rf(\tau_h)$ into \eqref{eq:expected_quality_AB} and subtracting the random-shortlist benchmark gives
\begin{equation}
\label{eq:matched_quota_decomposition}
\Delta_{\mathrm{quota}}
= \frac{\theta_s z_s}{\pi} + \frac{\theta_h}{q}\bigl\{f(\tau_h)-\phi(\tau_h^{\mathrm{rnd}})\bigr\} > 0,
\end{equation}
since $\theta_s,z_s,\pi>0$ and \eqref{eq:matched_quota_density} holds with $\theta_h>0$ at every finite threshold pair, regardless of whether $\theta$ exceeds $\theta_s/\theta_h$.\Halmos
\endproof

\subsection{Gaussian Copulas: Robustness to Marginal Transformations}
\label{proof:gaussian_copula_rank}

\paragraph{Proof idea.}
Rank-normal scores $(Q^G,S^G,H^G)$ recover a standard trivariate Gaussian vector, with $Q=g(Q^G)$ nondecreasing.
Total-covariance association gives $\Delta\ge0$ when $\rho\le\rho_s/\rho_h$; monotone convergence on rejected cases gives $\Delta<0$ at very permissive screener cutoffs when $\rho>\rho_s/\rho_h$.

For continuous marginals $(F_Q,F_S,F_H)$, define the latent rank-normal variables
\[
Q^G = \Phi^{-1}(F_Q(Q)),
\qquad
S^G = \Phi^{-1}(F_S(S)),
\qquad
H^G = \Phi^{-1}(F_H(H)),
\]
let $\rho_s=\Corr(Q^G,S^G)$, $\rho_h=\Corr(Q^G,H^G)$, and $\rho=\Corr(S^G,H^G)$, and write $\mathbf{\Sigma}_G$ for their correlation matrix (note that these latent correlations generally differ from observed Pearson correlations under nonlinear marginals).

\begin{proposition}[Gaussian-Copula Extension on Original Quality]
\label{prop:gaussian_copula_rank}
Let $(Q,S,H)$ have continuous marginals $(F_Q,F_S,F_H)$ and a Gaussian copula, with $\E[|Q|]<\infty$.
Suppose $0<\rho_s\le\rho_h<1$, $0<\rho<1$, and $\mathbf{\Sigma}_G\succeq 0$.
Call a finite cutoff pair $(\tau_s,\tau_h)$ admissible if $0<F_S(\tau_s)<1$ and $0<F_H(\tau_h)<1$, and define
\[
\Delta(\tau_s,\tau_h) = \E[Q\mid S>\tau_s,H>\tau_h] - \E[Q\mid H>\tau_h],
\qquad
\calT_G = \bigl\{(\tau_s,\tau_h)\text{ admissible} : \Delta(\tau_s,\tau_h) < 0\bigr\}.
\]
If $\rho\le\rho_s/\rho_h$, screening weakly increases expected quality at every admissible cutoff pair, so $\calT_G=\varnothing$.
If $\rho>\rho_s/\rho_h$, then $\calT_G\ne\varnothing$: for each fixed admissible $\tau_h$, there exists $u_0\in(0,1)$ such that every screener cutoff satisfying $0<F_S(\tau_s)<u_0$ is harmful.
The result allows bounded quality and a singular three-dimensional latent correlation matrix $\mathbf{\Sigma}_G$.
\end{proposition}

\proof{Proof of Proposition~\ref{prop:gaussian_copula_rank}.}
Because the marginals are continuous, the probability integral transforms are uniform and $(Q^G,S^G,H^G)$ is standard trivariate Gaussian with correlation matrix $\mathbf{\Sigma}_G$.
With the generalized inverse $F_Q^{-1}(u)=\inf\{x:F_Q(x)\ge u\}$, the function $g(z)=F_Q^{-1}(\Phi(z))$ is real-valued, nonconstant, and nondecreasing, with $Q=g(Q^G)$ almost surely and $\E[|g(Q^G)|]<\infty$.
For an admissible cutoff pair, set $a_s=\Phi^{-1}(F_S(\tau_s))\in\R$ and $a_h=\Phi^{-1}(F_H(\tau_h))\in\R$.
Continuity of $F_S,F_H$ implies $\{S>\tau_s\}=\{S^G>a_s\}$ and $\{H>\tau_h\}=\{H^G>a_h\}$ almost surely (flat portions carry zero probability mass), and conversely every finite $(a_s,a_h)$ is attained by $(F_S^{-1}(\Phi(a_s)),F_H^{-1}(\Phi(a_h)))$.
Because $0<\rho<1$, both $\{S^G>a_s,H^G>a_h\}$ and $\{S^G\le a_s,H^G>a_h\}$ have positive probability and finite conditional means of $Q$.

By the residual representation \eqref{eq:gaussian-regression-residual},
\[
Q^G = \beta_s^G S^G + \beta_h^G H^G + \varepsilon,
\qquad
\beta_s^G = \frac{\rho_s-\rho\cdot\rho_h}{1-\rho^2},
\qquad
\beta_h^G = \frac{\rho_h-\rho\cdot\rho_s}{1-\rho^2} > 0,
\]
where $\varepsilon\sim\mathcal{N}(0,v_e)$ is independent of $(S^G,H^G)$ with variance $v_e=1-\rho_h^2-(\rho_s-\rho\cdot\rho_h)^2/(1-\rho^2)\in[0,1)$ ($\varepsilon=0$ almost surely when $v_e=0$).
For $m_g(u)=\E[g(u+\varepsilon)]$, the expectation is finite at every $u\in\R$ (dominated by a finite multiple of the standard-normal density when $0<v_e<1$, and equal to $g(u)$ when $v_e=0$) and nondecreasing.

\emph{Safe regime: $\rho\le\rho_s/\rho_h$.}
Here $\beta_s^G\ge 0$, so $\E[Q\mid S^G=s,H^G=h]=m_g(\beta_s^G s+\beta_h^G h)$ is nondecreasing in $s$ at each fixed $h$.
For $I_s=\mathbf{1}_{\{S^G>a_s\}}$, Lemma~\ref{lem:scalar-association} gives $\Cov(Q,I_s\mid H^G=h)\ge 0$.
Also, $k(h)=\E[Q\mid H^G=h]$ is finite and nondecreasing because $Q^G\mid H^G=h\sim\mathcal{N}(\rho_h h,1-\rho_h^2)$ and $g$ is nondecreasing, while $w(h)=\Pr(S^G>a_s\mid H^G=h)=\overline\Phi((a_s-\rho h)/\sqrt{1-\rho^2})$ is increasing because $\rho>0$.
Lemmas~\ref{lem:scalar-association} and~\ref{lem:selection-covariance} therefore yield
\[
\Cov(Q,I_s\mid H^G>a_h)
= \E[\Cov(Q,I_s\mid H^G)\mid H^G>a_h] + \Cov(k(H^G),w(H^G)\mid H^G>a_h) \ge 0,
\]
giving $\Delta(\tau_s,\tau_h)\ge 0$ everywhere and $\calT_G=\varnothing$.

\emph{Harm-possible regime: $\rho>\rho_s/\rho_h$.}
Now $\beta_s^G<0$.
Fix $a_h$, set $\mu_h=\E[Q\mid H^G>a_h]$, and let $g_+=\sup_{z\in\R} g(z)\in\R\cup\{+\infty\}$; monotone convergence applied to $g(u+\varepsilon)-g(\varepsilon)$ for $u\ge 0$ gives $m_g(u)\to g_+$ as $u\to+\infty$.
On $\{S^G\le a_s,H^G>a_h\}$, we have $\beta_s^G S^G+\beta_h^G H^G\ge\beta_s^G a_s+\beta_h^G a_h$, so independence of $\varepsilon$ and monotonicity of $m_g$ give
\[
\E[Q\mid S^G\le a_s,H^G>a_h] \ge m_g(\beta_s^G a_s+\beta_h^G a_h) \longrightarrow g_+
\qquad\text{as } a_s\to-\infty.
\]
In addition, $\mu_h<g_+$: when $g_+=+\infty$ this follows from finiteness of $\mu_h$, and when $g_+<\infty$ it follows because $Q^G\mid H^G>a_h$ has full support on $\R$ ($\rho_h<1$) while nonconstant monotone $g$ puts positive mass strictly below $g_+$.
Hence $\E[Q\mid S^G\le a_s,H^G>a_h]>\mu_h$ for all sufficiently negative finite $a_s$, and splitting $\{H^G>a_h\}$ into retained and rejected cases gives
\[
\Delta(\tau_s,\tau_h)
= -\frac{\Pr(S^G\le a_s\mid H^G>a_h)}{\Pr(S^G>a_s\mid H^G>a_h)}\bigl(\E[Q\mid S^G\le a_s,H^G>a_h]-\mu_h\bigr) < 0.
\]
Since $F_S(\tau_s)=\Phi(a_s)$, sufficiently negative finite $a_s$ correspond to positive $F_S(\tau_s)$ below $u_0$, proving $\calT_G\ne\varnothing$.\Halmos
\endproof

\paragraph{Monotone payoff transforms and stochastic dominance.}
The same proof establishes the threshold dichotomy $\rho\le\rho_s/\rho_h$ for any nonconstant nondecreasing payoff transformation $g(Q^G)$ with $\E[|g(Q^G)|]<\infty$, including bounded or step-function utilities (while nonlinear marginal transformations of $Q$ can shift which specific cutoff pairs are harmful above $\rho_s/\rho_h$).
In particular, applying the safe-regime argument to the bounded nondecreasing indicator $g_q(z)=\mathbf{1}\{g(z)>q\}$ gives
\[
\Pr(Q>q\mid S>\tau_s,H>\tau_h) \;\ge\; \Pr(Q>q\mid H>\tau_h)
\]
for every $q\in\R$ and every admissible cutoff pair whenever $\rho\le\rho_s/\rho_h$: screening improves the selected quality distribution in first-order stochastic dominance without requiring any moment assumption on $Q$.

\subsection{Student-\texorpdfstring{$t$}{t} Copulas and Very Permissive Screening}
\label{proof:student_t_permissive_harm}

\paragraph{Proof idea.}
Under a Student-$t_\nu$ copula with finite degrees of freedom, symmetric heavy tail dependence allows an extremely low screener score to co-occur with extremely high quality and an assessor score above $\tau_h$.
When quality is unbounded above, those rare rejected cases carry higher average quality than the assessor's full selection, creating a small negative $\Delta$ as the latent screener cutoff tends to $-\infty$.

\begin{proposition}[Harm Under Very Permissive Screening with Student-\texorpdfstring{$t$}{t} Copulas]
\label{prop:student_t_permissive_harm}
Let $(X_Q,X_S,X_H)\sim t_\nu(0,R)$ with $0<\nu<\infty$ and positive-definite unit-diagonal scale matrix $R$.
Let $Q=g(X_Q)$ where $g$ is nondecreasing, bounded below, unbounded above, and satisfies $\E[|Q|]<\infty$.
For every finite $h\in\R$ and all sufficiently negative $s$,
\[
\Delta_g(s,h) \;\equiv\; \E[Q\mid X_S>s,X_H>h] - \E[Q\mid X_H>h] < 0,
\]
and $\Delta_g(s,h)\to 0$ as $s\to-\infty$.
\end{proposition}

\proof{Proof of Proposition~\ref{prop:student_t_permissive_harm}.}
Write $Y=(X_Q,X_H)^\top$, let $R_{YY}$ be its $2\times 2$ scale block, and set $r=(R_{QS},R_{HS})^\top$, so the Schur complement $C=R_{YY}-rr^\top$ is positive definite (requiring no finite latent moments because $R$ and $C$ are scale matrices).
At $(Y,X_S)=(y,-t)$, the joint Student-$t$ quadratic form equals $t^2+(y+tr)^\top C^{-1}(y+tr)$, so the conditional density of $Y\mid X_S=-t$ is proportional to $(1+(y+tr)^\top C^{-1}(y+tr)/(\nu+t^2))^{-(\nu+3)/2}$.
Hence
\begin{equation}
\label{eq:student_t_conditional_scale}
Y\mid X_S=-t \;\stackrel{d}{=}\; -tr + \sqrt{\frac{\nu+t^2}{\nu+1}}\,Z,
\qquad
Z \sim t_{\nu+1}(0,C).
\end{equation}
Fix $h\in\R$ and write $B_h=\{X_H>h\}$.
Dividing \eqref{eq:student_t_conditional_scale} by $t>0$ under a common realization of $Z$ gives $(Y/t)\mid (X_S=-t) \to W \equiv -r + Z/\sqrt{\nu+1}$ as $t\to+\infty$.
Because $W$ has strictly positive density on $\R^2$ and zero mass on $\{W_Q=1\}$ and $\{W_H=0\}$, bounded convergence yields
\begin{equation}
\label{eq:student_t_cross_tail_probability}
p_t \;\equiv\; \Pr(X_Q>t,X_H>h\mid X_S=-t) \;\longrightarrow\; \Pr(W_Q>1,W_H>0) \;\equiv\; p_* > 0.
\end{equation}
Let $\ell\in\R$ be a lower bound for $g$.
Monotonicity of $g$, $\Pr(B_h\mid X_S=-t)\le 1$, and \eqref{eq:student_t_cross_tail_probability} imply
\[
\E[Q\mid X_S=-t,B_h]
\;\ge\; \ell + (g(t)-\ell)\frac{p_t}{\Pr(B_h\mid X_S=-t)}
\;\ge\; \ell + (g(t)-\ell)p_t \;\longrightarrow\; +\infty
\]
as $t\to+\infty$, because $g(t)\to+\infty$ and $p_t\to p_*>0$.
Since $\mu_h=\E[Q\mid B_h]$ is finite by integrability of $Q$, there exists $T>0$ such that $\E[Q\mid X_S=-t,B_h]\ge \mu_h+1$ for all $t>T$.
Integrating over $D_s=\{X_S\le s\}$ for any $s<-T$ gives $\mu_{\mathrm{rej}}(s,h)\equiv \E[Q\mid D_s,B_h]\ge \mu_h+1>\mu_h$.
With $q_{\mathrm{rej}}(s,h)=\Pr(D_s\mid B_h)\in(0,1)$, the mixture identity gives
\[
\Delta_g(s,h) = \frac{q_{\mathrm{rej}}(s,h)}{1-q_{\mathrm{rej}}(s,h)}\bigl(\mu_h-\mu_{\mathrm{rej}}(s,h)\bigr) < 0.
\]
Dominated convergence on $Q\mathbf{1}_{\{X_S>s\}}\mathbf{1}_{B_h}$ with $\Pr(X_S>s,B_h)\to\Pr(B_h)>0$ gives $\Delta_g(s,h)\to 0$ as $s\to-\infty$.\Halmos
\endproof

\begin{corollary}[Exponential Quality Margins]
\label{cor:student_t_exponential}
For every nondegenerate trivariate Student-$t$ copula with finite degrees of freedom, exponential quality admits harmful screening at every fixed finite latent assessor cutoff when screening is sufficiently permissive, and this conclusion is invariant to positive affine standardization of $Q$ and strictly increasing transformations of $(S,H)$.
\end{corollary}

\proof{Proof of Corollary~\ref{cor:student_t_exponential}.}
With $T_\nu$ denoting the univariate $t_\nu$ CDF, $Q=-\log(1-T_\nu(X_Q))$ is standard exponential, which is nondecreasing, bounded below by zero, unbounded above, and integrable, so Proposition~\ref{prop:student_t_permissive_harm} applies; positive affine rescaling of $Q$ and strictly increasing score transformations preserve selection events and the sign of $\Delta_g$.\Halmos
\endproof

Because $0<q_{\mathrm{rej}}(s,h)=\Pr(X_S\le s,X_H>h)/\Pr(X_H>h)\le T_\nu(s)/\Pr(X_H>h)$, as $s\to-\infty$ the marginal screener pass rate $1-T_\nu(s)$ approaches $1$, the conditional rejected share $q_{\mathrm{rej}}(s,h)$ approaches $0$, and the quality difference approaches $0$ from below.
Proposition~\ref{prop:student_t_permissive_harm} is consistent with positive estimated gains across the grid in Table~\ref{tab:copula-sim}.

\subsection{Vine Copulas: Safety Under Asymmetric Tail Dependence}
\label{proof:vine_safe}

The Clayton and survival-Clayton C-vines in Section~\ref{subsec:copula-simulations} show that asymmetric tail dependence need not produce harm.
Nonnegative conditional $Q$--$S\mid H$ dependence, together with the stated $Q$--$H$ and $S$--$H$ pair-copula conditions, suffices for safety at every admissible cutoff pair.
As in the Gaussian analysis, the proof separates screening's effect within assessor-score groups from its effect on their composition.

\begin{proposition}[No Harm Under Nonnegative Conditional Vine Dependence]
\label{prop:vine_safe}
Let $(Q,S,H)$ have continuous marginals with $\E[|Q|]<\infty$ and a simplified C-vine rooted at $H$ whose $Q$--$H$ pair-copula is Gaussian with correlation $r_h\in[0,1)$, whose $S$--$H$ pair-copula is Clayton or survival Clayton with parameter $\kappa>0$, and whose conditional $Q$--$S\mid H$ pair-copula is Gaussian with constant correlation $r_c\in[0,1)$.
Then $\E[Q\mid S>\tau_s,H>\tau_h]\ge\E[Q\mid H>\tau_h]$ for every cutoff pair with $F_S(\tau_s),F_H(\tau_h)\in(0,1)$, and the same inequality holds for any nondecreasing $g(Q)$ with $\E[|g(Q)|]<\infty$ (including indicator functions $g_q(Q)=\mathbf{1}\{Q>q\}$, yielding first-order stochastic dominance).
\end{proposition}

\proof{Proof of Proposition~\ref{prop:vine_safe}.}
Write $U_Q=F_Q(Q)$, $U_S=F_S(S)$, $U_H=F_H(H)$, $A=\{S>\tau_s\}$, $B=\{H>\tau_h\}$, and $I_s=\mathbf{1}_A$.
Positive pair-copula densities on $(0,1)^2$ give $\Pr(A\mid B)>0$, so Lemma~\ref{lem:selection-covariance} gives $\Delta(\tau_s,\tau_h)=\Cov(Q,I_s\mid B)/\Pr(A\mid B)$ with $\Cov(Q,I_s\mid B)$ decomposed via \eqref{eq:selection_total_covariance}.
At fixed $H=h$, let $V_Q=F_{Q\mid h}(Q)$ and $V_S=F_{S\mid h}(S)$ denote the conditional probability integral transforms; the Gaussian conditional pair-copula gives $\Phi^{-1}(V_Q)=r_c\Phi^{-1}(V_S)+\sqrt{1-r_c^2}\,Z$ with $Z\sim\mathcal{N}(0,1)$ independent of $V_S$.
Because $r_c\ge 0$ and conditional quantiles are nondecreasing, $v\mapsto\E[F_{Q\mid h}^{-1}(\Phi(r_c\Phi^{-1}(v)+\sqrt{1-r_c^2}\,Z))]$ is nondecreasing, and $I_s=\mathbf{1}_{\{V_S>F_{S\mid h}(\tau_s)\}}$ almost surely, so Lemma~\ref{lem:scalar-association} gives $\Cov(Q,I_s\mid H=h)\ge 0$.
Similarly, the Gaussian $Q$--$H$ copula represents $Q\mid (U_H=v)$ as $F_Q^{-1}(\Phi(r_h\Phi^{-1}(v)+\sqrt{1-r_h^2}\,Z))$, which is nondecreasing in $v$ since $r_h\ge 0$, making $k(h)=\E[Q\mid H=h]$ nondecreasing.
For the Clayton copula $C_\kappa(u,v)=(u^{-\kappa}+v^{-\kappa}-1)^{-1/\kappa}$, $\Pr(U_S\le u\mid U_H=v)=\partial_2 C_\kappa(u,v)=[1+(u^{-\kappa}-1)v^\kappa]^{-1-1/\kappa}$ decreases in $v$, and the survival-Clayton conditional CDF $1-\partial_2 C_\kappa(1-u,1-v)$ likewise decreases in $v$, so $w(h)=\Pr(A\mid H=h)$ increases in $h$ under either orientation.
Lemmas~\ref{lem:scalar-association} and~\ref{lem:selection-covariance} therefore give $\Cov(Q,I_s\mid B)\ge 0$ and $\Delta(\tau_s,\tau_h)\ge 0$ (and identically for $g(Q)$).\Halmos
\endproof

\subsection{Positive Screening Costs Exclude Both Extreme Screener Cutoffs}
\label{proof:screening_cost}

\paragraph{Proof idea.}
Allocating per-case screening cost $\kappa>0$ across the selected share $\pi(\tau_s,\tau_h;\theta)$ compares $v\pi(\tau_s,\tau_h;\theta)\Delta(\tau_s,\tau_h)$ against $\kappa$; because $\pi\Delta\to 0$ at both $\tau_s\to-\infty$ and $\tau_s\to+\infty$, the net per-selection cost margin turns strictly negative at both threshold extremes.

Fix a finite assessor cutoff $\tau_h$, a cost $\kappa>0$ per initially screened case, and a value $v>0$ per unit of selected quality.
Because fraction $\pi(\tau_s,\tau_h;\theta)$ of screened cases reaches selection, the screening cost per selected case is $\kappa/\pi(\tau_s,\tau_h;\theta)$.
Screening covers its cost per selected case relative to random shortlisting precisely when
\[
M(\tau_s,\tau_h) \;\equiv\; v\,\pi(\tau_s,\tau_h;\theta)\Delta(\tau_s,\tau_h) - \kappa \;\ge\; 0.
\]
This multiplies the per-selection net value comparison by $\pi>0$; it does not compare total output across volumes.

At both screener extremes,
\begin{equation}
\label{eq:screening_cost_limits}
\lim_{\tau_s\to-\infty} M(\tau_s,\tau_h) = \lim_{\tau_s\to+\infty} M(\tau_s,\tau_h) = -\kappa < 0.
\end{equation}
For the first limit, $\pi(\tau_s,\tau_h;\theta)\to\overline\Phi(\tau_h)$ and $\Delta(\tau_s,\tau_h)\to 0$, giving $M(\tau_s,\tau_h)\to-\kappa$.
For the second, \eqref{eq:appendix_boundary_raw} gives $\pi\Delta=\theta_s z_s+\theta_h z_h-\theta_h\lambda(\tau_h)\pi\to 0$ as $\tau_s\to+\infty$, because $0<z_s\le\phi(\tau_s)\to 0$, $0<\pi\le\overline\Phi(\tau_s)\to 0$, and $z_h=\phi(\tau_h)\overline\Phi((\tau_s-\theta\tau_h)/\sigma)\to 0$.
Thus in every correlation regime and at each fixed finite assessor cutoff $\tau_h$, sufficiently permissive and sufficiently selective screening both yield strictly negative per-selection cost margins, so the set of screener cutoffs with $M(\tau_s,\tau_h)\ge 0$ is bounded (and may be empty).

\subsection{Agreement Alone Does Not Identify the Helpful vs. Harmful Regime}
\label{proof:nonidentification}

\paragraph{Proof idea.}
The same observed screener and assessor scores can describe two populations with opposite implications for screening: in one, every pair of finite cutoffs improves selected quality; in the other, permissive cutoffs actively reduce it.
Both the joint $(S,H)$ distribution and the assessor's accuracy $\theta_h$ remain identical across the two populations, so score agreement data cannot distinguish them.

For arbitrary $0<\theta<1$ and $0<\theta_h<1$, set
\[
\delta = \frac{\theta\cdot\theta_h(1-\theta)(1-\theta_h)}{2} > 0,
\qquad
\theta_s^{\pm} = \theta\cdot\theta_h \pm \delta.
\]
Both choices satisfy $0<\theta_s^{\pm}<\theta_h$ because $0<\delta<\theta\cdot\theta_h$ and $\delta<\theta_h(1-\theta)$.
Writing $d=(1-\theta)(1-\theta_h)\in(0,1)$, we have $0<\delta<d$, so $\delta^2<d\le(1-\theta^2)(1-\theta_h^2)$ and both trivariate correlation matrices have equal, strictly positive determinants:
\[
\det\mathbf{\Sigma}^{\pm}
= (1-\theta^2)(1-\theta_h^2) - (\theta_s^{\pm}-\theta\cdot\theta_h)^2
= (1-\theta^2)(1-\theta_h^2) - \delta^2 > 0.
\]
Both populations satisfy Assumption~\ref{assump:model}, generate the exact same centered bivariate standard-normal law for $(S,H)$ with correlation $\theta$, and share the exact same assessor accuracy $\theta_h$.
Yet $\theta_s^+-\theta\cdot\theta_h=+\delta>0$ whereas $\theta_s^--\theta\cdot\theta_h=-\delta<0$, so Proposition~\ref{prop:harmful_screener} gives $\calT=\varnothing$ in the first population and $\calT\ne\varnothing$ in the second.
Even population-level agreement data and a known assessor accuracy $\theta_h$ cannot settle the regime without information about quality.

\subsection{Proxy Training on Assessor Scores}
\label{appx:proxy-training}

\paragraph{Proof idea.}
Because $(U_q,U_e)$ are orthogonal standard normals, population least squares of $H$ on $(U_q,U_e)$ weights each feature by its covariance with $H$; standardizing the fitted predictor yields closed-form $(\theta,\theta_s)$ whose boundary gap $\theta_s-\theta\cdot\theta_h$ has the sign of $r_q-r_e$.

Let $U_q,U_e,V_q,V_e$ be independent standard Gaussian variables, where the screener observes $(U_q,U_e)$, and for $0<\theta_h<1$, $0<r_q<1$, and $0\le r_e<1$ recall
\[
Q = \sqrt{r_q}\,U_q + \sqrt{1-r_q}\,V_q,
\qquad
\varepsilon_h = \sqrt{r_e}\,U_e + \sqrt{1-r_e}\,V_e,
\qquad
H = \theta_h Q + \sqrt{1-\theta_h^2}\,\varepsilon_h.
\]
Both $Q$ and $H$ have mean zero and unit variance with $\Corr(H,Q)=\theta_h$, while $(U_q,U_e)$ explain fraction $r_q$ of quality variance and fraction $r_e$ of assessor-error variance.

\paragraph{What training learns.}
For any intercept $c$ and coefficients $a,b$, expanding mean squared error against $H$ gives
\[
\E\bigl[(H-c-aU_q-bU_e)^2\bigr]
= 1 - D + c^2 + \bigl(a-\theta_h\sqrt{r_q}\bigr)^2 + \bigl(b-\sqrt{1-\theta_h^2}\sqrt{r_e}\bigr)^2,
\]
where
\begin{equation}
\label{eq:proxy-training-variance}
D = \Var(M) = \theta_h^2 r_q + (1-\theta_h^2)r_e \in (0,1).
\end{equation}
Thus the population training objective uniquely selects $M=\theta_h\sqrt{r_q}\,U_q+\sqrt{1-\theta_h^2}\sqrt{r_e}\,U_e$ rather than assuming the fitted score's correlations in advance.
Standardizing $S=M/\sqrt{D}$ yields $\theta=\sqrt{D}$ and $\theta_s=\theta_h r_q/\sqrt{D}$, as in \eqref{eq:proxy-training-correlations}.

\paragraph{When the fit crosses the boundary.}
Subtracting $\theta\cdot\theta_h$ yields \eqref{eq:proxy-training-gap}:
\[
\theta_s - \theta\cdot\theta_h = \frac{\theta_h(1-\theta_h^2)(r_q-r_e)}{\sqrt{D}}.
\]
Every factor outside $r_q-r_e$ is positive, so the fitted screener crosses $\theta>\theta_s/\theta_h$ if and only if $r_e>r_q$ (equal explained fractions sit on the boundary; $r_q>r_e$ sits strictly below it).
The resulting trivariate correlation matrix has strictly positive determinant $[(1-\theta_h^2)/D][\theta_h^2 r_q(1-r_q)+(1-\theta_h^2)r_e(1-r_e)]>0$, and the maintained ordering $\theta_s\le\theta_h$ (equivalent to $r_q^2\le D$) holds automatically whenever $r_e\ge r_q$ since $D\ge r_q>r_q^2$ (while the correlation identities themselves do not require that ordering).
Better fit to the assessor is therefore not, by itself, a route into the trap: increasing either $r_q$ or $r_e$ improves fit to $H$, but they move the boundary test in opposite directions depending on which part of the assessor's judgment the features make predictable.

\subsection{Proof of Corollary~\ref{cor:assessor-anchoring}: Assessor Anchoring and the Agreement Boundary}
\label{appx:assessor-anchoring}

\paragraph{Proof idea.}
For an initially complementary pipeline, standardizing $H(\alpha)=(1-\alpha)H_0+\alpha S$ yields closed-form $(\theta(\alpha),\theta_h(\alpha))$ whose boundary gap factors cleanly around the Bayesian posterior weight $\alpha_c=\beta_{s,0}/(\beta_{s,0}+\beta_{h,0})$, where $\theta_h(\alpha)$ attains its unique peak while remaining above $\theta_{h,0}$ throughout $(\alpha_c,\alpha_{\mathrm{gain}})$.

\proof{Proof of Corollary~\ref{cor:assessor-anchoring}.}
Let $(Q,S,H_0)$ satisfy Assumption~\ref{assump:model} with baseline correlations $\theta_0=\Corr(S,H_0)\in(0,1)$ and $\theta_{h,0}=\Corr(H_0,Q)\in[\theta_s,1)$, and suppose the assessor uses $H(\alpha)=(1-\alpha)H_0+\alpha S$ for $\alpha\in(0,1)$.
At each fixed $\alpha$, the random-shortlisting comparison retains this same assisted assessor rule (including exposure to $S$) and applies the same cutoff on the standardized score $\widetilde H(\alpha)=H(\alpha)/\sqrt{v_\alpha}$, changing only how cases reach Stage~2.

\emph{Updated correlations and feasibility.}
The anchored score has mean zero and variance
\[
v_\alpha = \Var(H(\alpha)) = (1-\alpha)^2+\alpha^2+2\alpha(1-\alpha)\theta_0 = 1-2\alpha(1-\alpha)(1-\theta_0)\in(0,1),
\]
with covariances $\Cov(S,H(\alpha))=(1-\alpha)\theta_0+\alpha$ and $\Cov(Q,H(\alpha))=(1-\alpha)\theta_{h,0}+\alpha\theta_s$; dividing by $\sqrt{v_\alpha}$ yields $\theta(\alpha)$ and $\theta_h(\alpha)$.
Linear transformation preserves joint Gaussianity and positive semidefiniteness; in addition, $v_\alpha-((1-\alpha)\theta_0+\alpha)^2=(1-\alpha)^2(1-\theta_0^2)>0$ gives $0<\theta(\alpha)<1$, while $(1-\alpha)\theta_{h,0}+\alpha\theta_s\ge\theta_s$ and $\sqrt{v_\alpha}<1$ give $\theta_h(\alpha)>\theta_s>0$.

\emph{The exact crossing condition.}
Define $A_0=\theta_s-\theta_0\cdot\theta_{h,0}$ and $D_0=(1-\theta_0)(\theta_s+\theta_{h,0})>0$.
Collecting terms gives
\begin{equation}
\label{eq:anchoring-gap}
\theta_s - \theta(\alpha)\cdot\theta_h(\alpha) = \frac{(1-\alpha)(A_0-\alpha D_0)}{v_\alpha}.
\end{equation}
Because $1-\alpha$, $v_\alpha$, and $\theta_h(\alpha)$ are positive, the gap is negative ($\theta(\alpha)>\theta_s/\theta_h(\alpha)$) if and only if $\alpha>\alpha_c\equiv A_0/D_0$.
When $A_0>0$, $D_0-2A_0=(1+\theta_0)(\theta_{h,0}-\theta_s)\ge 0$, giving $0<\alpha_c\le 1/2$ (with equality if and only if $\theta_{h,0}=\theta_s$).
At $\alpha=\alpha_c$ the gap vanishes, so Proposition~\ref{prop:harmful_screener} gives strict benefit at every finite cutoff pair when $\theta_h(\alpha_c)<1$, while in the singular perfect-assessor limit $\theta_h(\alpha_c)=1$ ($Q=\widetilde H(\alpha_c)$ almost surely, with $0<\theta(\alpha_c)<1$) Lemma~\ref{lem:scalar-association} directly gives $\E[\widetilde H(\alpha_c)\mid S>\tau_s,\widetilde H(\alpha_c)>\tau_h]>\lambda(\tau_h)$.
When $A_0\le 0$, every $\alpha\in(0,1)$ yields a strictly negative gap.

\emph{Peak accuracy and boundary crossing.}
Differentiating $\theta(\alpha)$ and $\theta_h(\alpha)$ gives
\begin{equation}
\label{eq:anchoring-derivatives}
\theta'(\alpha) = \frac{(1-\alpha)(1-\theta_0^2)}{v_\alpha^{3/2}} > 0,
\qquad
\theta_h'(\alpha) = \frac{A_0-\alpha D_0}{v_\alpha^{3/2}}.
\end{equation}
Thus $\theta(\alpha)>\theta_s/\theta_h(\alpha)$ exactly when $\theta_h'(\alpha)<0$.

If $A_0>0$, assessor accuracy rises strictly to its unique maximum at $\alpha_c$, then strictly falls.

\emph{The posterior interpretation.}
In the unassisted posterior mean, $\beta_{s,0}=A_0/(1-\theta_0^2)$ and $\beta_{h,0}=(\theta_{h,0}-\theta_0\cdot\theta_s)/(1-\theta_0^2)>0$ sum to $D_0/(1-\theta_0^2)>0$, giving
\begin{equation}
\label{eq:anchoring-posterior-weight}
\alpha_c = \frac{\beta_{s,0}}{\beta_{s,0}+\beta_{h,0}}.
\end{equation}
Substituting $H_0=(H(\alpha)-\alpha S)/(1-\alpha)$ into the baseline posterior yields
\begin{equation}
\label{eq:anchoring-posterior}
\E[Q\mid S=s,H(\alpha)=h]
= \left(\beta_{s,0}-\frac{\alpha}{1-\alpha}\beta_{h,0}\right)s + \frac{\beta_{h,0}}{1-\alpha}h.
\end{equation}
Holding the anchored assessment $H(\alpha)=h$ fixed, a higher $S$ implies a lower unanchored human score $H_0$, and that loss outweighs $S$'s direct conditional signal precisely when $\alpha>\alpha_c$.
At $\alpha=\alpha_c$, $\E[Q\mid S,H_0]=(\beta_{s,0}+\beta_{h,0})H(\alpha_c)$, and because the regression residual $\varepsilon=Q-\E[Q\mid S,H_0]$ is independent of $(S,H_0)$, the entire conditional distribution of $Q$ depends on $(S,H_0)$ solely through $H(\alpha_c)$, making $H(\alpha_c)$ a sufficient statistic for $(S,H_0)$ with respect to $Q$.

\emph{Accuracy gains can coexist with harmful screening.}
When $A_0>0$, direct expansion gives
\[
\theta_h(\alpha)^2 - \theta_{h,0}^2
= \frac{\alpha\bigl[2\theta_{h,0}A_0 - \alpha(\theta_{h,0}^2-\theta_s^2+2\theta_{h,0}A_0)\bigr]}{v_\alpha},
\]
which is strictly positive if and only if $0<\alpha<\alpha_{\mathrm{gain}}$, where
\begin{equation}
\label{eq:anchoring-gain-limit}
\alpha_{\mathrm{gain}}
= \frac{2\theta_{h,0}(\theta_s-\theta_0\cdot\theta_{h,0})}{\theta_{h,0}^2-\theta_s^2+2\theta_{h,0}(\theta_s-\theta_0\cdot\theta_{h,0})} \;\le\; 1
\end{equation}
(with equality if and only if $\theta_{h,0}=\theta_s$).
Because $\theta_h(\alpha_c)>\theta_{h,0}$, we have $\alpha_c<\alpha_{\mathrm{gain}}$, so every $\alpha\in(\alpha_c,\alpha_{\mathrm{gain}})$ improves standalone assessor accuracy relative to $\theta_{h,0}$ while making permissive screening cutoffs harmful.\footnote{%
For $(\theta_s,\theta_{h,0},\theta_0)=(0.35,0.70,0.30)$, $\alpha_c=4/21\approx 0.190$ and $\alpha_{\mathrm{gain}}=8/23\approx 0.348$.}
As $\alpha\to 1$, $\theta(\alpha)\to 1$ and $\theta_h(\alpha)\to\theta_s$ (the degenerate endpoint $\alpha=1$ sets $H=S$, violating $\theta<1$).\Halmos
\endproof

\FloatBarrier
\subsection{Harmful Region Under Ordered Thresholds}
\label{appx:ordered-thresholds}

Some applications impose $\tau_s<\tau_h$, although the two cutoffs index distinct standardized scores.
Restricting $(\tau_s,\tau_h)$ to $\{\tau_s<\tau_h\}$ leaves the agreement boundary unchanged: when $\theta\le\theta_s/\theta_h$, Proposition~\ref{prop:harmful_screener} gives strict benefit at every finite ordered pair, and when $\theta>\theta_s/\theta_h$, every choice $\tau_s<\min\{\tau_h,c(\tau_h)\}$ satisfies both $\Delta(\tau_s,\tau_h)<0$ and $\tau_s<\tau_h$ (Figure~\ref{fig:harmful-region-ordered}).

\begin{figure}[tbp]
\FIGURE
{\includegraphics[width=0.66\textwidth]{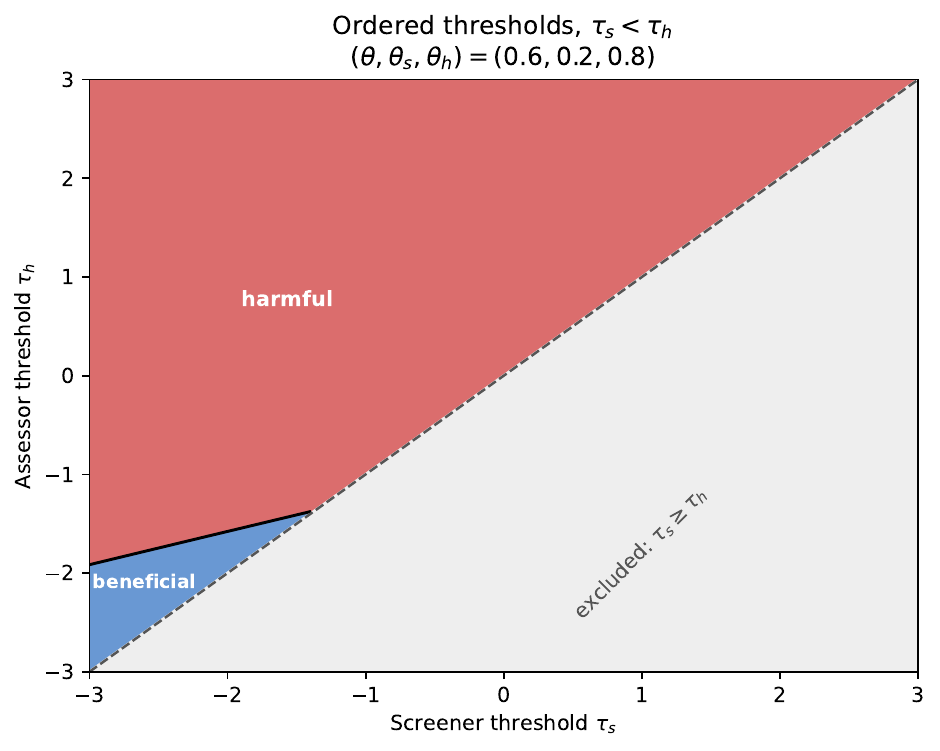}}
{The Harmful Region Remains Non-Empty Under Ordered Thresholds ($\tau_s<\tau_h$)\label{fig:harmful-region-ordered}}
{Applies the ordering constraint $\tau_s<\tau_h$ to $(\theta_s,\theta_h,\theta)=(0.20,0.80,0.60)$, matching Panel~(a) of Figure~\ref{fig:screening-cutoff-slice}.
Red marks $\Delta<0$, blue marks $\Delta>0$, and gray masks pairs with $\tau_s\ge\tau_h$.}
\end{figure}

\FloatBarrier
\section{Additional Details on Estimation and Simulations}
\label{sec:appx-estimation-details}

This appendix documents the prediction models, sample construction, cutoff estimation, sensitivity to alternative priors, and copula simulations supporting Sections~\ref{sec:empirical-case-study} and~\ref{subsec:copula-simulations}.

\subsection{Machine-Learning Architecture and Validation Performance}
\label{sec:ml_models}

Both Stage~1 ($\hat y^S$) and Stage~2 ($\hat y^H$) decision-propensity models fine-tune BigBird long-document transformers \citep{zaheer_big_2020} on concatenated candidate r\'esum\'e text and structured job-posting metadata (company, job title, business unit, job type, location, required skills, and keywords).
To respect the job-posting unit of analysis, we split all $3{,}608$ postings at the whole-posting level into training ($80\%$), validation ($10\%$), and disjoint hold-out test postings ($10\%$, or $360$ postings).
For Stage~1 screening, training and validation span $725{,}351$ application records and the hold-out test set spans $73{,}757$ records; for Stage~2 hiring-manager review, training and validation span $106{,}419$ shortlisted records and the hold-out test set spans $11{,}357$ shortlisted records (the pooled $\approx 15\%$ shortlist pass-through, as every shortlisted record carries a recorded manager decision).
Validation-selected hyperparameters use $3$ epochs, batch size $14$, learning rate $2\times 10^{-5}$, and weight decay $2\times 10^{-5}$.

Because Stage~2 decisions are observed only on the shortlist, the hiring-manager model uses inverse propensity weighting (IPW) so its training loss targets the full applicant pool, assuming positive screening propensities and conditional independence of shortlist inclusion and manager decisions given the observed r\'esum\'e and job text \citep{SeamanWhite2013}.
Figure~\ref{fig:roc_curve} plots unweighted pooled receiver operating characteristic (ROC) curves on the matched hold-out export: AUC is $0.83$ for the screening model ($73{,}696$ records) and $0.68$ for the hiring-manager model ($11{,}336$ shortlisted records).
Because both propensity models carry estimation error on shared text inputs, the resulting measurement error in $\hat\theta_j$ has no guaranteed sign without further assumptions.

\begin{figure}[tbp]
\FIGURE
{\includegraphics[width=0.78\textwidth]{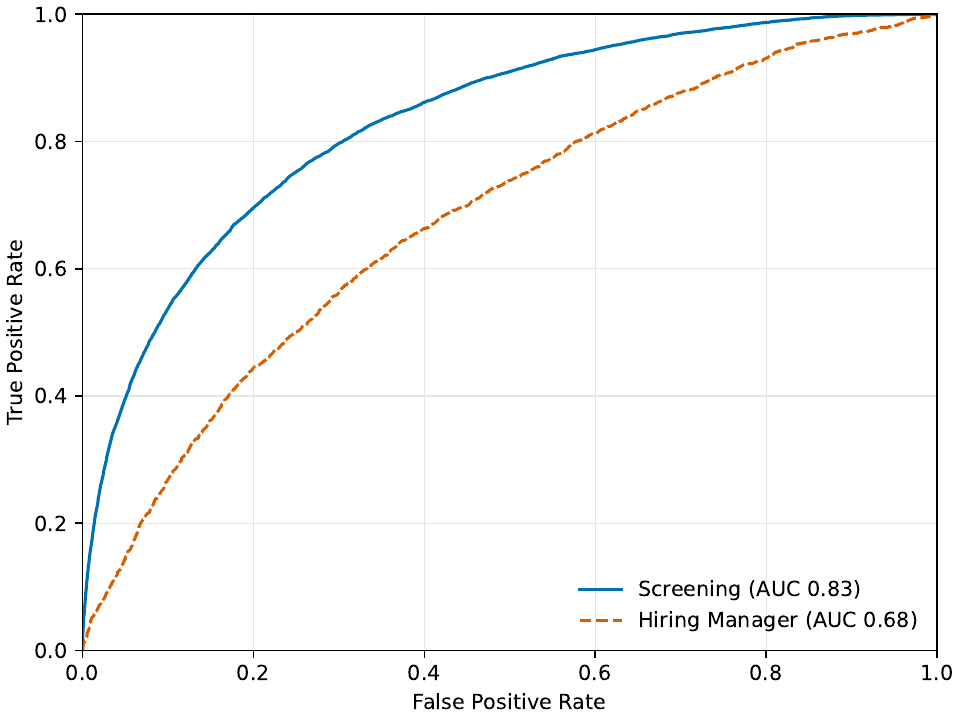}}
{Held-Out ROC Curves for the Screening and Hiring-Manager Propensity Models\label{fig:roc_curve}}
{Unweighted pooled ROC curves on the matched hold-out export: $73{,}696$ full-pool application records for Stage~1 screening (AUC $0.83$) and $11{,}336$ shortlisted records for Stage~2 hiring-manager decisions (AUC $0.68$).}
\end{figure}

\subsection{Rank-Normal Scores and Threshold Estimation}
\label{sec:threshold-estimation}

Under the working assumption of Section~\ref{sec:param_estimation}, the latent triple $(Q,S,H)$ within job posting $j$ has joint CDF $F_{Q,S,H}(x,y,z)=C(F_Q(x),F_S(y),F_H(z))$ for a three-dimensional Gaussian copula $C$ \citep{nelsen_introduction_2006,joe_dependence_2014}.
For posting $j$ with $n_j$ application records, let $\widehat F_{S,j}(\hat y^S_{i,j})=\operatorname{rank}_j(\hat y^S_{i,j})/(n_j+1)$ and $\widehat F_{H,j}(\hat y^H_{i,j})=\operatorname{rank}_j(\hat y^H_{i,j})/(n_j+1)$ denote the within-posting rank transforms (the denominator keeps ranks strictly between $0$ and $1$), and define the rank-normal scores
\begin{equation}
\label{eq:appx-rank-normal}
\hat S_{i,j} = \Phi^{-1}\!\bigl(\widehat F_{S,j}(\hat y^S_{i,j})\bigr),
\qquad
\hat H_{i,j} = \Phi^{-1}\!\bigl(\widehat F_{H,j}(\hat y^H_{i,j})\bigr),
\end{equation}
with $\hat\theta_j=\Corr(\hat{\bm{S}}_j,\hat{\bm{H}}_j)$ computed over all $n_j$ records in posting $j$.

Writing $n_{a,j}$ for total records in posting $j$, $n_{s,j}$ for records passing Stage~1, and $n_{h,j}$ for records passing both stages, the Gaussian-equivalent full-pool thresholds solve
\begin{align}
\hat\tau_{s,j} &= \Phi^{-1}\!\left(1-\frac{n_{s,j}}{n_{a,j}}\right), \\
1 - \Phi(\hat\tau_{s,j}) - \Phi(\hat\tau_{h,j}) + \Phi_2(\hat\tau_{s,j},\hat\tau_{h,j};\hat\theta_j) - \frac{n_{h,j}}{n_{a,j}} &= 0,
\end{align}
where $\Phi_2(\cdot,\cdot;\hat\theta_j)$ is the bivariate standard-normal CDF, so the first four terms equal $\pi(\hat\tau_{s,j},\hat\tau_{h,j};\hat\theta_j)$ by inclusion--exclusion.
Figure~\ref{fig:parameter_distr} displays the empirical distributions of $\hat\theta_j$, $\hat\tau_{s,j}$, and $\hat\tau_{h,j}$ across all $\HiringSamplePostings$ postings with finite estimates.

\FloatBarrier
\subsection{Hold-Out Sample Flow and Prior Sensitivity}
\label{sec:hiring-prior-sensitivity}

Table~\ref{tab:hiring-sample-flow} traces the hold-out test set to the $\HiringSamplePostings$ postings with finite estimates: one posting lacks a job-category match, and $\HiringExcludedPostings$ postings have boundary Stage~2 rates ($100\%$ in three postings and $0\%$ in one posting) that imply infinite $\hat\tau_{h,j}$.
All~$\HiringSamplePostings$~postings with finite $(\hat\theta_j,\hat\tau_{s,j},\hat\tau_{h,j})$ are retained without significance filtering, including $\HiringNonsignificantPostings$ correlations not significant at the two-sided $5\%$ level and $\HiringNonpositivePostings$ slightly negative correlations (whose $R_j<0$ cannot be crossed under positive stage accuracies and which contribute zero to the average harmful scenario share).
The two negative estimates fall outside the positive-agreement assumption in Section~\ref{sec:model}; the Gaussian upper-tail moment formulas remain valid for $|\theta|<1$, and nonpositive agreement with positive stage accuracies cannot produce fixed-cutoff harm.

\begin{table}[tbp]
\TABLE
{Sample Flow from Hold-Out Postings to the Estimation Sample\label{tab:hiring-sample-flow}}
{\begin{tabular}{@{}>{\raggedright\arraybackslash}p{4.0cm}rr>{\raggedright\arraybackslash}p{5.8cm}@{}}
\toprule
Sample & Postings & Records & Restriction \\
\midrule
Hold-out test set & $360$ & $73{,}757$ & Excluded from BigBird model fitting \\
Merged score export & $\HiringInputPostings$ & $73{,}696$ & Matched to job categories \\
Estimation sample & $\HiringSamplePostings$ & $73{,}422$ & Finite correlation and stage thresholds \\
\bottomrule
\end{tabular}}
{\NOTE{Note.} Counts include repeated applicant--posting records; no significance filter is used.}
\end{table}

Table~\ref{tab:hiring-prior-sensitivity} compares the three priors over $(\theta_s,\theta_h)$ (\HiringPriorDraws{} draws per prior, reused across postings and filtered for positive semidefiniteness with each $\hat\theta_j$): (i) the baseline hierarchical prior $\theta_s\sim\mathrm{Uniform}[0,1)$ and $\theta_h\mid\theta_s\sim\theta_s+(1-\theta_s)\mathrm{Uniform}[0,1)$ (feasible retention averaging $\HiringBaselineMeanRetention\%$, range $\HiringBaselineMinRetention\%$--$\HiringBaselineMaxRetention\%$); (ii) the uniform-triangle prior obtained by sorting two independent $\mathrm{Uniform}(0,1)$ draws; and (iii) the prior with lower screener accuracy $\theta_s\sim\mathrm{Beta}(2,5)$ with $\theta_h=\theta_s+(1-\theta_s)B$ for independent $B\sim\mathrm{Beta}(2,2)$.
Figure~\ref{fig:hiring-prior-summary} compares their mean harmful scenario shares.

\begin{table}[tbp]
\TABLE
{Hiring Results Under Alternative Priors on Stage Accuracy\label{tab:hiring-prior-sensitivity}}
{%
\begin{tabular}{lrrrr}
\toprule
Prior & Mean feasible (\%) & Min. feasible (\%) & Harmful (\%) & Loss (SD) \\
\midrule
Hierarchical & 74.7 & 42.0 & 25.6 & 0.097 \\
Uniform triangle & 89.4 & 63.4 & 37.1 & 0.099 \\
Lower screener accuracy & 98.0 & 66.1 & 38.7 & 0.082 \\
\bottomrule
\end{tabular}
}
{\NOTE{Note.} Feasible shares use all \HiringPriorDraws{} draws per posting as denominator; harmful fractions use PSD-feasible draws per posting and weight all $\HiringSamplePostings$ postings equally.
Loss (SD) averages $-\Delta$ conditional on $\Delta<0$ across the $353$ postings with harmful draws (the two negative-$\hat\theta_j$ postings have zero harmful draws).}
\end{table}

\begin{figure}[tbp]
\FIGURE
{\includegraphics[trim=0 23 0 24, clip, width=0.86\textwidth]{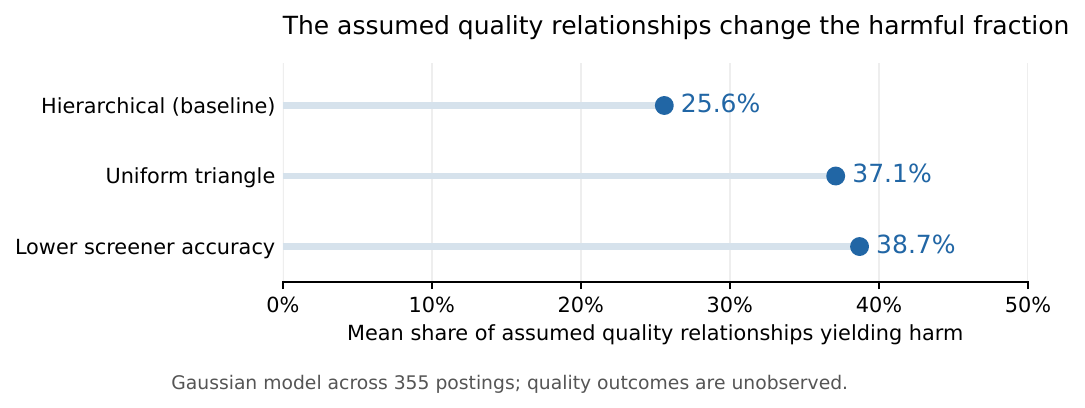}}
{Prior-Weighted Share of Feasible Quality Scenarios in Which Screening Lowers Selected Quality\label{fig:hiring-prior-summary}}
{Each point averages the per-posting harmful fraction equally across all $\HiringSamplePostings$ held-out postings with finite estimates after positive-semidefinite filtering (\HiringPriorDraws{} draws per posting and prior).
Values summarize assumed $(\theta_s,\theta_h)$ scenarios consistent with observed $(\hat\theta_j,\hat\tau_{s,j},\hat\tau_{h,j})$, not directly observed post-hire outcomes.}
\end{figure}

\subsection{Copula Simulation Design and Magnitude Heatmaps}
\label{sec:copula-design-details}
\label{sec:copula-binary}

Section~\ref{subsec:copula-simulations} describes the fixed-cutoff benchmark, marginal distributions, Pearson correlation targets, standardization, and pass-rate grid; Table~\ref{tab:copula-design} summarizes the four copula families and their tail-dependence structures.
For bivariate probability-integral transforms $(U,V)$, upper- and lower-tail dependence are $\lambda_U=\lim_{u\uparrow 1}\Pr(V>u\mid U>u)$ and $\lambda_L=\lim_{u\downarrow 0}\Pr(V\le u\mid U\le u)$ when the limits exist \citep{nelsen_introduction_2006}.
Because exchangeable multivariate Archimedean copulas force identical tail behavior onto every pair, our asymmetric designs use a simplified C-vine rooted at $H$ \citep{joe_dependence_2014}:
\[
c(u_Q,u_S,u_H) = c_{QH}(u_Q,u_H)\,c_{SH}(u_S,u_H)\,c_{QS\mid H}(u_{Q\mid H},u_{S\mid H}),
\]
where $u_Q=F_Q(Q)$, $u_S=F_S(S)$, $u_H=F_H(H)$, $u_{Q\mid H}=F_{Q\mid H}(Q\mid H)$, and $u_{S\mid H}=F_{S\mid H}(S\mid H)$.
The $Q$--$H$ and constant-parameter conditional $Q$--$S\mid H$ pair-copulas are Gaussian (with negative conditional dependence permitted), paired with survival-Clayton (180-degree reflected Clayton, upper-tail) or unrotated Clayton (lower-tail) $c_{SH}$.

The Gaussian and Student-$t_5$ copulas fit latent correlation matrices to match the observed Pearson targets after the marginal transformations, while the vine designs fit their pair-copula parameters jointly to approximate the same targets.
Each seed fits its copula on a separate sample of $150{,}000$ draws before drawing the $N=500{,}000$ evaluation sample, so across-seed standard deviations capture sampling variability in both fitting and evaluation.
Evaluation samples are standardized using sample means and divisor-$N$ standard deviations; cutoffs use empirical marginal quantiles, and Table~\ref{tab:copula-sim} reports the seedwise minima and maxima separately, averaged across seeds (for the Gaussian-marginal upper-tail vine at higher agreement, the grid minimum averages $-0.015$~SD with SD $0.002$ and never flips sign across seeds).
Single-sample summaries record fitted Kendall-$\tau$ parameters and achieved Pearson correlations; the saved multiseed extrema omit per-seed fitting diagnostics and therefore do not establish each seed's fit to the correlation targets separately.
Figure~\ref{fig:copula-sim-harmful-heatmap-continuous} gives the magnitudes of the gains and losses in Figure~\ref{fig:copula-sim-harmful-heatmap}.

\begin{table}[tbp]
\TABLE
{Four Copula Families Used in the Non-Gaussian Stress Tests\label{tab:copula-design}}
{\begin{tabular}{@{}>{\raggedright\arraybackslash}p{2.6cm}>{\raggedright\arraybackslash}p{5.2cm}>{\raggedright\arraybackslash}p{6.6cm}@{}}
\toprule
Copula & Tail-dependence structure & Role in stress test \\
\midrule
Gaussian & Zero asymptotic tail dependence & Analytical extension to non-Gaussian marginals \\
Student-$t_5$ & Symmetric upper and lower tail dependence & Heavy joint co-extremes ($\nu=5$) \\
Vine upper-tail & Survival-Clayton $S$--$H$ upper-tail clustering & Strong high-score agreement between stages \\
Vine lower-tail & Clayton $S$--$H$ lower-tail clustering & Strong low-score agreement on rejections \\
\bottomrule
\end{tabular}}
{\NOTE{Note.} Crossed with standardized Gaussian and Exponential marginals at $(\theta_s,\theta_h,\theta)=(0.35,0.70,0.30)$ and $(0.35,0.70,0.70)$.}
\end{table}

\begin{figure}[tbp]
\FIGURE
{\includegraphics[trim=0 18 0 32, clip, width=0.94\textwidth]{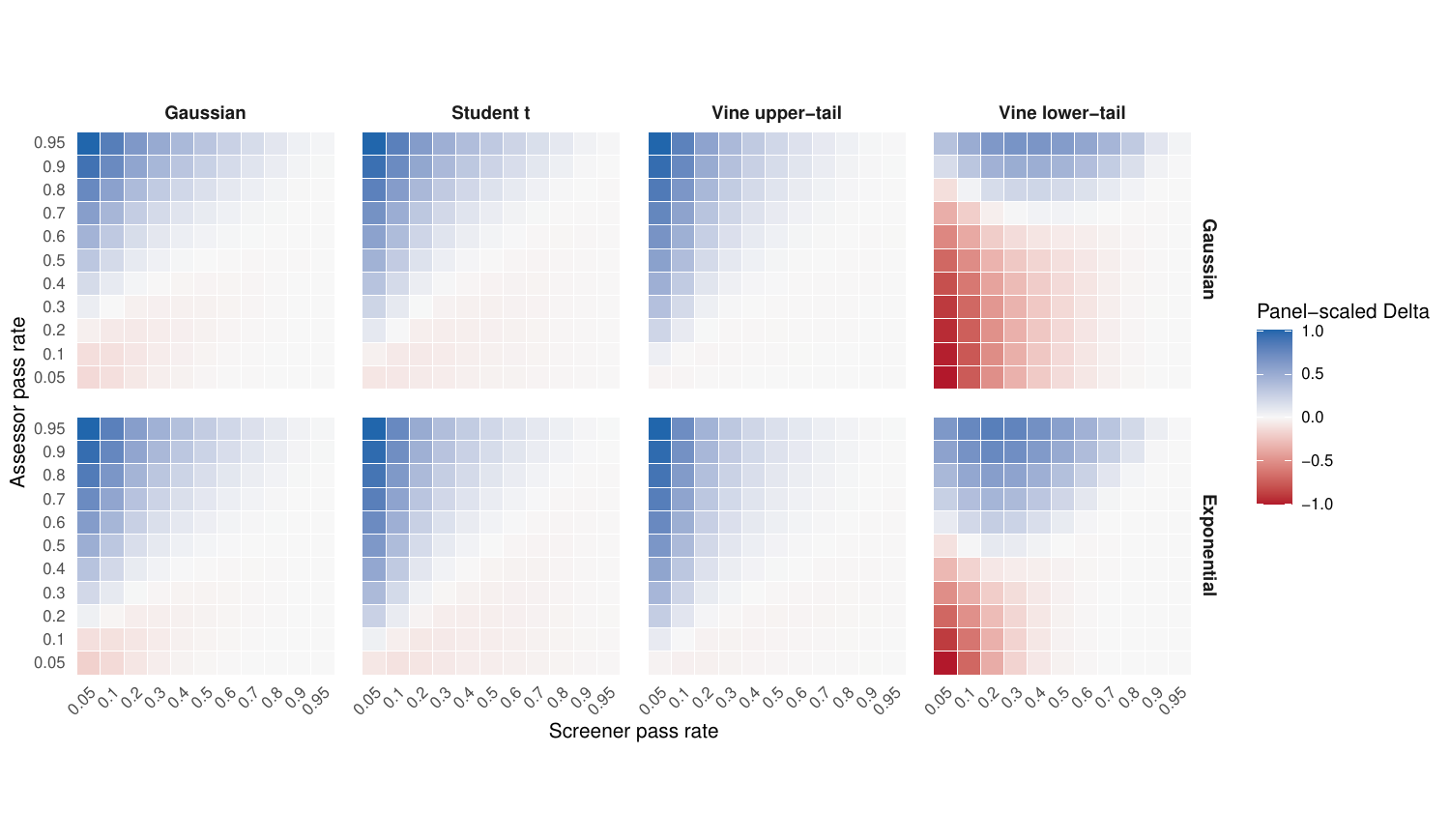}}
{Screening Gains and Losses at High Agreement\label{fig:copula-sim-harmful-heatmap-continuous}}
{Estimates $\Delta(p_s,p_h)$ relative to random shortlisting at matched assessor workload and cutoff across $p_s,p_h\in\{0.05,0.10,0.20,\ldots,0.90,0.95\}$ for one representative sample ($N=500{,}000$) of each higher-agreement design, $(\theta_s,\theta_h,\theta)=(0.35,0.70,0.70)$ with $\theta^\star=0.50$.
Color scales are panel-specific; Table~\ref{tab:copula-sim} reports $20$-seed mean extrema in common SD units.}
\end{figure}

\FloatBarrier
\paragraph{Verifying the vine no-harm condition.}
Because a Gaussian pair-copula's Kendall's $\tau=(2/\pi)\arcsin(r)$ has the same sign as $r$, Table~\ref{tab:vine_safe_parameters} confirms that the four representative lower-agreement C-vine fits satisfy $r_h>0$ and $r_c>0$, so $\Delta\ge0$ at every interior cutoff of these four fitted populations.

\begin{table}[htbp]
\TABLE
{Fitted Dependence Parameters for the Four Lower-Agreement Vines\label{tab:vine_safe_parameters}}
{\begin{tabular}{llrrr}
\toprule
Marginals & $S$--$H$ tail & $\tau_{QH}$ & $\tau_{SH}$ & $\tau_{QS\mid H}$ \\
\midrule
Gaussian & Upper & $0.49536$ & $0.19040$ & $0.13402$ \\
Gaussian & Lower & $0.49315$ & $0.18957$ & $0.13355$ \\
Exponential & Upper & $0.52713$ & $0.14252$ & $0.15283$ \\
Exponential & Lower & $0.52893$ & $0.34669$ & $0.13261$ \\
\bottomrule
\end{tabular}}
{\NOTE{Note.} Fitted Kendall-$\tau$ values from the representative single-sample suite for $(\theta_s,\theta_h,\theta)=(0.35,0.70,0.30)$.
Positive $\tau_{QH}$ and $\tau_{QS\mid H}$ verify the conditions of Proposition~\ref{prop:vine_safe}.}
\end{table}

\FloatBarrier
\section{Connection to Knowledge Distillation}
\label{sec:kd-appendix}

Knowledge distillation (KD) trains a compact distilled network to imitate a larger teacher network.
The agreement trap has a qualitative analogue in KD: systematic disagreement between a distilled model and its teacher can carry useful signal, and maximizing fidelity to the teacher need not maximize ground-truth test accuracy \citep{stanton2021dkd,nagarajan2023disobey,guo2024rethinking}.
Table~\ref{tab:kd-mapping} aligns the two settings while noting where their mechanics diverge.

\begin{table}[htbp]
\TABLE
{Conceptual Mapping Between Two-Stage Selection Pipelines and Knowledge Distillation\label{tab:kd-mapping}}
{\begin{tabular}{@{}>{\raggedright\arraybackslash}p{5.6cm}>{\raggedright\arraybackslash}p{8.6cm}@{}}
\toprule
\textbf{Two-stage selection pipeline} & \textbf{Knowledge distillation} \\
\midrule
Upstream screener $S$ & Distilled network $S$ \\
Downstream assessor $H$ & Teacher network $T$ \\
Latent quality $Q$ & Ground-truth label $y$ \\
Inter-stage agreement $\theta=\Corr(S,H)$ & Distilled--teacher predictive fidelity \\
Critical ratio $\theta^\star=\theta_s/\theta_h$ & No universal closed-form ratio; task-dependent tradeoff \\
\bottomrule
\end{tabular}}
{\NOTE{Note.} Compares two-stage selection with single-model distillation.}
\end{table}

Standard distillation objectives minimize $\mathcal{L}=\alpha\,\mathrm{KL}(T\,\|\,S)+(1-\alpha)\,\ell_{\text{hard}}(S,y)$ at unit temperature, where $\alpha\in[0,1]$ weights teacher matching against ground-truth cross-entropy \citep{stanton2021dkd}.
\citet{nagarajan2023disobey} show through implicit-regularization analysis and experiments that deviating from teacher probabilities can improve out-of-sample generalization.
Their mechanism operates through optimization dynamics during training of a single deployed predictor, whereas $\theta^\star=\theta_s/\theta_h$ governs irreversible sequential filtering across two deployed stages: once $\theta>\theta^\star$, $\rho_{QS\cdot H}<0$ and Stage~1 discards cases where Stage~2 would have added value.
Despite this structural difference, both settings share one principle: an approximator adds the most value when it preserves ground-truth signal beyond the judge it imitates.

\FloatBarrier
\section{A Geometric Reading of the Critical Ratio}
\label{appx:geometry}

Standardized zero-mean, unit-variance random variables live on a unit Hilbert sphere where the angle between any two variables equals the arccosine of their correlation.
Placing quality $Q$ at the north pole (Figure~\ref{fig:proxy-geometry}, Panel~a) makes latitude measure standalone accuracy: $H$ sits on the prime meridian at polar angle $\varphi_h=\arccos\theta_h$, and fixing screener accuracy $\theta_s$ confines $S$ to the latitude circle of polar angle $\varphi_s=\arccos\theta_s$ (spanning feasible correlations $\theta\in[\cos(\varphi_s+\varphi_h),\cos(\varphi_s-\varphi_h)]$, equivalent to positive semidefiniteness of $\mathbf{\Sigma}$).
Moving $S$ toward $H$ along this latitude raises agreement $\theta$ while keeping both stages' accuracy fixed.

The boundary $\theta=\theta_s/\theta_h$ is the great circle through $H$ perpendicular to the $QH$ meridian (straightened into the dashed vertical line in the gnomonic bullseye projection around $Q$ in Panel~b).
Every point on that great circle has the form $S=\cos\omega\,H+\sin\omega\,E$ with $E\perp(Q,H)$, so $\theta=\cos\omega$ and $\theta_s=\theta_h\cdot\cos\omega$.
On the $Q$-ward side of that great circle ($\theta<\theta^\star$), $S$ tilts toward the truth and supplies positive residual signal; past the great circle ($\theta>\theta^\star$), $S$ overshoots $H$ and its residual component points away from $Q$ ($\rho_{QS\cdot H}<0$).
While the sphere displays all positive-semidefinite $(\theta_s,\theta)$ pairs across arbitrary scores, restricting $S$ to linear predictors on a fixed feature subspace whose projections of $Q$ and $H$ are non-collinear carves out an ellipse in $(\theta_s,\theta)$ space (filled once at least three independent features are present), placing the $H$-trained predictor at its top ($\max\theta$) and the $Q$-trained predictor at its rightmost tip ($\max\theta_s$) so the arc between them lowers $\theta$ and raises $\theta_s$ simultaneously.
In finite samples where $(Q,S,H)$ is observed (or measured in a quality audit), estimating $(\hat{\theta}_s,\hat{\theta})$ places the screener in an uncertainty cloud on the sphere (Figure~\ref{fig:bootstrap-sphere-cloud}), where the red bootstrap fraction measures finite-sample stability relative to the regime boundary (holding $\theta_h$ at its estimate) rather than the probability that a particular deployment is harmful.

\begin{figure}[tbp]
\FIGURE
{\vbox{\vskip8pt\hbox to \textwidth{\SingleSpacedXI
  \begin{minipage}[c]{0.31\textwidth}
    \centering
    {\footnotesize (a) Unit sphere of scores}\\[4pt]
    \input{proxy_sphere_panel.tex}
  \end{minipage}\hfill
  \begin{minipage}[c]{0.67\textwidth}
    \centering
    {\footnotesize (b) Gnomonic projection around $Q$}\\[4pt]
    \resizebox{\linewidth}{!}{%
    \begin{tikzpicture}[scale=0.98, lab/.style={font=\footnotesize, align=center}]
      \fill[red!6] (3.0,-2.6) rectangle (6.3,2.6);
      \draw[red!60, dashed, thick] (3.0,-2.6) -- (3.0,2.6);
      \node[lab, red!70!black, anchor=south] at (3.0,2.66) {critical line $\;(\theta=\theta_s/\theta_h)$};
      \node[lab, red!70!black] at (4.65,-1.95) {overshoot:\\ can do worse than\\ random shortlisting};
      \draw[gray, densely dotted, thick] (-55:3.5) arc[start angle=-55, end angle=55, radius=3.5];
      \node[lab, gray, anchor=east, align=right] at (1.45,-2.1) {constant accuracy:\\ every screener on this\\ arc has the same $\theta_s$};
      \draw[gray, thin] (1.52,-2.2) -- (2.35,-2.5);
      \draw[gray, {Stealth[length=4pt]}-{Stealth[length=4pt]}] (0.5,0) -- (2.7,0);
      \node[lab, gray, anchor=north, fill=white, inner sep=1.5pt] at (1.6,-0.22) {proxy gap};
      \fill (0,0) circle[radius=0.09];
      \draw (0,0) circle[radius=0.22];
      \draw (0,0) circle[radius=0.36];
      \node[lab, anchor=east] at (-0.5,0) {$Q$\\ truth};
      \draw (3.0,0) circle[radius=0.24];
      \draw (2.84,0) -- (3.16,0);
      \draw (3.0,-0.16) -- (3.0,0.16);
      \node[lab, anchor=north west] at (3.12,-0.3) {$H$\\ proxy};
      \draw[gray!60, densely dotted] (3.0,0) ++(35:2.53) arc[start angle=35, end angle=145, radius=2.53];
      \draw[gray!60, densely dotted] (3.0,0) ++(35:1.80) arc[start angle=35, end angle=145, radius=1.80];
      \draw[gray!60, densely dotted] (3.0,0) ++(35:0.98) arc[start angle=35, end angle=145, radius=0.98];
      \node[lab, gray, anchor=east] at (0.86,1.42) {lower $\theta$};
      \node[lab, gray, anchor=east] at (2.12,0.42) {higher $\theta$};
      \draw[black!60, -{Stealth[length=5pt]}] (48:3.05) arc[start angle=48, end angle=20, radius=3.05];
      \node[lab, anchor=east] at (1.1,1.95) {raising agreement $\theta$\\ ($\theta_s,\theta_h$ fixed)};
      \fill[blue!70!black] (2.47,2.47) circle[radius=0.09];
      \node[lab, blue!70!black, anchor=east] at (2.31,2.5) {$\theta<\theta^\star$: helpful};
      \fill[white] (3.0,1.80) circle[radius=0.09];
      \draw[black!70, thick] (3.0,1.80) circle[radius=0.09];
      \node[lab, anchor=west] at (3.16,1.9) {$\theta=\theta^\star$: zero extra\\ signal at fixed $H$};
      \fill[red!70!black] (3.38,0.906) circle[radius=0.09];
      \node[lab, red!70!black, anchor=west] at (3.54,0.85) {$\theta>\theta^\star$: harm possible};
    \end{tikzpicture}}
  \end{minipage}}\vskip4pt}}
{Rising Agreement at Fixed Accuracy $\theta_s$ Moves the Screener Across the Critical Great Circle\label{fig:proxy-geometry}}
{Angular distance equals $\arccos$ of correlation, with $Q$ at the north pole.
Sliding $S$ toward $H$ along the constant-$\theta_s$ arc increases $\theta$ until $S$ crosses the great circle through $H$ perpendicular to $QH$ ($\theta=\theta_s/\theta_h$).
Panel~(b) straightens that great circle via gnomonic projection (equal-agreement arcs drawn circular for readability).}
\end{figure}

\begin{figure}[tbp]
\FIGURE
{\includegraphics[trim=0 29 0 26, clip, width=0.94\textwidth]{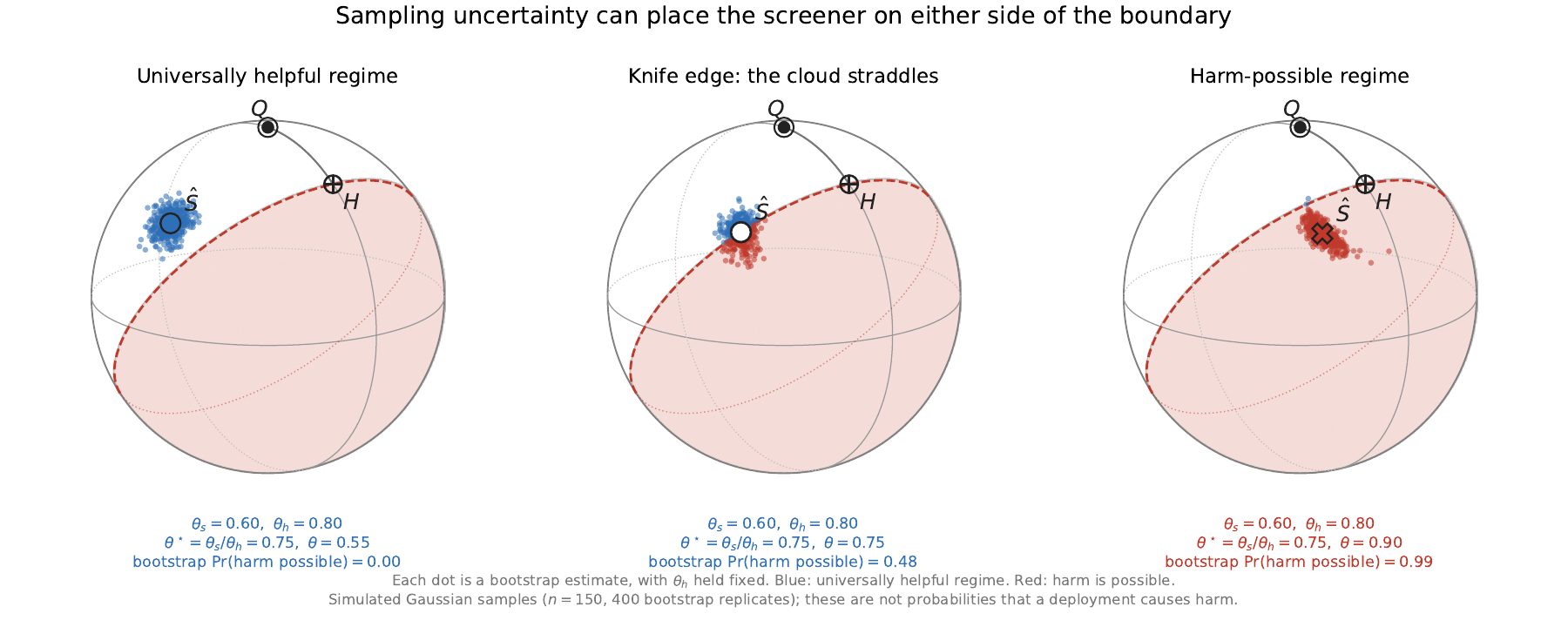}}
{Bootstrap Uncertainty Clouds Around the Critical Line in Finite Samples\label{fig:bootstrap-sphere-cloud}}
{Each panel plots $(\hat\theta_s,\hat\theta)$ from $400$ simulated Gaussian samples of $n=150$, with $\theta_h=0.80$ and $\theta_s=0.60$ fixed, so $\theta^\star=0.75$.
Agreement $\theta$ rises from $0.55$ (left) to $0.75$ (center) to $0.90$ (right).
Red points satisfy $\hat{\theta} > \hat{\theta}_s/\theta_h$; the reported fraction measures bootstrap stability relative to the regime boundary rather than deployment-level harm.}
\end{figure}

\FloatBarrier
\section{An Observed-\texorpdfstring{$Q$}{Q} Illustration in Conference Peer Review}
\label{sec:openreview-appendix}

In contrast to the hiring case study, we match individual review scores and acceptance decisions from the International Conference on Learning Representations (ICLR) to later citation counts for accepted and rejected submissions alike.
We use \OpenReviewProxyN{} matched ICLR 2017--2019 submissions with at least three official reviews (overall acceptance rate $\OpenReviewAcceptRate\%$) across three complementary exercises (Table~\ref{tab:openreview-comparisons}).

\begin{table}[tbp]
\TABLE
{Design of the Three Peer-Review Exercises on ICLR 2017--2019 Submissions\label{tab:openreview-comparisons}}
{\begin{tabular}{@{}>{\raggedright\arraybackslash}p{3.2cm}>{\raggedright\arraybackslash}p{6.2cm}>{\raggedright\arraybackslash}p{4.8cm}@{}}
\toprule
Exercise & Upstream screener $S$ & Downstream assessor $H$ \\
\midrule
Sequential screening & Score of the first review written & Mean score of remaining reviews \\
Training targets & Out-of-fold model on title, abstract, and first review (varying target) & Mean score of remaining reviews \\
Agreement sweep & Constructed score with tunable $\theta$ at fixed $\theta_s$ & Mean score of all reviews \\
\bottomrule
\end{tabular}}
{\NOTE{Note.} All three exercises measure $Q$ by within-year rank-normalized later citation counts ($N={}$\OpenReviewProxyN{} papers).}
\end{table}

\subsection{Setting, Ordering of Reviews, and Citation Proxy}
\label{subsec:openreview-setting}

Reviews are ordered by creation timestamp, with note IDs breaking ties.
The pairwise correlations among the first three review scores are $0.44$, $0.45$, and $0.47$.
Within-paper review-score spread correlates $+0.01$ with citation rank, and its standardized regression coefficient is $+0.004$ after adjustment for mean review score.
To remove citation-age differences across cohorts, our primary specification maps each paper's later citation count to a within-year normal rank score $Q$.
In the matched 2017--2019 panel, the geometric mean of one plus the citation count is about three times as high for accepted papers as for rejected papers after adjustment for review score and year.
This association can reflect both visibility and committee information beyond numeric scores.
We use mean review scores for $H$ in all three exercises.
Appendix~\ref{subsec:openreview-proxy-sensitivity} repeats them using citations ranked within both year and acceptance status.

\subsection{Exercise 1: Sequential Screening with Recorded Reviews}
\label{subsec:openreview-gate}

Suppose the conference screened papers on their first review score $S$ and sent those that passed to the remaining reviewers, whose mean score $H$ is standardized within year.
We set the assessor cutoff at the full-pool quantile targeting the conference's $\OpenReviewAcceptRate\%$ acceptance rate and retain papers tied at either cutoff.
Table~\ref{tab:openreview-gate} shows that inter-stage agreement $\hat\theta=\OpenReviewGateTheta$ exceeds what shared citation signal alone implies ($\hat\theta_s\cdot\hat\theta_h=\OpenReviewGateShared$), yet sits safely below the critical ratio $\hat\theta_s/\hat\theta_h=\OpenReviewGateRatio$ (since $\hat\theta_s=\OpenReviewGateThetaS$ and $\hat\theta_h=\OpenReviewGateThetaH$).
The conditional regression slope of $Q$ on $S$ given $H$ is positive ($+0.22$).
Screening raises mean selected citation rank by $\OpenReviewGateDelta$ SD on average, weighting the five target screener pass rates from $0.30$ to $0.70$ equally.
The gain is positive at every rate tested.
Table~\ref{tab:openreview-gate-rules} expresses this screening policy on ICLR's $1$--$10$ rating scale: rejecting papers with a first review below $5$ drops $28\%$ of submissions, saves $19\%$ of total reviews, loses $3.9\%$ of actually accepted papers, and raises selected citation rank by $0.05$ SD.

\begin{table}[tbp]
\TABLE
{First-Review Screening Ahead of the Remaining Reviews\label{tab:openreview-gate}}
{%
\begin{tabular}{lrc}
\toprule
 & Estimate & 95\% interval \\
\midrule
Agreement, $\hat\theta=\Corr(S,H)$ & 0.52 & [0.49, 0.55] \\
Screener accuracy, $\hat\theta_s=\Corr(S,Q)$ & 0.42 & [0.39, 0.45] \\
Assessor accuracy, $\hat\theta_h=\Corr(H,Q)$ & 0.50 & [0.48, 0.53] \\
Critical agreement threshold, $\hat\theta_s/\hat\theta_h$ & 0.84 & [0.78, 0.90] \\
Agreement implied by shared quality alone, $\hat\theta_s\cdot\hat\theta_h$ & 0.21 & [0.19, 0.24] \\
Slope of $Q$ on $S$ holding $H$ fixed & $+0.22$ & [+0.18, +0.26] \\
Quality gain from screening, $\Delta$ & $+0.10$ & [+0.07, +0.13] \\
\bottomrule
\end{tabular}
}
{\NOTE{Note.} Standardized within year across $N={}$\OpenReviewProxyN{} ICLR 2017--2019 submissions; $\Delta$ is averaged over target screener pass rates from $0.30$ to $0.70$ at the $\OpenReviewAcceptRate\%$ assessor bar.
Bracketed $95\%$ percentile intervals use $1{,}000$ within-year paper bootstrap resamples.}
\end{table}

\begin{table}[tbp]
\TABLE
{Screening Rules Based on the First Review Score\label{tab:openreview-gate-rules}}
{%
\begin{tabular}{lrrrc}
\toprule
Rule & Papers dropped & Accepts lost & Reviews saved & $\Delta$ [95\% interval] \\
\midrule
Reject if first score $<4$ & 10\% & 1.7\% & 7\% & $+0.02$ [+0.01, +0.03] \\
Reject if first score $<5$ & 28\% & 3.9\% & 19\% & $+0.05$ [+0.03, +0.07] \\
Reject if first score $<6$ & 48\% & 11.1\% & 32\% & $+0.11$ [+0.08, +0.15] \\
\bottomrule
\end{tabular}
}
{\NOTE{Note.} ``Accepts lost'' is the share of papers accepted by ICLR whose first review fell below the cutoff; ``Reviews saved'' is the share of all reviews avoided on dropped papers.}
\end{table}

\subsection{Exercise 2: Holding Inputs Fixed While Varying the Training Target}
\label{subsec:openreview-targets}

We hold the inputs (title and abstract unigrams and bigrams plus the first review score) and the five folds fixed across training targets (Table~\ref{tab:openreview-targets}).
We fit logistic regression for conference acceptance and ridge regression for the remaining reviewers' mean score $H$ or the citation proxy $Q$.
Training on $Q$ lifts $\hat\theta_s$ from $0.42$ to $0.48$ and raises $\Delta$ from $+0.10$ to $+0.16$~SD without raising agreement relative to the raw first review.
The paired gain over the first review is $+0.06$~SD (95\% interval $[+0.03,+0.08]$).
Models trained on acceptance or the remaining reviewers' scores yield $\Delta=+0.12$~SD, $0.04$~SD below the citation-trained screener.
Their gains of $+0.02$~SD over the first review have lower interval endpoints that round to zero.
A text-only acceptance model yields $\hat\theta_s=0.16$, $\hat\theta=0.20$, and $\Delta=+0.02$~SD.\footnote{%
Training on later citations requires historical quality labels and measures the value of collecting $Q$ rather than claiming a model deployable without citation lag in 2017.}

\begin{table}[tbp]
\TABLE
{First-Review and Out-of-Fold Screeners by Input and Training Target\label{tab:openreview-targets}}
{%
\begingroup\setlength{\tabcolsep}{5pt}
\begin{tabular}{@{}llrrcc@{}}
\toprule
Inputs & Training target & $\hat\theta$ & $\hat\theta_s$ & $\Delta$ [95\% interval] & Change vs.\ first review \\
\midrule
First review & none (used directly) & 0.52 & 0.42 & $+0.10$ [+0.07, +0.13] & --- \\
Text & acceptance & 0.20 & 0.16 & $+0.02$ [-0.03, +0.07] & $-0.07$ [-0.13, -0.02] \\
Text, first review & acceptance & 0.51 & 0.42 & $+0.12$ [+0.08, +0.14] & $+0.02$ [+0.00, +0.03] \\
Text, first review & other reviews' mean & 0.53 & 0.43 & $+0.12$ [+0.09, +0.15] & $+0.02$ [+0.00, +0.03] \\
Text, first review & citations & 0.51 & 0.48 & $+0.16$ [+0.12, +0.19] & $+0.06$ [+0.03, +0.08] \\
\bottomrule
\end{tabular}
\endgroup
}
{\NOTE{Note.} Five-fold out-of-fold predictions on $N={}$\OpenReviewProxyN{} papers with $\hat\theta_h=\OpenReviewGateThetaH$; differences vs.\ the first review are computed prior to two-decimal rounding.
The $95\%$ intervals use \OpenReviewTargetsBootstrap{} within-year bootstraps that refit vocabulary and models.}
\end{table}

\subsection{Exercise 3: Tracing the Boundary by Sweeping Agreement at Fixed Accuracy}
\label{subsec:openreview-sweep}

Because agreement in the recorded first-review policy is below the critical threshold ($\hat\theta=\OpenReviewGateTheta<\OpenReviewGateRatio$), our third exercise constructs synthetic screeners for the same \OpenReviewProxyN{} papers.
We combine $Q$, the component of the mean score across all reviews $H$ ($\hat\theta_h=\OpenReviewAllThetaH$) orthogonal to $Q$, and independent Gaussian noise to hold target screener accuracy $\theta_s$ fixed as target agreement $\theta$ rises.
Figure~\ref{fig:openreview-sweep} and Table~\ref{tab:openreview-sweep-crossings} show that average $\Delta$ declines along each curve as target agreement rises.
For $\theta_s\in\{0.20,0.30,0.40\}$, it crosses zero $0.08$ to $0.14$ correlation points above $\theta_s/\hat\theta_h$.
A crossing above the Gaussian boundary is consistent with Proposition~\ref{prop:single_crossing}, which allows some cutoff pairs to remain beneficial above the boundary.
For $\theta_s=0.50$, where $\theta_s/\hat\theta_h=0.93$, average $\Delta$ stays positive through $\theta=0.95$.

\begin{figure}[tbp]
\FIGURE
{\includegraphics[trim=0 8 0 6, clip, width=0.76\textwidth]{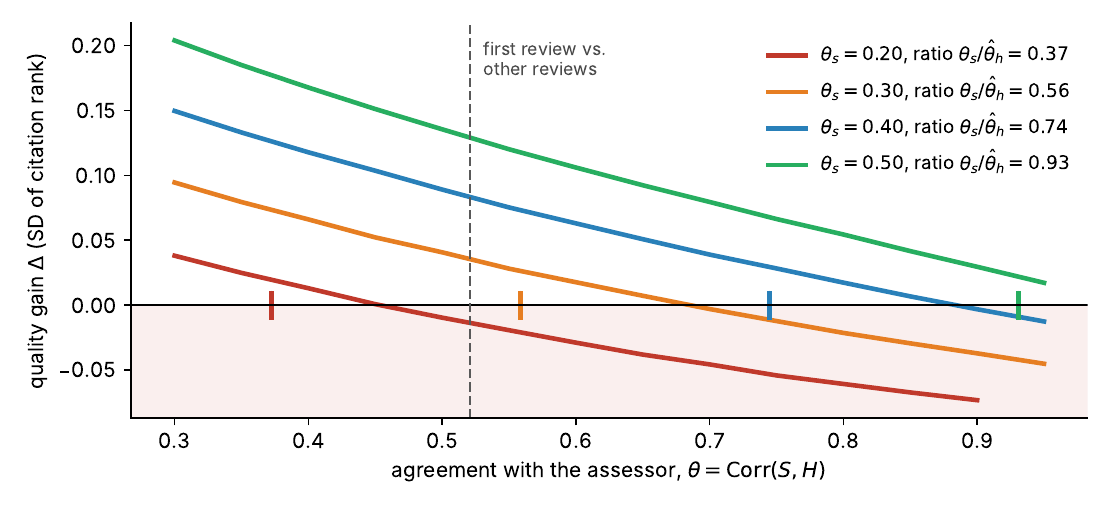}}
{Pipeline Quality Gain $\Delta$ as Target Agreement Rises at Fixed Screener Accuracy\label{fig:openreview-sweep}}
{Each curve varies target agreement $\theta$ at fixed target accuracy $\theta_s$ for $N={}$\OpenReviewProxyN{} ICLR papers, using the mean score across all reviews as $H$ ($\hat\theta_h=\OpenReviewAllThetaH$).
Each point averages $\Delta$ over $25$ noise draws and target screener pass rates of $0.30$--$0.70$.
Axis ticks mark each curve's Gaussian boundary $\theta_s/\hat\theta_h$; the vertical dashed line marks recorded first-review agreement ($\OpenReviewGateTheta$).}
\end{figure}

\begin{table}[tbp]
\TABLE
{Empirical Zero-Crossing Agreement Versus the Theoretical Ratio $\theta_s/\hat\theta_h$\label{tab:openreview-sweep-crossings}}
{%
\begin{tabular}{ccc}
\toprule
Target $\theta_s$ & Gaussian ratio $\theta_s/\hat\theta_h$ & Agreement where realized $\Delta$ turns negative \\
\midrule
0.20 & 0.37 & 0.45 \\
0.30 & 0.56 & 0.69 \\
0.40 & 0.74 & 0.88 \\
0.50 & 0.93 & none up to 0.95 \\
\bottomrule
\end{tabular}
}
{\NOTE{Note.} Linearly interpolates the agreement $\theta$ where averaged $\Delta$ in Figure~\ref{fig:openreview-sweep} crosses zero.}
\end{table}

\FloatBarrier
\subsection{Sensitivity to Acceptance-Conditioned Citation Ranks}
\label{subsec:openreview-proxy-sensitivity}

Within-year citation ranks preserve differences in citation levels between accepted and rejected papers.
Ranking separately within year and acceptance status compares each paper with others in the same group, setting aside between-group differences that can reflect both paper quality and visibility.
This comparison does not isolate the causal effect of acceptance on citations.
Table~\ref{tab:openreview-proxy-sensitivity} compares the two citation measures.

In Panel~A (Exercise~1), conditioning on acceptance status compresses both stage correlations ($\hat\theta_s=0.13$, $\hat\theta_h=0.15$) while leaving the critical ratio virtually unchanged ($\hat\theta_s/\hat\theta_h=0.85>\hat\theta=0.52$): the conditional slope of $Q$ on $S$ given $H$ remains strictly positive ($+0.07$, $95\%$ CI $[+0.03,+0.11]$), while the quality gain $\Delta=-0.02$ ($[-0.04,+0.01]$) is indistinguishable from zero once between-status variation is removed.
In Panel~B (Exercise~2), training on the active within-status citation proxy lowers agreement to $\hat\theta=0.30$, lifts $\hat\theta_s$ to $0.29$, and achieves $\Delta=+0.17$~SD, a paired gain of $+0.19$~SD ($[+0.13,+0.25]$) over the raw first review, whereas models trained on acceptance or remaining reviews stay near zero ($-0.01$~SD for each, with intervals for the gains over the first review spanning zero).
In Panel~C (Exercise~3), sweeping target agreement using the mean score across all reviews as the assessor ($\hat\theta_h=0.17$) again yields harmful screening at higher agreement: averaged $\Delta$ turns negative $0.09$ correlation points above $\theta_s/\hat\theta_h$ at $\theta_s\in\{0.09,0.13\}$ and stays positive up to $\theta=0.95$ when $\theta_s/\hat\theta_h=1.03$.

\begin{table}[tbp]
\TABLE
{Sensitivity of the Three Peer-Review Exercises to Within-Status Citation Ranking\label{tab:openreview-proxy-sensitivity}}
{%
\begingroup\footnotesize\setlength{\tabcolsep}{4pt}
\begin{tabular}{@{}lcccc@{}}
\toprule
 & \multicolumn{2}{c}{Within-year citation rank} & \multicolumn{2}{c}{Within-year $\times$ status rank} \\
\cmidrule(lr){2-3}\cmidrule(lr){4-5}
Exercise and quantity & $\hat\theta_s,\;\hat\theta_h$ (ratio) & Slope or $\Delta$ [95\% CI] & $\hat\theta_s,\;\hat\theta_h$ (ratio) & Slope or $\Delta$ [95\% CI] \\
\midrule
\multicolumn{5}{@{}l}{\emph{Panel A: Exercise 1, sequential first-review screening ($\hat\theta = 0.52$)}} \\
Score accuracies and their ratio & 0.42, 0.50 (0.84) & Slope $+0.22$ [+0.18, +0.26] & 0.13, 0.15 (0.85) & Slope $+0.07$ [+0.03, +0.11] \\
First-review screening quality gain $\Delta$ & -- & $+0.10$ [+0.07, +0.13] & -- & $-0.02$ [-0.04, +0.01] \\
\addlinespace[3pt]
\multicolumn{5}{@{}l}{\emph{Panel B: Exercise 2, out-of-fold screeners on text $+$ first review ($\Delta$ and change vs.\ first review)}} \\
Trained on acceptance & 0.42, 0.50 & $+0.12$ ($+0.02$) & 0.10, 0.15 & $-0.01$ ($+0.00$ [-0.01, +0.02]) \\
Trained on other reviews' mean & 0.43, 0.50 & $+0.12$ ($+0.02$) & 0.15, 0.15 & $-0.01$ ($+0.01$ [-0.01, +0.03]) \\
Trained on active citation proxy & 0.48, 0.50 & $+0.16$ ($+0.06$) & 0.29, 0.15 & $+0.17$ ($+0.19$ [+0.13, +0.25]) \\
\addlinespace[3pt]
\multicolumn{5}{@{}l}{\emph{Panel C: Exercise 3, constructed agreement sweep under within-year $\times$ status ($\hat\theta_h = 0.17$)}} \\
Target $\theta_s = 0.09$ & -- & -- & $\theta_s/\hat\theta_h = 0.54$ & Crossing: $\theta = 0.63$ \\
Target $\theta_s = 0.13$ & -- & -- & $\theta_s/\hat\theta_h = 0.78$ & Crossing: $\theta = 0.87$ \\
Target $\theta_s = 0.17$ & -- & -- & $\theta_s/\hat\theta_h = 1.03$ & Crossing: none up to $0.95$ \\
\bottomrule
\end{tabular}
\endgroup
}
{\NOTE{Note.} Compares baseline within-year citation ranks against citations ranked within both conference-year and acceptance status across the same $N={}$\OpenReviewProxyN{} papers.
Panel~A uses $1{,}000$ within-year bootstrap resamples; Panel~B reports $\Delta$ (with paired change vs.\ the first review in parentheses and $200$ refitted bootstrap resamples for the within-status column; baseline intervals appear in Table~\ref{tab:openreview-targets}); Panel~C averages $25$ noise draws over screener pass rates $0.30$--$0.70$.}
\end{table}

\FloatBarrier
\subsection{Scope and Limitations}
\label{subsec:openreview-scope}

These three exercises illustrate the theoretical mechanism on public peer-review records; they do not show that conference peer review is harmful.
In the primary analysis, recorded reviews sit safely below the critical ratio, and realized harm appears only for constructed screeners whose agreement with the assessor is set high relative to their citation correlation.
Here $Q$ measures later citation standing, which captures only one dimension of scientific contribution.
The learned screeners are evaluated on held-out folds.

\end{APPENDICES}

\end{document}